\documentclass{article} % For LaTeX2e
\usepackage{iclr2027_conference,times}

\usepackage{amsmath,amsfonts,bm}

\def\eqref#1{equation~\ref{#1}}
\def\1{\bm{1}}

\DeclareMathAlphabet{\mathsfit}{\encodingdefault}{\sfdefault}{m}{sl}
\SetMathAlphabet{\mathsfit}{bold}{\encodingdefault}{\sfdefault}{bx}{n}

\usepackage{hyperref}
\usepackage{url}
\usepackage{threeparttable}
\usepackage{multirow}
\usepackage{pdflscape}
\usepackage{rotating}
\usepackage{booktabs}
\usepackage{subcaption}
\usepackage{xcolor}

\title{Subject Identity as a Shortcut: Rethinking Self-Supervised Pretraining for EEG Foundation Models}

\author{
Ziyuan Zhang$^{1}$,
Xu Zhang$^{1}$,
Yang Zheng$^{1}$,
Kaitai Guo$^{1}$,
Minghao Dong$^{2}$,
and Jimin Liang$^{1}$\thanks{Corresponding author.} \\
$^{1}$School of Electronic Engineering, Xidian University, Xi'an 710071, Shaanxi, P. R. China \\
$^{2}$School of Life Science and Technology, Xidian University, Xi'an 710126, Shaanxi, P. R. China\\
\texttt{\{ziyuan\_zhang, xuzhang0618\}@stu.xidian.edu.cn}; \\
\texttt{\{zhengy, ktguo, dminghao\}@xidian.edu.cn}; \\
\texttt{jimleung@mail.xidian.edu.cn}
}\iclrfinalcopy

\begin{document}

\maketitle
\pagestyle{plain}

\begin{abstract}
% Electroencephalography foundation models (EEG-FMs) promise to learn transferable neural representations from unlabeled corpora, yet whether self-supervised pretraining achieves this remains unclear. We audit frozen representations of five released EEG-FMs across five canonical brain--computer interface (BCI) benchmarks using linear probing, variance decomposition, \textit{t}-SNE, and representational similarity analysis. A consistent pattern emerges: pretraining strengthens subject identity information without comparable gains in task-related information. To identify the underlying mechanisms, we pretrain MAE-style and MoCo-style EEG-FMs on a multi-source corpus. Masked reconstruction preferentially exploits subject-specific spatial structure over temporal context, whereas contrastive learning leverages subject differences for positive-pair consistency and separation from predominantly cross-subject negatives. Euclidean-aligned targets fail to suppress this shortcut in MAE, whereas same-subject negatives reduce it in MoCo without reliable task gains. These results identify \textit{subject identity shortcuts} as a shared failure mode of prevailing EEG self-supervised paradigms and motivate objectives that explicitly learn transferable task-related representations.

Electroencephalography foundation models (EEG-FMs) promise to learn transferable neural representations from unlabeled corpora, yet whether self-supervised pretraining achieves this remains unclear. We audit frozen representations of five released EEG-FMs across five canonical brain--computer interface (BCI) benchmarks using linear probing, variance decomposition, \textit{t}-SNE, and representational similarity analysis. A consistent pattern emerges: pretraining strengthens subject identity information without comparable gains in task-related information, revealing \textit{subject identity shortcuts} as a shared failure mode of prevailing EEG self-supervised paradigms. To identify the underlying mechanisms, we pretrain MAE-style and MoCo-style EEG-FMs on a multi-source corpus. Masked reconstruction preferentially exploits subject-related spatial structure over temporal context, whereas contrastive learning leverages subject differences for positive-pair consistency and separation from predominantly cross-subject negatives. Consistent with strong identity encoding, linear probes on frozen EEG-FMs match or outperform fully trained EEG baselines on cross-session biometric identification. Euclidean-aligned targets fail to suppress this shortcut in MAE, whereas same-subject negatives reduce it in MoCo without reliable task gains. These results motivate EEG-specific objectives that explicitly learn transferable task-related representations. Code \& Models: \url{https://github.com/XDUzhangzy/EEG-FM-Audit}
\end{abstract}

\section{Introduction}

Electroencephalography foundation models (EEG-FMs) aim to learn transferable, general-purpose representations through self-supervised pretraining on large-scale, heterogeneous, and unlabeled EEG corpora \cite{kuruppu2026eeg}. Unlike EEG decoders trained from scratch for supervised, task-specific decoding on individual datasets \cite{craik2019deep}, EEG-FMs leverage pretraining followed by downstream adaptation, potentially reducing the demand for task-specific labels and improving robustness across subjects, electrode montages, and task settings. In recent years, EEG-FMs have proliferated, with many studies reporting competitive performance across diverse evaluation protocols and downstream datasets \cite{yao2025foundation}.

Despite rapid progress, the practical value of EEG-FMs remains contested. Recent benchmarks suggest that prior estimates may have been inflated, as EEG-FMs often fail to consistently outperform compact supervised decoders \cite{kastrati2025eeg}. Moreover, no clear scaling law has yet emerged: neither greater model capacity nor larger pretraining corpora reliably translate into better downstream results \cite{xiong2026eegfmbench}. Performance also depends substantially on evaluation protocols. Although full fine-tuning can yield moderately competitive results, strict linear probing often yields only marginal gains over random initialization, or even no reliable advantage over models pretrained on non-EEG modalities \cite{li2026standing, kontras2026neuroatlas}. Feature-aggregation strategies and task-specific prediction heads can also affect downstream evaluation \cite{yang2026eeg}, potentially confounding the assessment of pretrained representations.

\begin{figure}[htbp]
\begin{center}
\includegraphics[width=\linewidth]{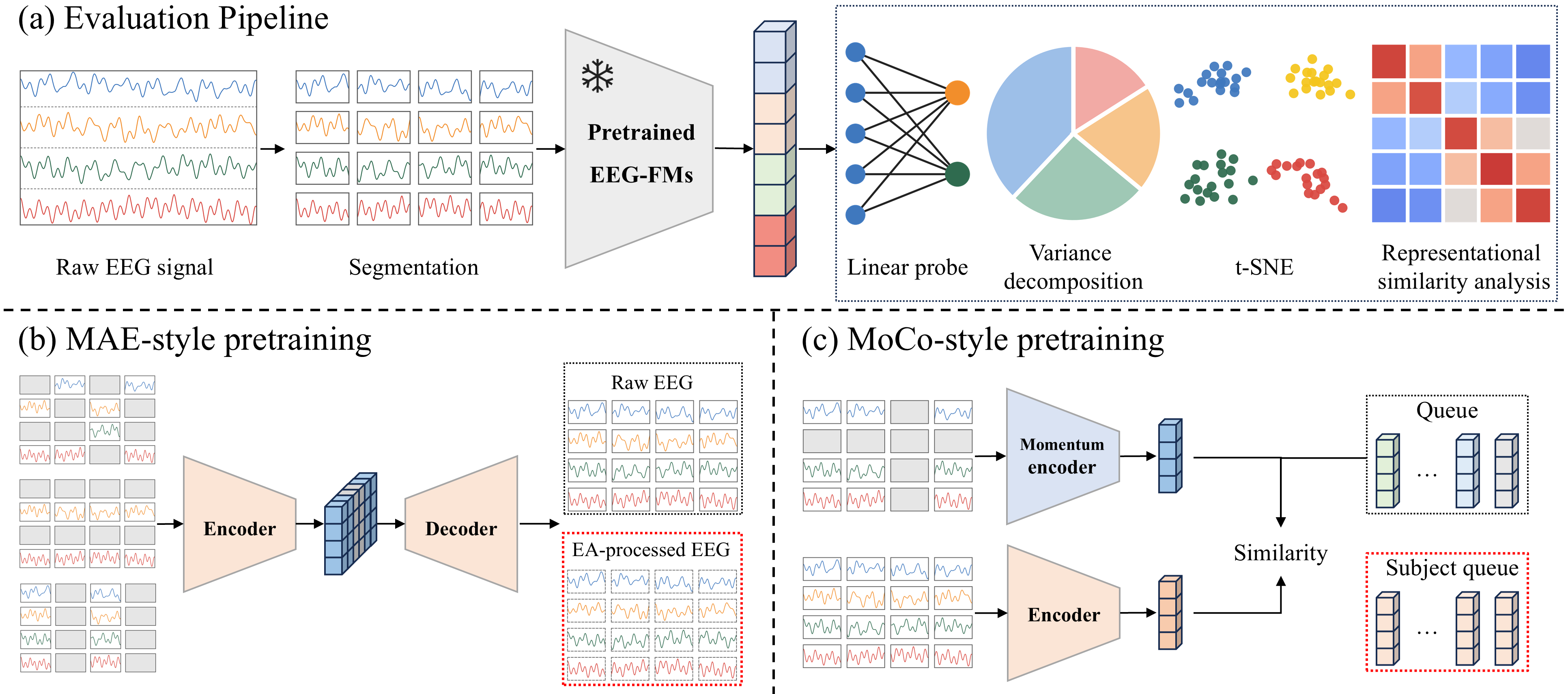}
\end{center}
\caption[Overview of the study.]{%
Overview of the study. (a) Segmented EEG is encoded by frozen EEG-FMs to obtain trial-level representations and evaluated using linear probing, variance decomposition, \textit{t}-SNE, and RSA. (b) Schematic of MAE-style pretraining. (c) Schematic of MoCo-style pretraining.}
\label{fig:1}
\end{figure}

These controversies appear to suggest that, despite substantial resources devoted to self-supervised pretraining, its benefits may lie more in providing a favorable parameter initialization for downstream fine-tuning than in yielding frozen representations that transfer directly to downstream tasks \cite{wang2026eeg}. Relatedly, recent analyses identify an \textit{identity trap} \cite{lin2026identity} in EEG-FMs: task decoding may reflect subject identity features correlated with class labels, rather than transferable task-related information, potentially due to an aperiodic and low-frequency spectral bias induced during pretraining \cite{kommineni2026aperiodic}.

\textbf{Contributions:}
We evaluate representative EEG-FMs across canonical BCI tasks under cross-session population-decoding and strict linear probing protocols, comparing frozen pretrained models with their frozen randomly initialized counterparts and combining variance decomposition, \textit{t}-SNE~\cite{van2008visualizing}, and representational similarity analysis (RSA)~\cite{kriegeskorte2008representational} to characterize the encoding tendencies in frozen representations. We then investigate the mechanisms underlying these tendencies using masked autoencoder (MAE)-style \cite{he2022masked} and momentum contrast (MoCo)-style \cite{he2020momentum} self-supervised models, examining how their optimization objectives may favor \textit{subject identity shortcuts}. Finally, we attempt to constrain these shortcuts under both paradigms and examine whether doing so promotes more transferable task-related representations. An overview of the study is provided in Figure~\ref{fig:1}. Our key findings are as follows:

\textbf{1. EEG-FMs preferentially encode subject identity.}
Across evaluated EEG-FMs, pretraining enhances the decodability and variance contribution of subject identity, without a comparable increase in task-related information.

\textbf{2. Pretraining favors subject identity shortcuts.}
In MAE-style pretraining, reconstruction exploits subject-related spatial structure. In MoCo-style pretraining, within-subject similarity of positive pairs and cross-subject dissimilarity among negative pairs make subject identity an efficient solution.

\textbf{3. EEG-FMs are effective cross-session brainprint identifiers.} 
With only linear probing, frozen pretrained EEG-FMs achieve cross-session biometric identification performance comparable to or better than fully supervised EEG decoding baselines trained from scratch.

\textbf{4. Interventions on shortcuts do not promote task encoding.}
Neither MAE with Euclidean-aligned (EA) \cite{he2019transfer} targets nor MoCo restricted to same-subject negatives yields consistent and sizable task gains. The former fails to suppress subject identity, whereas the latter succeeds yet still does not reliably elicit task semantics.

Prevailing self-supervised paradigms favor subject identity over task-related information, yielding \textit{subject identity shortcuts}. This calls for EEG-specific objectives that explicitly promote transferable task semantics rather than assuming they emerge from reconstruction or cross-view consistency.

\section{Related Work}

Recent EEG-FMs mainly follow two self-supervised paradigms: MAE-style masked modeling and contrastive learning. MAE-style models reconstruct masked continuous EEG signals, as exemplified by CBraMod \cite{wang2025cbramod} and REVE \cite{el2026reve}, whereas LaBraM extends masked modeling to predict discretized neural tokens \cite{jiang2024large}. Contrastive models, such as BIOT \cite{yang2023biot} and CoCoT-EEG \cite{mahuas2026cocot}, learn invariant representations across augmented views. EEGPT \cite{wang2024eegpt} further combines masked reconstruction with representation alignment. Despite differing objectives, these methods assume that self-supervised proxy tasks yield transferable representations that retain task-related neural information from large-scale unlabeled EEG corpora. However, recent benchmarks question this assumption, finding that EEG-FMs do not consistently surpass compact supervised decoders and that their outcomes are highly sensitive to evaluation protocols and downstream prediction heads \cite{kastrati2025eeg, wang2026eeg, yang2026eeg}. A recent representation analysis further suggests that some EEG-FMs preferentially encode subject identity \cite{kommineni2026aperiodic}. Building on these observations, we audit what information is retained in frozen EEG-FM representations and investigate how masked reconstruction and contrastive objectives may give rise to subject identity shortcuts.

\section{Methods}

\subsection{Evaluation of Off-the-Shelf EEG Foundation Models}

In this paper, we evaluate five representative EEG-FMs: BIOT, CBraMod, EEGPT, LaBraM, and REVE. Detailed descriptions of these models are provided in Appendix \ref{appendix:EEG-FMs}. For all evaluations, we use the publicly available Braindecode\footnote{\url{https://braindecode.org}} (v1.5 stable) \cite{aristimunha2025braindecode} implementations with released Hugging Face checkpoints, verified against the official releases.

\subsubsection{Downstream Datasets}

Five canonical BCI datasets serve as downstream datasets: BCI-IV-2a \cite{brunner2008bci},  BigP3BCI-F \cite{PhysioNet-bigp3bci}, Giga-SSVEP \cite{choi2019multi}, SEED-V \cite{liu2021comparing}, and Tsinghua-RSVP \cite{zheng2020cross}, covering motor imagery, P300 speller, steady-state visually evoked potential (SSVEP), emotion recognition, and rapid serial visual presentation (RSVP), respectively (see Appendix~\ref{appendix:downstream-datasets}). All datasets include multiple sessions recorded on different days.

\subsubsection{Evaluation Methods}
\label{sec:evaluation-methods}

All analyses use trial-level representations extracted from frozen pretrained encoders. Following model-specific electrode adaptation, each trial is encoded by the frozen backbone and mapped to a fixed-length representation using a model-specific readout: the \texttt{[CLS]} token or attention pooling when available, and mean pooling of output tokens otherwise.

\textbf{Linear probing (Appendix~\ref{appendix:linear-probing}).}
Under the cross-session population-decoding setting, linear probes compare balanced accuracy (BA) for task label and subject identity decoding between each pretrained EEG-FM and its randomly initialized counterpart.

\textbf{Variance decomposition (Appendix~\ref{appendix:variance-decomposition}).}
For each EEG-FM and its randomly initialized counterpart, we decompose the total variation in squared Euclidean distances across the full dataset into task, subject, their interaction, and residual components.

\textbf{\textit{t}-SNE visualization (Appendix~\ref{appendix:tsne}).}
\textit{t}-SNE visualizes frozen representations of the test set using shared coordinates for task and subject labels, with at most 16 categories per plot for readability.

\textbf{Representational similarity analysis (Appendix~\ref{appendix:rsa}).}
Complementing \textit{t}-SNE, RSA aggregates pairwise cosine similarities of representations into task- and subject-level similarity matrices.

\subsection{Construction of Self-Supervised Pretraining Models}

To examine how MAE-style and MoCo-style pretraining shapes frozen EEG representations, we pretrain EEG-FMs on a multi-source unlabeled corpus and evaluate the resulting representations using the methods in Section~\ref{sec:evaluation-methods}. All experiments are conducted using Python 3.12.13 and PyTorch 2.6.0 with CUDA 12.4 on four NVIDIA A800 GPUs (80 GB).

\subsubsection{Pretraining Datasets}

Pretraining uses an unlabeled corpus comprising 1,583,853 four-second EEG segments from 2,156 subjects, aggregated from HBN \cite{shirazi2024hbn}, M3CV \cite{huang2022m3cv}, Stieger21 \cite{stieger2021continuous}, SEED \cite{zheng2015investigating}, SEED-VII \cite{jiang2024seed}, TSU-Benchmark \cite{wang2016benchmark}, and XDU-RSVP \cite{zhang2025boosting}; details are provided in Appendix~\ref{appendix:pretraining-datasets}. Neither the downstream datasets nor their subjects were included in the pretraining corpus.

\subsubsection{Construction of MAE- and MoCo-Style Models}

To examine reconstruction-based self-supervised learning, we train a series of MAE-style EEG-FMs using a shared Vision Transformer (ViT) backbone \cite{dosovitskiy2020image} and a deliberately simple MAE objective \cite{he2022masked}. Rather than varying architecture, capacity, or corpus scale, we vary the masking strategy and ratio: random token masking (\(\rho\in[0.1,0.995]\)) versus spatial and temporal masking (\(\rho\in[0.5,0.95]\)). Details are provided in Appendix~\ref{appendix:mae-style-model}. We further examine whether MAE-style representational properties persist under contrastive pretraining, for which negative-sample selection is central. Among the publicly released EEG-FMs, BIOT is the only contrastive model, but it uses only mini-batch negatives. We therefore train a MoCo-style EEG-FM \cite{he2020momentum}, which aligns partially observed query views with full-signal key views using a momentum-updated encoder and a negative queue. Details are provided in Appendix~\ref{appendix:moco-style-model}.

\subsection{Cross-Session Biometric Identification}
To assess whether EEG-FMs support biometric identification across recording sessions, we evaluate cross-session brainprint identification on all five downstream datasets. Biometric identification uses anonymized subject labels in a closed-set setting, without inferring real-world identities. We compare frozen pretrained EEG-FMs with linear probes against four fully supervised baselines trained from
scratch: EEGNet~\cite{lawhern2018eegnet}, Deep4Net~\cite{schirrmeister2017deep}, SPaRCNet~\cite{jing2023development}, and EEG Conformer~\cite{song2022eeg}. Details appear in Appendix~\ref{appendix:biometric-identification}.

\subsection{Interventions on Subject Identity Shortcuts}

To constrain subject identity shortcuts, we modify reconstruction targets in MAE and negative-sample construction in MoCo. For MAE, Euclidean alignment (EA) \cite{he2019transfer} is applied to reconstruction targets, while the encoder receives the original EEG signal, thereby attenuating subject-specific channel covariance structure in the target. For MoCo, negative keys are drawn only from the queue associated with the query subject, preventing positive--negative separation by cross-subject differences. Details are provided in Appendices~\ref{appendix:ea-mae} and~\ref{appendix:same-subject-moco}, respectively.

\section{Results}

\subsection{EEG-FMs Preferentially Encode Subject Identity}

\begin{figure}[htbp]
\begin{center}
\includegraphics[width=\linewidth]{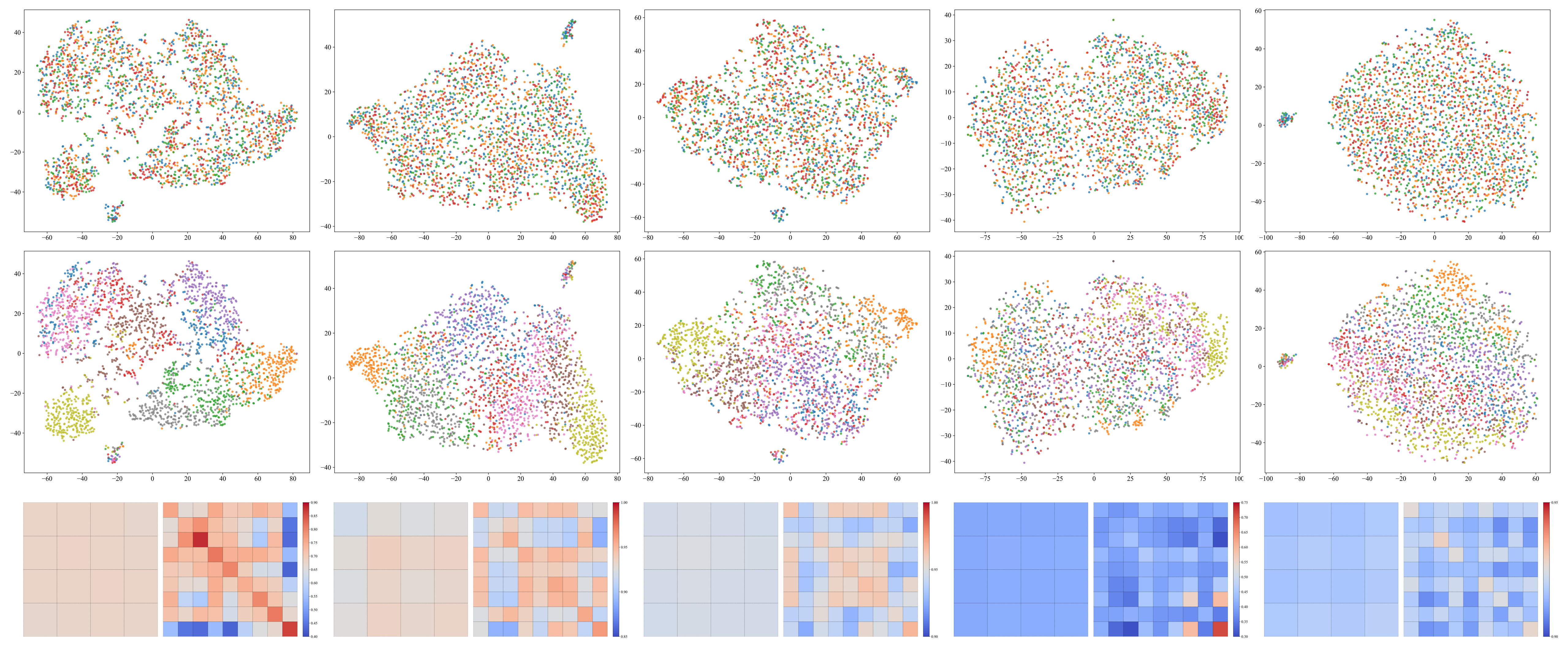}
\end{center}
\caption[\textit{t}-SNE and RSA of frozen representations on BCI-IV-2a]{%
\textit{t}-SNE and RSA of frozen EEG-FM representations on BCI-IV-2a. Columns show BIOT, CBraMod, EEGPT, LaBraM, and REVE from left to right. The top two rows show shared \textit{t}-SNE coordinates colored by task labels and subject identity, respectively; the bottom row shows the corresponding task (left) and subject (right) RSA matrices. Best viewed via zoom-in.}
\label{fig:2-1}
\end{figure}

Table~\ref{tab:eegfm-bci-iv-2a} and Figure~\ref{fig:2-1} present the quantitative results and representation visualizations on BCI-IV-2a. Results for all remaining datasets are provided in Appendix~\ref{appendix:off-the-shelf-evaluation} for completeness.

\textbf{Linear probing.}
Under random initialization and pretraining, subject identity is decodable well above chance from frozen representations, indicating readily distinguishable subject information. Task decoding is more dataset-dependent: although some model--dataset pairs perform modestly above chance, outcomes vary substantially across models and datasets. Absolute BA values are not directly comparable across datasets with different numbers of task classes and subjects.

We therefore assess pretraining-induced changes relative to randomly initialized models. With the backbone architecture and linear probe setup fixed, pretraining increases task BA in 17 of the 25 model--dataset pairs and decreases it in the remaining 8 pairs. The gains are generally marginal: 10 of the 17 increases are no greater than two percentage points, and the median increase across all pairs is 1.00 percentage point. On some datasets, task BA after pretraining remains only slightly above chance, further indicating limited task-decoding performance. In contrast, subject BA increases in 24 of the 25 pairs, with a median increase of 16.52 percentage points. These differences arise under matched backbone architectures and linear probe configurations and are therefore attributable to differences in parameter values. Overall, pretraining consistently increases the linear decodability of subject identity without a corresponding, consistent gain in task decodability. Pretrained models also show similar task and subject BA rankings on BCI-IV-2a, Giga-SSVEP, and SEED-V, suggesting a possible correlation, yet five models are insufficient for robust statistical inference.

\begin{table*}[htbp]
\caption{linear probe and variance decomposition of frozen representations on BCI-IV-2a.}
\label{tab:eegfm-bci-iv-2a}
\centering
\small
\setlength{\tabcolsep}{8pt}
\renewcommand{\arraystretch}{1.0}
\begin{tabular}{llcccccc}
\toprule
\textbf{Model} & \textbf{Parameter} & \textbf{Task BA} & \textbf{Subject BA}
& \(\mathbf{P_{\mathrm{task}}}\) & \(\mathbf{P_{\mathrm{subj}}}\)
& \(\mathbf{P_{\mathrm{inter}}}\) & \(\mathbf{P_{\mathrm{res}}}\) \\
\midrule
\multicolumn{2}{l}{Chance level} & 0.250 & 0.111 & -- & -- & -- & -- \\
\addlinespace
\multirow{2}{*}{BIOT}
& RandomInit & 0.315 & \textbf{0.735} & \textbf{0.0050} & 0.3797 & 0.0064 & \textbf{0.6090} \\
& Pretrained & \textbf{0.327} & 0.724 & 0.0040 & \textbf{0.3806} & \textbf{0.0073} & 0.6082 \\
\addlinespace
\multirow{2}{*}{CBraMod}
& RandomInit & 0.274 & 0.263 & 0.0012 & 0.0158 & \textbf{0.0065} & \textbf{0.9765} \\
& Pretrained & \textbf{0.287} & \textbf{0.419} & \textbf{0.0035} & \textbf{0.2782} & 0.0047 & 0.7136 \\
\addlinespace
\multirow{2}{*}{EEGPT}
& RandomInit & 0.274 & 0.531 & 0.0015 & 0.0396 & 0.0052 & \textbf{0.9538} \\
& Pretrained & \textbf{0.294} & \textbf{0.657} & \textbf{0.0036} & \textbf{0.2103} & \textbf{0.0083} & 0.7779 \\
\addlinespace
\multirow{2}{*}{LaBraM}
& RandomInit & 0.278 & 0.225 & \textbf{0.0014} & 0.0102 & \textbf{0.0060} & \textbf{0.9824} \\
& Pretrained & \textbf{0.296} & \textbf{0.586} & 0.0011 & \textbf{0.1049} & 0.0057 & 0.8883 \\
\addlinespace
\multirow{2}{*}{REVE}
& RandomInit & 0.319 & 0.339 & \textbf{0.0032} & 0.0259 & \textbf{0.0092} & \textbf{0.9616} \\
& Pretrained & \textbf{0.362} & \textbf{0.845} & 0.0025 & \textbf{0.0763} & 0.0059 & 0.9154 \\
\bottomrule
\end{tabular}
\vspace{3pt}
\parbox{0.95\textwidth}{\footnotesize
\textit{Note:} BA denotes balanced accuracy. \(P_{\mathrm{task}}\), \(P_{\mathrm{subj}}\), \(P_{\mathrm{inter}}\), and \(P_{\mathrm{res}}\) denote task, subject, interaction, and residual variance proportions, respectively. Bold indicates the larger value in each model pair.}
\end{table*}

\textbf{Variance decomposition.}
Variance decomposition complements linear probing by quantifying variation in the representation space. Across all 25 model--dataset pairs, \(P_{\mathrm{task}}\) is lower than \(P_{\mathrm{subj}}\) and \(P_{\mathrm{res}}\), and in 22 pairs it is also lower than \(P_{\mathrm{inter}}\). Thus, the shared task effect accounts for a limited proportion of variation, often less than that associated with subject--task interactions.

Randomly initialized representations are dominated by residual variation, with smaller proportions associated with subject identity and task labels. After pretraining, \(P_{\mathrm{task}}\) increases in 14 model--dataset pairs and decreases in the remaining 11 pairs, with a median increase of 0.02 percentage points across all 25 pairs. In contrast, \(P_{\mathrm{subj}}\) increases and \(P_{\mathrm{res}}\) decreases in 24 of the 25 pairs, with median changes of +10.04 and -10.60 percentage points, respectively. BIOT on SEED-V is the sole exception: its already high \(P_{\mathrm{subj}}\) decreases slightly, while \(P_{\mathrm{res}}\) increases. Pretraining therefore generally shifts the relative variation toward subject identity, without a consistent increase in the proportion associated with the shared task effect.

\textbf{\textit{t}-SNE and RSA.}
In the shared \textit{t}-SNE embeddings, trials colored by task are largely intermixed, whereas those colored by subject form more distinct local clusters. The corresponding RSA matrices show limited task-wise diagonal structure but pronounced heterogeneity across subject pairs. Although descriptive, these patterns align with the linear probing and variance decomposition results, indicating substantial subject-related structure in the frozen representations.

\subsection{Spatiotemporal Reconstruction Asymmetry in MAE-Style Pretraining}

\begin{figure}[htbp]
    \centering
    \begin{subfigure}[b]{0.55\linewidth}
        \centering
        \includegraphics[width=\linewidth]{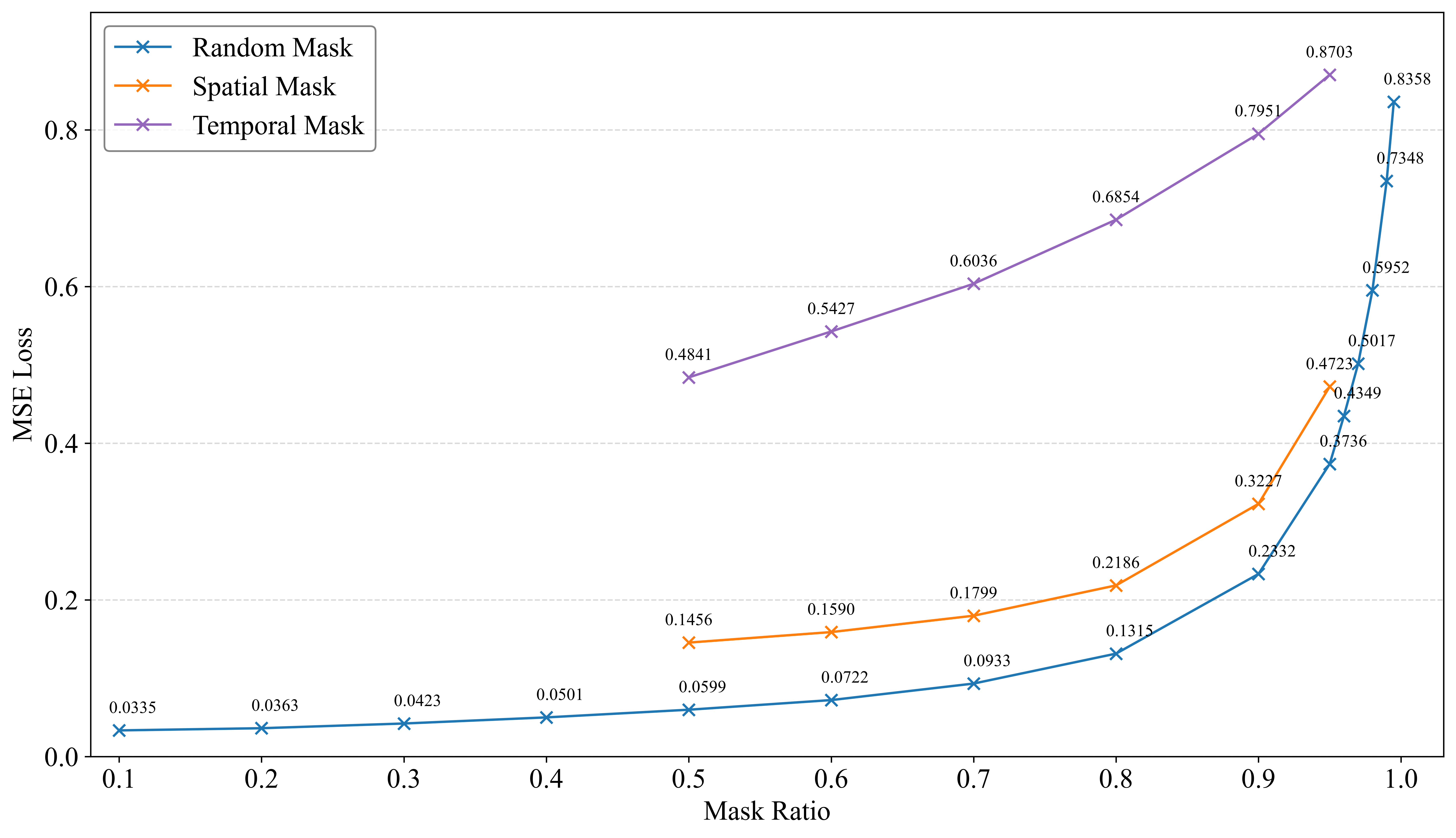}
        \caption{MSE loss under different masking configurations.}
        \label{fig:3-1}
    \end{subfigure}
    \hfill
    \begin{subfigure}[b]{0.4\linewidth}
        \centering
        \includegraphics[width=\linewidth]{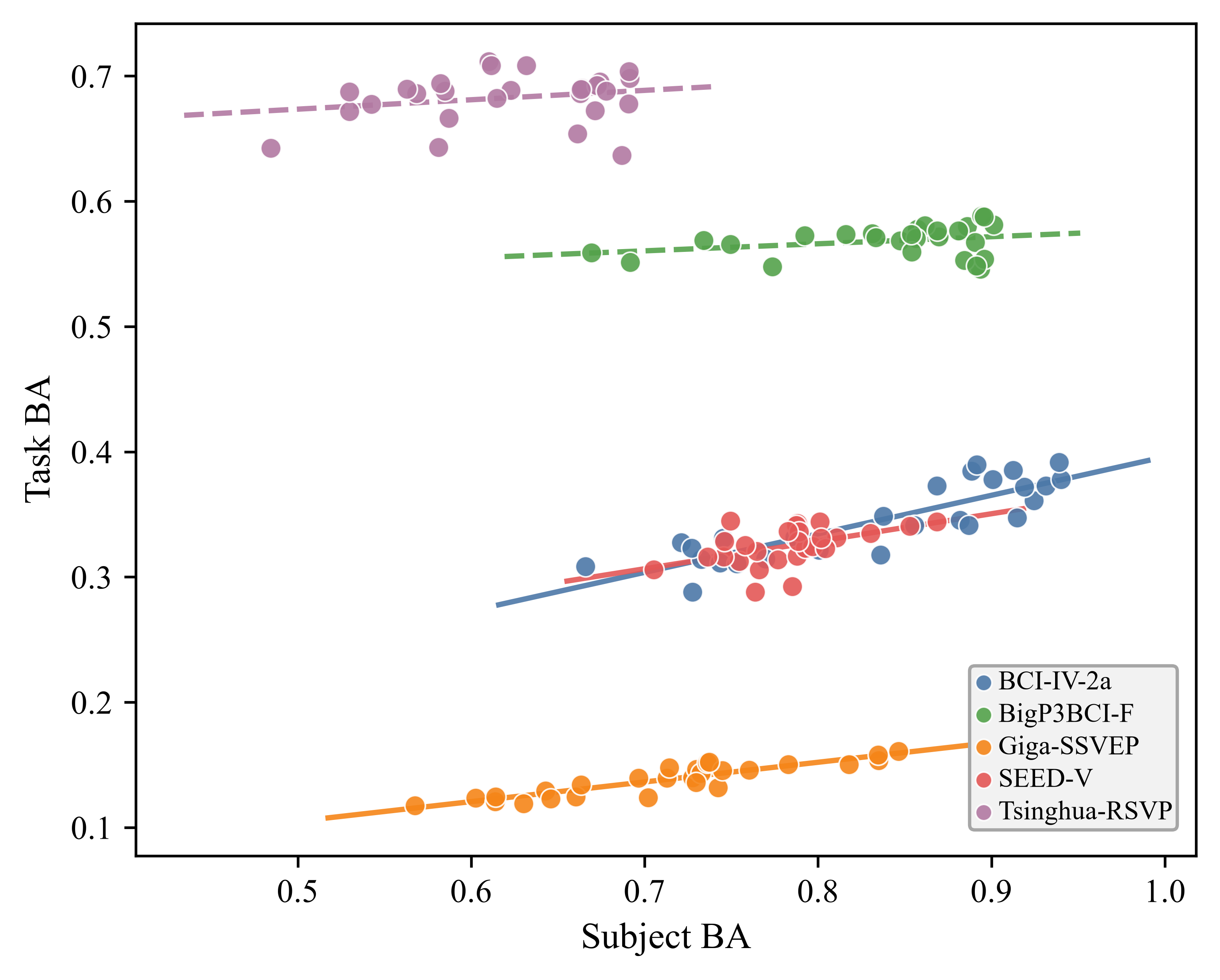}
        \caption{Task--subject decoding correlation}
        \label{fig:3-2}
    \end{subfigure}
\caption{Effects of masking configurations on MAE pretraining and linear probe performance. In (b), solid and dashed lines denote significant and non-significant Pearson correlations (\(p<0.05\)).}
\label{fig:3}
\end{figure}

To examine the origin of subject identity encoding in MAE-style models, we pretrain models with varied masking strategies and ratios. As shown in Figure~\ref{fig:3-1}, validation reconstruction loss increases monotonically with the masking ratio under all strategies, consistent with standard MAE behavior in vision. At matched masking ratios, both spatial and temporal masking incur higher loss than random masking; temporal masking is markedly harder, with its loss at \(\rho=0.5\) comparable to that of random masking near \(\rho=0.97\). These results reveal a spatiotemporal reconstruction asymmetry.

We evaluate frozen representations across masking configurations; detailed results are provided in Appendix~\ref{appendix:mae-evaluation}. Under random masking, task BA peaks at \(\rho=0.80\)--\(0.97\) across the five datasets, exceeding the \(0.75\) ratio commonly used in visual MAE \cite{he2022masked} and reflecting the high redundancy of EEG. In contrast, spatial and temporal masking typically reach peak task BA at lower ratios, but the optimal ratio varies across datasets and masking strategies. Despite a substantially smaller corpus and model capacity than REVE, the strongest evaluated EEG-FM, our MAE-style models can match or exceed its task BA under suitable masking configurations. For example, random masking at \(\rho=0.95\) achieves a task BA of \(0.343\) on SEED-V, exceeding REVE's \(0.309\). In the absence of a clear EEG-FM scaling law, these results indicate that masking configuration materially shapes frozen-representation decodability. Yet, relative to same-architecture random initialization, pretraining yields smaller gains in task decoding than in subject decoding. Across the five datasets, the median gains are 4.11 and 45.44 percentage points, respectively. Pretraining thus again preferentially enhances the linear decodability of subject identity.

\begin{figure}[htbp]
\begin{center}
\includegraphics[width=\linewidth]{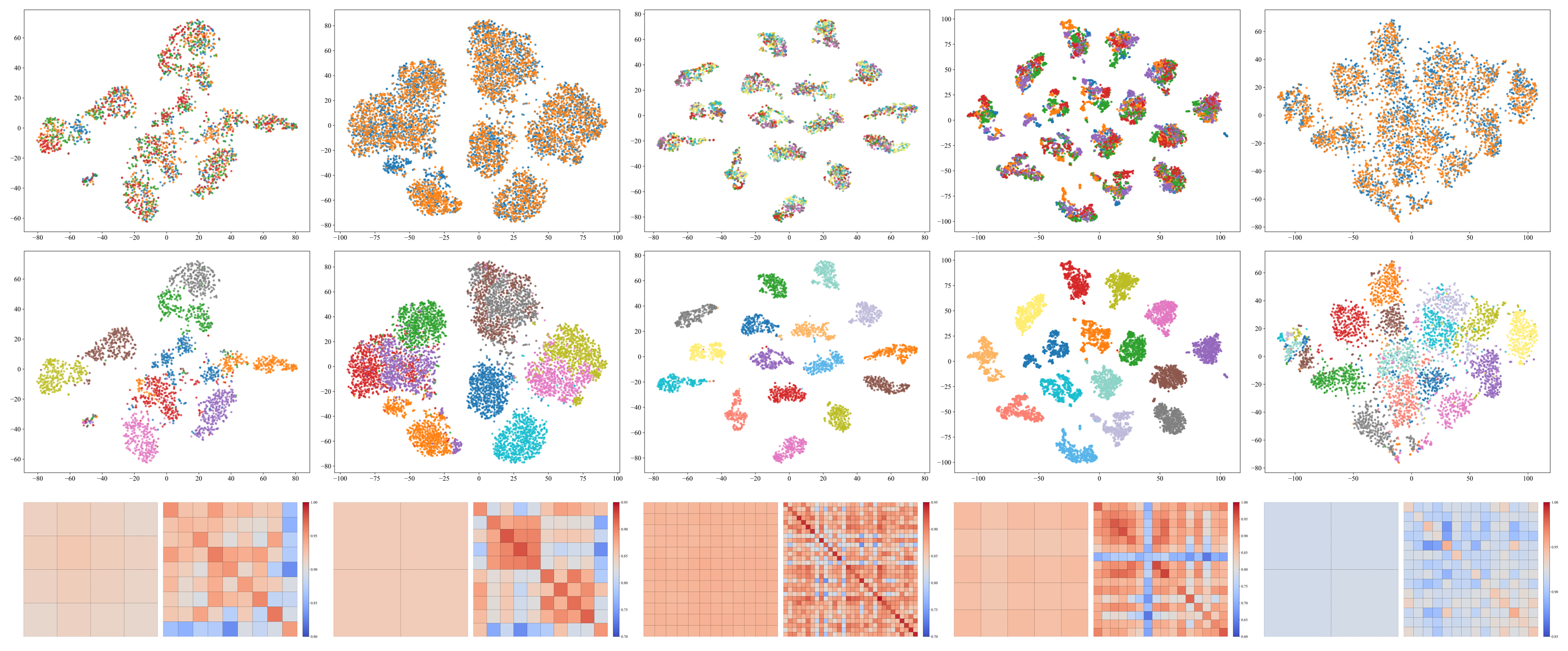}
\end{center}
\caption[\textit{t}-SNE and RSA of task-BA-optimal representations]{%
\textit{t}-SNE and RSA of task-BA-optimal representations. From left to right: BCI-IV-2a (temporal masking, \(\rho=0.8\)), BigP3BCI-F (temporal masking, \(\rho=0.6\)), Giga-SSVEP (spatial masking, \(\rho=0.7\)), SEED-V (spatial masking, \(\rho=0.5\)), and Tsinghua-RSVP (temporal masking, \(\rho=0.5\)).}
\label{fig:4}
\end{figure}

Figure~\ref{fig:3-2} plots task against subject BA across masking configurations. Pearson correlations are positive and significant for BCI-IV-2a (\(r=0.858\), \(p<0.001\), \(\beta=0.308\)), Giga-SSVEP (\(r=0.902\), \(p<0.001\), \(\beta=0.157\)), and SEED-V (\(r=0.497\), \(p=0.008\), \(\beta=0.220\)); all three remain significant after Bonferroni correction. These results support the previously suggested correlation on these datasets. The correlations are not significant for BigP3BCI-F (\(r=0.300\), \(p=0.128\), \(\beta=0.056\)) or Tsinghua-RSVP (\(r=0.224\), \(p=0.261\), \(\beta=0.075\)). Variance decomposition complements this pattern. Across configurations, \(P_{\mathrm{task}}\) is substantially lower than \(P_{\mathrm{subj}}\), and is also below \(P_{\mathrm{inter}}\) in \(80\%\) of cases. Relative to random initialization, \(P_{\mathrm{subj}}\) rises and \(P_{\mathrm{res}}\) falls in every configuration, whereas \(P_{\mathrm{task}}\) rises in roughly \(76\%\) of cases. Figure~\ref{fig:4} visualizes frozen representations from the task-BA-optimal MAE-style configuration on each dataset. Task-colored \textit{t}-SNE embeddings remain mixed, and task-wise RSA matrices lack consistent diagonal structure. In contrast, subject-colored \textit{t}-SNE embeddings form clearer local clusters, while subject RSA matrices exhibit more heterogeneous pairwise similarities.

Taken together, although some masking configurations yield state-of-the-art task-probe performance, these gains co-occur with a shift in representational variation toward subject identity, rather than consistent increases in shared task-related variation.

\begin{figure}[htbp]
    \centering
    \begin{subfigure}[b]{0.32\linewidth}
        \centering
        \includegraphics[width=\linewidth]{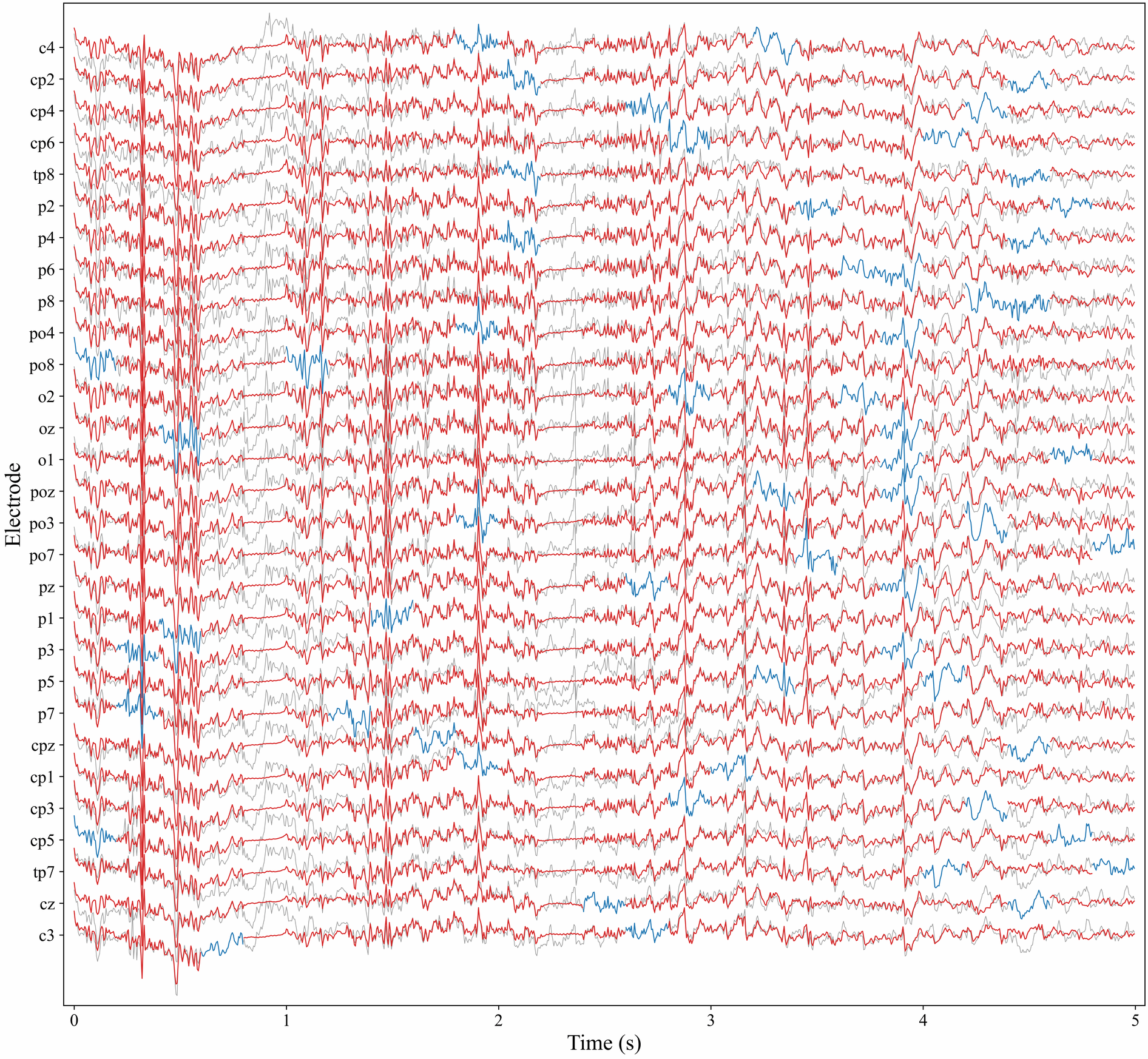}
        \caption{Random masking (\(\rho=0.95\))}
        \label{fig:5-1}
    \end{subfigure}
    \hfill
    \begin{subfigure}[b]{0.32\linewidth}
        \centering
        \includegraphics[width=\linewidth]{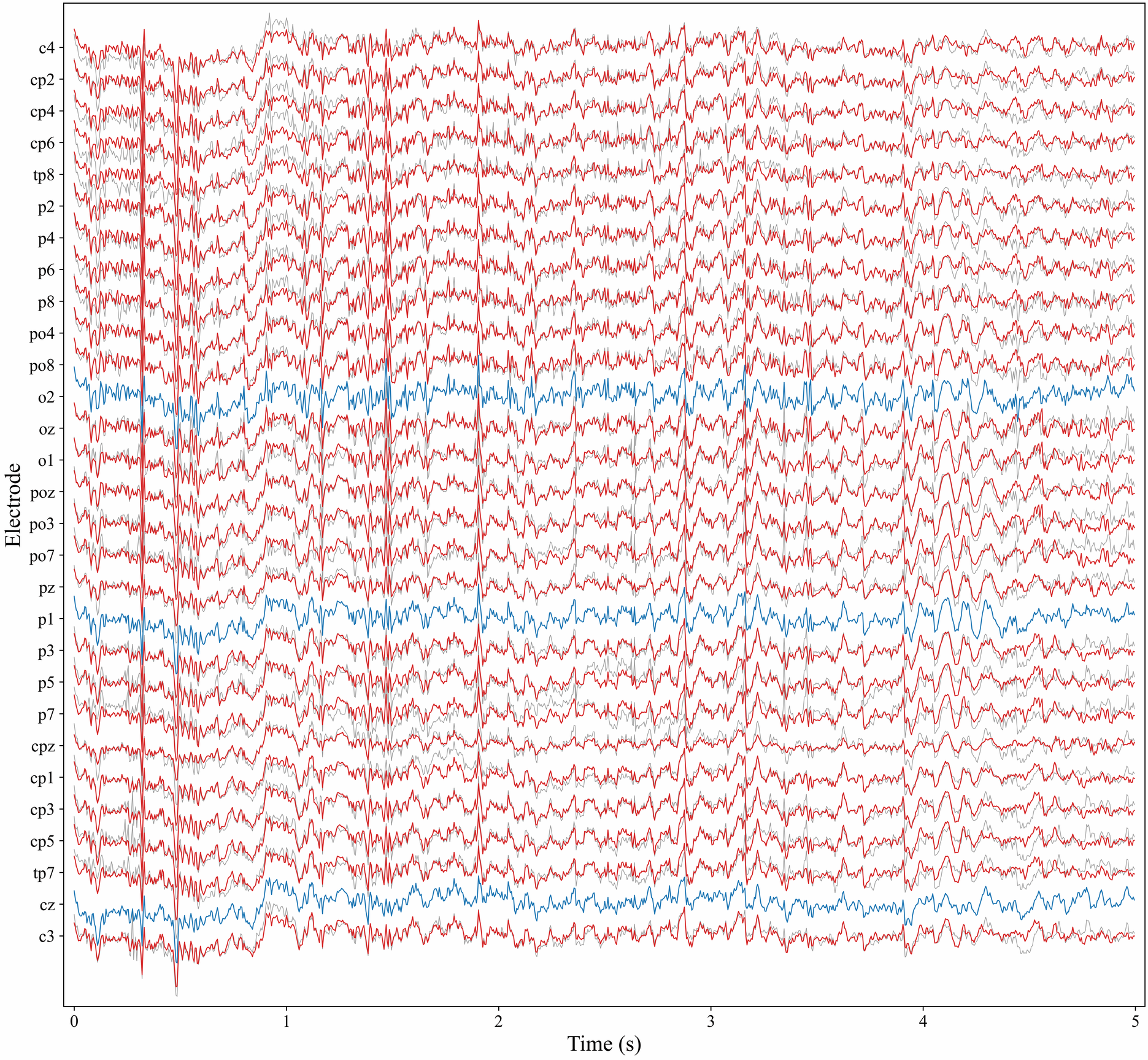}
        \caption{Spatial masking (\(\rho=0.9\))}
        \label{fig:5-2}
    \end{subfigure}
    \hfill
    \begin{subfigure}[b]{0.32\linewidth}
        \centering
        \includegraphics[width=\linewidth]{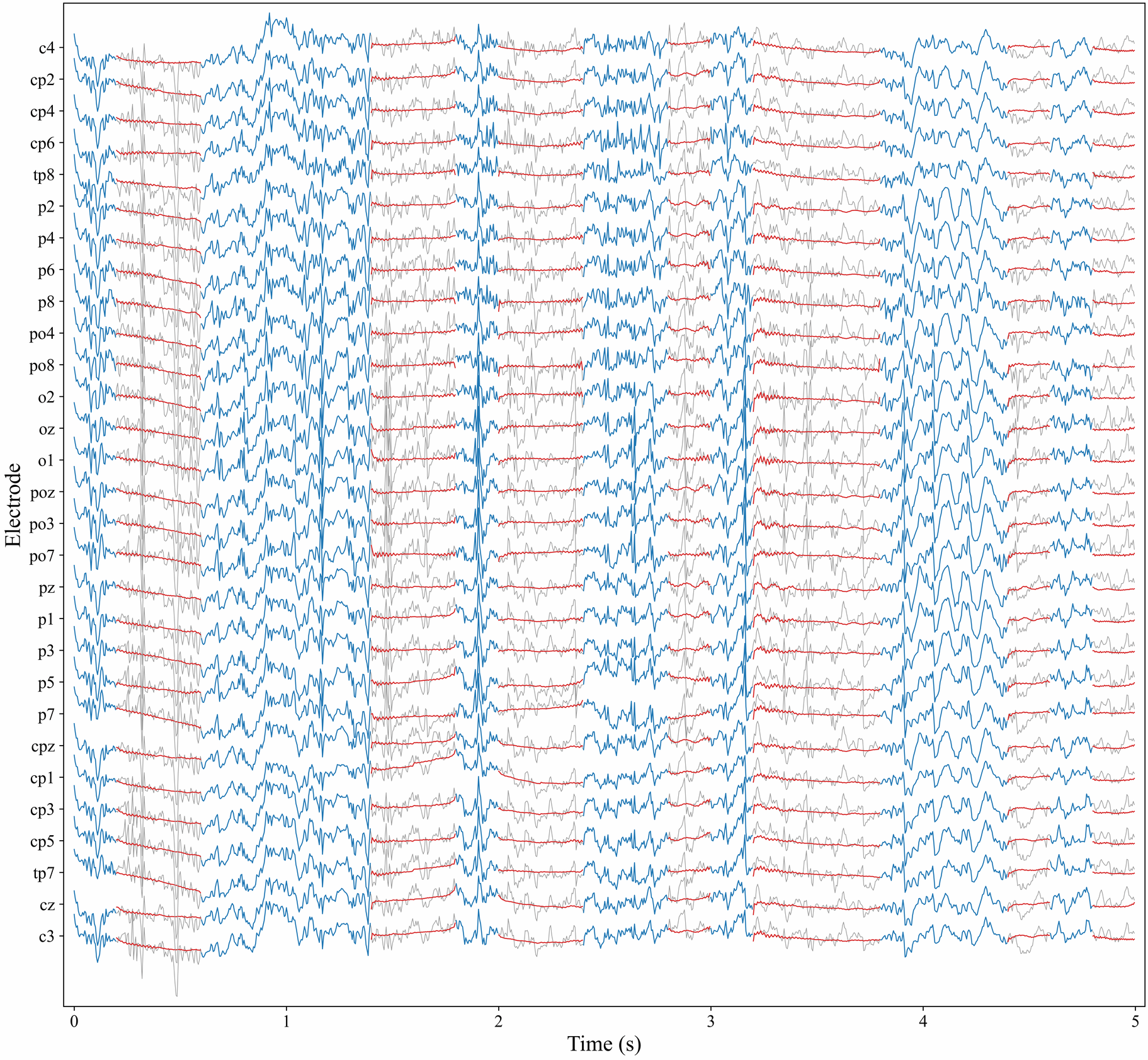}
        \caption{Temporal masking (\(\rho=0.5\))}
        \label{fig:5-3}
    \end{subfigure}
\caption{EEG reconstruction examples under three masking strategies. Gray, blue, and red traces indicate the original signal, visible segments, and masked-segment reconstructions, respectively.}
\label{fig:5}
\end{figure}

Prior work attributes subject identity encoding in EEG-FMs to aperiodic low-frequency activity or a \(1/f\) spectral bias \cite{kommineni2026aperiodic}. Our reconstruction-loss results suggest this account may be incomplete. To characterize what different masking strategies preserve, we use the retained decoders to visualize reconstructions from representative MAE-style models. Figure~\ref{fig:5} shows an SSVEP example. Under random and spatial masking, temporal dynamics, including fine high-frequency waveforms, appear well recovered when sufficient electrodes remain visible. In contrast, temporal masking occludes concurrent spatial information, forcing inference from temporal context alone. Reconstruction is visibly poorer in this setting, even for low-frequency components.

These observations suggest a possible mechanism: spatial redundancy may make cross-channel information particularly effective for EEG reconstruction, whereas transient and temporal non-stationarity may limit inference from surrounding segments. Volume conduction induces correlations among scalp channels, allowing missing signals to be inferred from visible channels. Such correlations may also reflect individual differences in head anatomy, tissue conductivity, and electrode placement. MAE-style pretraining may therefore preferentially exploit subject-specific spatial cues as a shortcut for reconstruction.

\subsection{Individual Differences in MoCo-Style Pretraining}

Compared with masked reconstruction, subject identity encoding in contrastive pretraining arises more directly from positive--negative pair construction. Our variance decomposition shows that even randomly initialized models contain substantially more subject-related than task-related variation. Contrastive learning aligns two views of the same trial while separating them from negative trials. When most negative pairs are cross-subject in a large multi-subject corpus, subject differences may facilitate both positive-pair consistency and negative-pair separation, furnishing an efficient shortcut for the contrastive objective.

BIOT exhibits this tendency with mini-batch negatives; Appendix~\ref{appendix:moco-evaluation} shows that it persists under queue-based MoCo. Relative to random initialization, MoCo increases both task and subject BA across all five downstream datasets, with median gains of 3.67 and 36.71 percentage points, respectively. It also increases \(P_{\mathrm{subj}}\) on all five datasets, while \(P_{\mathrm{task}}\) increases on four and decreases on one. \textit{t}-SNE and RSA likewise show clearer structure by subject identity than by task labels. This pattern is thus not tied to a particular architecture or negative-pool size, but reflects the utility of subject identity for positive-pair consistency and cross-subject negative separation.

\subsection{Effective Cross-Session Biometric Identification with EEG-FMs}

Table~\ref{tab:biometric-identification} reports cross-session biometric identification results. We compare four supervised baselines trained from scratch, five released EEG-FMs, and our pretrained MAE-style model (random masking at \(\rho=0.90\)) and MoCo-style model. All pretrained models are evaluated using frozen representations and linear probes.

\begin{table*}[htbp]
\caption{Comparison of cross-session biometric identification performance.}
\label{tab:biometric-identification}
\centering
\small
\setlength{\tabcolsep}{1pt}
\renewcommand{\arraystretch}{1.0}
\begin{tabular}{lcccccccccc}
\toprule
\multirow{2}{*}{\textbf{Model}}
& \multicolumn{2}{c}{\textbf{BCI-IV-2a}}
& \multicolumn{2}{c}{\textbf{BigP3BCI-F}}
& \multicolumn{2}{c}{\textbf{Giga-SSVEP}}
& \multicolumn{2}{c}{\textbf{SEED-V}}
& \multicolumn{2}{c}{\textbf{Tsinghua-RSVP}} \\
\cmidrule(lr){2-3}
\cmidrule(lr){4-5}
\cmidrule(lr){6-7}
\cmidrule(lr){8-9}
\cmidrule(lr){10-11}
& \textbf{BA} & \textbf{Params (k)}
& \textbf{BA} & \textbf{Params (k)}
& \textbf{BA} & \textbf{Params (k)}
& \textbf{BA} & \textbf{Params (k)}
& \textbf{BA} & \textbf{Params (k)} \\
\midrule
Chance level
& 0.111 & -- & 0.100 & -- & 0.033 & -- & 0.063 & -- & 0.071 & -- \\
\midrule
\multicolumn{11}{l}{\textit{Supervised baselines trained from scratch}} \\
EEGNet
& 0.907 & 5.1
& 0.887 & 2.3
& 0.586 & 13.7
& 0.476 & 8.5
& 0.236 & 3.5 \\
Deep4Net
& 0.900 & 286.3
& 0.862 & 480.0
& 0.582 & 314.2
& 0.419 & 318.3
& 0.297 & 654.4 \\
SPaRCNet
& 0.951 & 993.1
& 0.920 & 691.0
& 0.592 & 1078.2
& 0.574 & 1090.3
& 0.471 & 787.0 \\
EEG Conformer
& \textbf{0.974} & 646.4
& \textbf{0.921} & 227.2
& 0.708 & 664.7
& 0.613 & 710.6
& 0.389 & 300.9 \\
\midrule
\multicolumn{11}{l}{\textit{Released EEG-FMs with linear probes}} \\
BIOT
& 0.724 & 2.3
& 0.629 & 2.6
& 0.573 & 7.7
& 0.707 & 4.1
& 0.452 & 3.6 \\
CBraMod
& 0.419 & 1.8
& 0.526 & 2.0
& 0.243 & 6.0
& 0.453 & 3.2
& 0.339 & 2.8 \\
EEGPT
& 0.657 & 4.6
& 0.616 & 5.1
& 0.500 & 15.4
& 0.694 & 8.2
& 0.421 & 7.2 \\
LaBraM
& 0.586 & 1.8
& 0.513 & 2.0
& 0.432 & 6.0
& 0.572 & 3.2
& 0.401 & 2.8 \\
REVE
& 0.845 & 4.6
& 0.808 & 5.1
& 0.700 & 15.4
& 0.768 & 8.2
& 0.518 & 7.2 \\
\midrule
\multicolumn{11}{l}{\textit{Our pretrained models with linear probes}} \\
MAE-style
& 0.924 & 2.3
& 0.891 & 2.6
& \textbf{0.730} & 7.7
& \textbf{0.797} & 4.1
& \textbf{0.674} & 3.6 \\
MoCo-style
& 0.698 & 2.3
& 0.641 & 2.6
& 0.515 & 7.7
& 0.704 & 4.1
& 0.537 & 3.6 \\
\bottomrule
\end{tabular}

\vspace{3pt}
\parbox{0.98\textwidth}{\footnotesize
\textit{Note:} BA denotes subject identity balanced accuracy. Params denotes the number of trainable parameters, in thousands. The best BA for each dataset is shown in bold.}
\end{table*}

Performance varies across datasets. On BCI-IV-2a and BigP3BCI-F, our MAE-style model achieves subject BA values of \(0.924\) and \(0.891\) using linear probes with only \(2.3\) k and \(2.6\) k trainable parameters, outperforming EEGNet and Deep4Net trained from scratch while remaining slightly below EEG Conformer and SPaRCNet, the two best-performing models, both of which require hundreds of thousands of trainable parameters. On Giga-SSVEP, SEED-V, and Tsinghua-RSVP, our MAE-style model achieves the highest subject BA among all compared models (\(0.730\), \(0.797\), and \(0.674\), respectively), with fewer trainable parameters than the supervised baselines. Among the released EEG-FMs, REVE achieves the highest subject BA on all five datasets. These results suggest that well-pretrained EEG representations can support effective cross-session biometric identification with parameter-efficient linear probes.

\subsection{Interventions on shortcuts do not promote task decoding}

To test whether constraining subject identity shortcuts strengthens task-related information, we use MAE with EA reconstruction targets (EA-MAE) and MoCo restricted to same-subject negatives (SSN-MoCo). However, neither intervention promotes task decoding. Figure~\ref{fig:9} summarizes changes in linear probe BA, with detailed evaluations provided in Appendix~\ref{appendix:intervention}.

\begin{figure}[htbp]
\begin{center}
\includegraphics[width=0.9\linewidth]{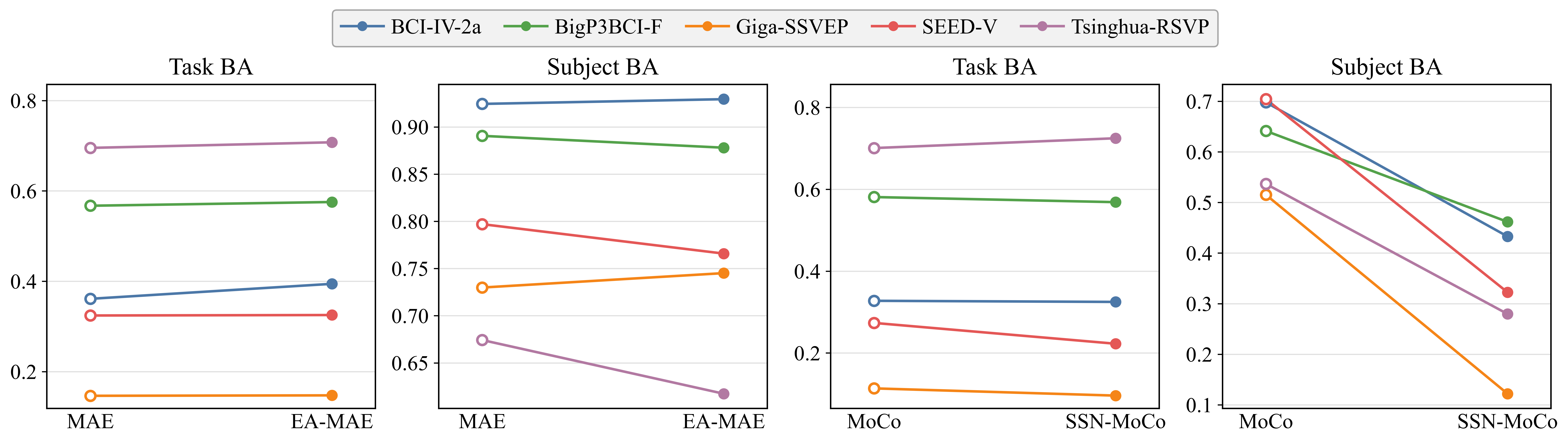}
\end{center}
\caption[Effects of shortcut interventions on task and subject decoding.]{%
Effects of shortcut interventions on task and subject decoding.}
\label{fig:9}
\end{figure}

For EA-MAE, subject identity remains readily decodable. Although EA aligns subject-level average second-order spatial covariance, trial-specific covariance deviations, higher-order statistics, and temporal dynamics remain. Reconstruction pretraining can therefore still exploit residual subject-specific regularities that reduce reconstruction loss.

For SSN-MoCo, both subject BA and \(P_{\mathrm{subj}}\) decrease across all five datasets, confirming that the negative sample constraint weakens subject identity encoding. However, task BA and \(P_{\mathrm{task}}\) decrease on four datasets and increase slightly on Tsinghua-RSVP. The reduction in \(P_{\mathrm{subj}}\) is accompanied by an increase in \(P_{\mathrm{res}}\) across all five datasets, which may reflect a shift toward trial-specific and view-consistent variation, such as waveform details and artifacts. As this intervention also changes the source, number, and diversity of negatives, the results show only that constraining subject identity alone does not automatically strengthen task decoding.

\section{Discussion}

Across four complementary analyses, the evaluated EEG-FMs yield frozen representations in which subject identity is more readily decodable than task labels: relative to matched random initialization, pretraining consistently improves subject decoding and generally increases subject-related variation, without stable task-related gains. These findings caution against treating strong fine-tuned performance obtained with flattened token sequences and complex prediction heads as direct evidence of transferable task semantics. EEG-FM-Bench reports gradient conflicts between reconstruction objectives and downstream tasks \cite{xiong2026eegfmbench}, while another study shows that a purely multilayer perceptron achieves strong EEG decoding performance \cite{zhang2026few}. Together, these findings raise the possibility that high fine-tuned performance partly reflects task-specific adaptation capacity rather than task-related information acquired during pretraining.

MAE-style pretraining further shows that suitable masking configurations can yield representations in which subject identity is highly decodable, indicating that self-supervised EEG pretraining can reliably acquire biometric semantic factors. In contrast, task decoding varies across masking configurations. Although some configurations achieve task-probe performance competitive with or exceeding that of current EEG-FMs, this alone does not establish stronger task-related representations. Higher task BA tends to coincide with higher subject BA. Together with the typically larger subject--task interaction than task-attributable variance, this pattern is consistent with an identity trap: task-related variation may depend on subject identity rather than being shared consistently across subjects. This association is stronger on the motor imagery, SSVEP, and emotion recognition datasets than on the two P300-based datasets. One possible explanation is that the former tasks can involve discriminative spatial patterns, which may become entangled with subject-specific cues~\cite{ramoser2000optimal,wu2022investigating}. In contrast, P300 decoding relies on time- and phase-locked responses~\cite{ming2010time}, potentially weakening this spatial entanglement.

MoCo-style pretraining exhibits a similar overall tendency but produces weaker subject identity encoding than MAE-style pretraining with the same backbone. Compared with mini-batch contrastive learning, MoCo maintains a larger negative queue, potentially increasing the number of same-subject negatives encountered during training. We speculate that these negatives become relatively hard: although they may constitute only a small fraction of the queue, their gradients may become increasingly influential as training progresses. Meanwhile, distinguishing cross-subject negatives using subject identity may provide diminishing training signals.

The strong subject identity encoding observed in EEG-FMs may benefit biometric applications. In cross-session brainprint identification, our frozen MAE-style model with a linear probe achieves performance comparable to or better than fully supervised EEG baselines trained from scratch, while requiring fewer trainable parameters. The released EEG-FMs also show varying identification performance, with REVE performing particularly well. These results suggest that well-pretrained EEG-FMs retain subject-discriminative information across recording sessions. Future work could examine how biometric performance scales with pretraining corpus size and model capacity, and whether these findings extend to biometric authentication under broader conditions.

The intervention results underscore the persistence of subject identity information and show that suppressing it does not automatically improve task decoding. Subject identity remains readily decodable after EA-MAE pretraining, indicating that alignment alone is insufficient to remove subject-specific information from the learned representations. One possible explanation is that residual subject-related structure remains exploitable under the reconstruction objective. Same-subject negatives reduce subject identity encoding but do not consistently improve task decoding. Future work should develop EEG-specific pretraining objectives that explicitly promote transferable task-related representations.

The current work has several limitations. The subject identity interventions are not strictly self-supervised in the conventional label-free sense, as they require subject identity metadata. This motivates clearer terminology for metadata-assisted objectives. Moreover, standard MoCo draws negatives from a large queue, whereas SSN-MoCo restricts negatives to samples from the query subject, typically yielding fewer available negatives. Thus, the effect of subject-based negative selection cannot be fully separated from that of negative-set size. Finally, this study is confined to BCI-EEG; neither the pretraining corpus nor the downstream datasets include clinical EEG, and whether the reported findings extend to clinical settings remains to be established.

\section{Conclusion}

This study audits frozen representations from five EEG foundation models across five BCI benchmarks. Across complementary analyses, pretraining consistently strengthens subject identity information without comparable or reliable task-related gains. MAE- and MoCo-style pretraining experiments further suggest objective-specific mechanisms for these shortcuts: reconstruction may exploit subject-related cross-channel structure, whereas contrastive learning may benefit from individual differences for positive-pair consistency and cross-subject negative separation. Consistent with strong identity encoding, linear probes on frozen EEG-FMs can match or outperform fully supervised EEG baselines trained from scratch in cross-session brainprint identification. However, interventions aimed at these shortcuts do not automatically improve task decoding. Future EEG pretraining objectives should explicitly promote transferable task-related representations, rather than assuming they emerge from reconstruction or cross-view consistency.

\subsection*{Acknowledgments}
This work was supported in part by the National Natural Science Foundation of China (Grant Nos. 62476205) and the Fundamental Research Funds for the Central Universities (Grant Nos. ZYTS25152 and ZYTS25136). 

\subsection*{Reproducibility statement}

Reproducibility is supported by the Methods and Appendix, which detail the downstream and pretraining datasets, preprocessing, task splits, model architectures, training hyperparameters, linear probing and variance-decomposition procedures, and intervention settings. The source code, configuration files, preprocessing and split scripts, and evaluation pipelines are available at \url{https://github.com/XDUzhangzy/EEG-FM-Audit}. After the double-blind review period, we will release the repository on GitHub, together with pretrained checkpoints, documentation, and usage examples. Public datasets can be accessed from their original providers in accordance with their respective licenses.

\subsection*{AI use statement}

In this work, we used generative AI tools for research assistance. Specifically, large language models (GPT-5.6 Terra and GPT-6 Sol) were used as auxiliary tools to refine hypotheses, assist in result interpretation, and support the implementation of parts of the code. We did not use generative AI to generate synthetic datasets, formulate mathematical claims, develop proofs, or conduct qualitative or quantitative analyses. Additionally, the models were used for manuscript drafting and editing, grammar checking, and code refinement. All AI-assisted work, including text and code, was reviewed and verified for correctness by two authors. We take responsibility for the final content of this work, including text, claims, or artifacts produced with the aid of generative AI.

\bibliography{iclr2027_conference}
\bibliographystyle{iclr2027_conference}

\clearpage
\appendix
\section*{Appendix}

\section{EEG Foundation Models}
\label{appendix:EEG-FMs}

We evaluate five publicly released pretrained checkpoints: BIOT (3.44M parameters), CBraMod (4.92M), EEGPT (25.29M), LaBraM-Base (5.82M), and REVE-Base (69.19M). We instantiate these models using the publicly available implementations provided by Braindecode \cite{aristimunha2025braindecode} and obtain the corresponding pretrained weights from the Hugging Face Hub. The reported parameter counts were calculated from the downloaded pretrained checkpoints.

\textbf{BIOT.}
BIOT \cite{yang2023biot} was pretrained on 5 million 10-second resting-state EEG samples, either alone or jointly with 5 million sleep EEG samples. It splits each channel into fixed-length temporal segments, with optional overlap, and concatenates tokens from all channels into a single sequence. Each token contains a Fast Fourier Transform (FFT)-based spectral-energy feature, a channel embedding, and a relative temporal position embedding. During pretraining, parts of the input channels and temporal tokens are dropped. The model maps this perturbed signal toward the representation of the original signal through a two-layer predictor and a temperature-scaled contrastive cross-entropy loss.

\textbf{CBraMod.}
CBraMod \cite{wang2025cbramod} was pretrained on a cleaned subset of TUEG\cite{Obeid2016temple} containing 1,109,545 30-second samples, totaling more than 9,000 hours of EEG. It retains 19 common electrodes and divides each channel into one-second patches. A 30-second recording therefore yields 570 tokens. The patch encoder combines temporal convolutional features with FFT-derived frequency features, and the criss-cross Transformer models temporal and spatial dependencies in separate attention branches. Half of the patches are randomly masked during pretraining. A linear reconstruction head predicts only the masked raw patches under a mean squared error (MSE) loss.

\textbf{EEGPT.}
EEGPT \cite{wang2024eegpt} was pretrained on PhysioMI, HGD, TSU, SEED, and M3CV, covering motor imagery and execution, SSVEP, emotion recognition, and multi-paradigm EEG. EEGPT partitions each channel into non-overlapping 250-ms patches and adds a learned channel embedding to every patch token. Its objective combines two MSE losses: one reconstructs masked raw patches, while the other matches predictor outputs to representations generated by a momentum encoder from the complete input.

\textbf{LaBraM.}
LaBraM \cite{jiang2024large} was pretrained on 2,534.78 hours of EEG from roughly 20 public and self-collected datasets. It first divides each channel into non-overlapping temporal patches, then assigns each patch a discrete neural token using a vector-quantized tokenizer. This tokenizer is trained to reconstruct Fourier-spectrum amplitude and phase with MSE, together with the vector-quantization loss. LaBraM then masks a subset of patches and predicts their discrete token identities using cross-entropy loss. The authors also use symmetric masking, which applies complementary masks to the same tokenized sample.

\textbf{REVE.}
REVE \cite{el2026reve} was pretrained on 61,415 hours of EEG from 92 datasets and 24,274 subjects. It divides each channel into overlapping one-second patches and encodes their electrode coordinates and temporal indices with a four-dimensional positional encoding. This allows the model to accommodate different montages without a fixed channel-index embedding. REVE uses spatio-temporal block masking and reconstructs masked raw patches with an L1 loss. Its auxiliary objective reconstructs the same patches from an attention-pooled global token, also with L1 loss and a weight of 0.1.

\section{Downstream Datasets}
\label{appendix:downstream-datasets}

The five downstream benchmarks are summarized in Table~\ref{tab1}. The detailed descriptions of each dataset are as follows:

\begin{table*}[htbp]
    \caption{Summary of downstream datasets.}
    \label{tab1}
    \begin{center}
    \small
    \begin{tabular}{ccccccc}
    \hline
    \textbf{Dataset} & \textbf{Type} & \textbf{Subjects} & \textbf{Samples} & \textbf{Electrodes} & \textbf{Length (s)} & \textbf{Classes} \\
    \hline
    BCI-IV-2a       & Motor imagery       & 9  & 5,184   & 22 & 4 & 4  \\
    BigP3BCI-F & P300 speller        & 10 & 153,202 & 16 & 1 & 2  \\
    Giga-SSVEP      & SSVEP               & 30 & 14,400  & 33 & 4 & 12 \\
    SEED-V          & Emotion recognition & 16 & 29,168  & 62 & 4 & 5  \\
    Tsinghua-RSVP   & RSVP                & 14 & 117,600 & 62 & 1 & 2  \\
    \hline
    \end{tabular}
    \end{center}
\end{table*}

\textbf{BCI-IV-2a.\footnote{\url{https://www.bbci.de/competition/iv/}}}
This dataset contains EEG recordings from nine subjects performing four motor-imagery tasks: left hand, right hand, feet, and tongue \cite{brunner2008bci}. Each subject completed two sessions of 288 trials, yielding 5,184 trials in total. Signals were recorded from 22 EEG electrodes at 250~Hz. We band-pass filtered the continuous recordings between 0.3 and 75 Hz, applied a 50 Hz notch filter, and resampled them to 200 Hz. EEG segments from 2 to 6~s after trial onset were then extracted. For cross-session population decoding and biometric identification, samples from the original training session were split into training and validation
sets at a 3:1 ratio within each subject--class stratum, while all samples from the original evaluation session were used for testing. This produced 1,944, 648, and 2,592 trials for training, validation, and testing, respectively.

% \textbf{Kim2025.\footnote{\url{https://doi.org/10.6084/m9.figshare.28806815.v2}}}
% This dataset contains EEG recordings from 40 subjects performing a 40-class SSVEP task \cite{kim202540}. Each subject completed six experimental blocks, yielding 9,600 trials in total. Signals were recorded from 31 scalp EEG electrodes and two mastoid reference electrodes at 1,024~Hz. We removed the mastoid reference electrodes, applied a 0.3--89~Hz band-pass filter and a 60~Hz notch filter, and resampled the data to 200~Hz. We then extracted EEG segments from 0 to 5~s after stimulus onset. For each subject and stimulus target, the six blocks were partitioned into training, validation, and test sets in a 2:2:2 ratio, yielding 3,200 trials in each split.

% \textbf{PhysioNet-P300.\footnote{\url{https://physionet.org/content/erpbci/1.0.0/}}}
% This dataset contains EEG recordings from 12 subjects performing a P300 speller task, comprising 28,463 samples \cite{citi2010documenting}. Signals were recorded from 64 scalp EEG electrodes at 2,048~Hz. For each row or column flash, a trial was labeled as a target when the flashed row or column contained the target character, and as a non-target otherwise. We applied a 0.3--75~Hz band-pass filter and a 50~Hz notch filter to the continuous recordings, resampled them to 200~Hz, and extracted epochs from 0.7~s before to 1.3~s after each flash event. For population decoding, samples were split into training, validation, and test sets at a 4:1:3 ratio within each subject--class stratum, resulting in 14,228, 3,550, and 10,685 samples, respectively.

\textbf{BigP3BCI-F.\footnote{\url{https://nemar.org/dataset/nm000191}}}
This dataset contains EEG recordings from 10 subjects performing P300-based speller tasks across three sessions \cite{PhysioNet-bigp3bci}. The recordings were acquired from 16 EEG channels at 256~Hz. We band-pass filtered the continuous recordings between 0.3 and 75 Hz, applied a 60 Hz notch filter, resampled the signals to 200~Hz, and extracted one-second epochs around each stimulus event. Each epoch was labeled as either a target or a non-target. For cross-session population decoding and biometric identification, the three recording sessions were used as the training, validation, and test sets, resulting in 51,434, 50,954, and 50,814 samples, respectively.

\textbf{Giga-SSVEP.\footnote{\url{https://gigadb.org/dataset/100660}}}
This dataset contains EEG recordings from 30 subjects performing SSVEP tasks over two recording days \cite{choi2019multi}. The stimuli covered three frequency bands with four targets per band, yielding 12 task classes. We band-pass filtered the continuous recordings between 0.3 and 75 Hz, applied a 50 Hz notch filter, resampled the signals to 200~Hz, and extracted four-second EEG segments. The processed samples contained 33 channels. For cross-session population decoding and biometric identification, samples from the first recording day were split into training and validation sets at a 1:1 ratio within each subject--class stratum, while all samples from the second day were used for testing. This resulted in 3,600, 3,600, and 7,200 samples for training, validation, and testing, respectively.

\textbf{SEED-V.\footnote{\url{https://bcmi.sjtu.edu.cn/home/seed/seed-v.html}}}
This dataset contains EEG recordings from 16 subjects under five emotion-elicitation conditions \cite{liu2021comparing}. Each subject completed three sessions, each containing 15 emotion-elicitation trials. Recordings were acquired from 62 EEG electrodes and yielded 29,168 four-second samples after segmentation. We removed mastoid reference electrodes and electrooculography channels, applied a 0.3--75~Hz band-pass filter and a 50~Hz notch filter, and resampled the data to 200~Hz. Emotion-elicitation segments were extracted according to the experimental annotations and divided into non-overlapping four-second windows. For cross-session population decoding and biometric identification, the original three recording sessions were used as the training, validation, and test sets, resulting in 10,896, 8,656, and 9,616 samples, respectively.

\textbf{Tsinghua-RSVP.\footnote{\url{https://bci.med.tsinghua.edu.cn/download.html}}}
This dataset contains EEG recordings from 14 subjects performing an RSVP task~\cite{zheng2020cross}. Each subject completed two sessions, with a total of 8,400 trials per subject, of which 4\% were target trials. Signals were recorded from 62 EEG electrodes at 1,000~Hz. We applied a 0.3--75~Hz band-pass filter and a 50~Hz notch filter, resampled the recordings to 200~Hz, and extracted epochs from 0.2~s before to 0.8~s after each stimulus trigger. For cross-session population decoding and biometric identification, samples from the original first session were split into training and validation sets at a 3:1 ratio within each subject--class stratum, while the original second session was used as the test set, resulting in 44,100, 14,700, and 58,800 samples, respectively.

\section{Evaluation Methods}
\subsection{Linear Probing}
\label{appendix:linear-probing}

Linear probing is performed separately for task-label and subject identity decoding. For each EEG-FM, the pretrained backbone and its randomly initialized counterpart are frozen throughout training, including all normalization and dropout layers. Trial-level representations are extracted, and a single linear classifier is trained on top of each representation. Thus, no nonlinear prediction head or backbone adaptation is introduced during probing.

All runs use the predefined population-protocol splits, with samples stratified by subject identity and task labels. Each EEG trial is independently $z$-score normalized along the temporal dimension within each channel before model-specific electrode alignment and sampling-rate adaptation. The linear classifier is optimized for 500 epochs using AdamW with a learning rate of \(1\times10^{-3}\), weight decay of \(0.01\), \((\beta_1,\beta_2)=(0.9,0.999)\), and \(\epsilon=10^{-8}\). 

The objective is inverse-frequency-weighted cross-entropy:
\begin{equation}
\mathcal{L}_{\mathrm{WCE}} = -\frac{\sum_{n=1}^{N}\sum_{c=1}^{C}w_c y_{n,c}\log\left(p_{n,c}\right)}{\sum_{n=1}^{N}\sum_{c=1}^{C}w_c y_{n,c}},
\label{eq:weighted_ce_loss}
\end{equation}
where \(N\) is the batch size, \(C\) is the number of classes, \(y_{n,c}\) is the one-hot label of trial \(n\), and \(p_{n,c}\) is the predicted probability of class \(c\). The weight for class \(c\) is computed from the training split as
\begin{equation}
w_c = \frac{N_{\mathrm{train}}}{C N_c},
\end{equation}
where \(N_{\mathrm{train}}\) is the number of training trials and \(N_c\) is the number of training trials in class \(c\). Class weights are computed separately for task-label and subject identity decoding.

Training uses a batch size of 256 per GPU (1,024 in total over four GPUs). The checkpoint with the highest validation balanced accuracy is selected and evaluated once on the test split. Randomly initialized baselines use the same architectures, data splits, optimization settings, and frozen-backbone setting, with checkpoint loading disabled.

\subsection{Variance Decomposition}
\label{appendix:variance-decomposition}

To quantify the relative proportions of variation in frozen representations associated with subject identity, task labels, and other factors, we decompose the total sum of squared deviations of trial-level representations over the complete downstream dataset. Variance decomposition is performed separately for representations extracted from frozen pretrained EEG-FMs and their frozen randomly initialized counterparts. This analysis quantifies the proportions of total representation variation associated with subject identity, task labels, their interaction, and trial-level variation within the same subject--task cell.

For each trial, let \(\mathbf{z}_{str}\in\mathbb{R}^{D}\) denote its frozen representation, where \(s=1,\ldots, S\), \(t=1,\ldots, T\), and \(r=1,\ldots, n_{st}\) index subject identity, task label, and trial, respectively. A subject--task cell \((s,t)\) contains all trials sharing subject \(s\) and task label \(t\), and \(n_{st}\) denotes its number of trials. All representations are L2-normalized before decomposition to remove scale differences across models.

Since the number of trials may differ across cells, each trial in cell \((s,t)\) is assigned the weight
\begin{equation}
w_{str}=\frac{1}{n_{st}},
\qquad
\sum_{r=1}^{n_{st}} w_{str}=1.
\end{equation}
Thus, every subject--task cell has equal total weight. The mean representation of cell \((s,t)\) is
\begin{equation}
\bar{\mathbf{z}}_{st\cdot}
=
\sum_{r=1}^{n_{st}}
w_{str}\mathbf{z}_{str}.
\end{equation}
The grand mean, subject mean, and task mean are defined as
\begin{equation}
\bar{\mathbf{z}}_{\cdot\cdot\cdot}
=
\frac{1}{ST}
\sum_{s=1}^{S}\sum_{t=1}^{T}
\bar{\mathbf{z}}_{st\cdot},
\end{equation}
\begin{equation}
\bar{\mathbf{z}}_{s\cdot\cdot}
=
\frac{1}{T}
\sum_{t=1}^{T}
\bar{\mathbf{z}}_{st\cdot},
\end{equation}
and
\begin{equation}
\bar{\mathbf{z}}_{\cdot t\cdot}
=
\frac{1}{S}
\sum_{s=1}^{S}
\bar{\mathbf{z}}_{st\cdot}.
\end{equation}

Using squared Euclidean distance in representation space, the total sum of squared deviations is
\begin{equation}
\begin{aligned}
SS_{\mathrm{total}}
=
\sum_{s=1}^{S}\sum_{t=1}^{T}\sum_{r=1}^{n_{st}}
w_{str}
\left\|
\mathbf{z}_{str}
-
\bar{\mathbf{z}}_{\cdot\cdot\cdot}
\right\|_2^2.
\end{aligned}
\end{equation}
The subject and task components are respectively defined as
\begin{equation}
SS_{\mathrm{subj}}
=
T\sum_{s=1}^{S}
\left\|
\bar{\mathbf{z}}_{s\cdot\cdot}
-
\bar{\mathbf{z}}_{\cdot\cdot\cdot}
\right\|_2^2,
\end{equation}
\begin{equation}
SS_{\mathrm{task}}
=
S\sum_{t=1}^{T}
\left\|
\bar{\mathbf{z}}_{\cdot t\cdot}
-
\bar{\mathbf{z}}_{\cdot\cdot\cdot}
\right\|_2^2.
\end{equation}
The subject--task interaction component is
\begin{equation}
SS_{\mathrm{inter}} = \sum_{s=1}^{S}\sum_{t=1}^{T}
\left\|
\bar{\mathbf{z}}_{st\cdot}
-\bar{\mathbf{z}}_{s\cdot\cdot}
-\bar{\mathbf{z}}_{\cdot t\cdot}
+\bar{\mathbf{z}}_{\cdot\cdot\cdot}
\right\|_2^2,
\end{equation}
and the within-cell residual component is
\begin{equation}
\begin{aligned}
SS_{\mathrm{res}}
=
\sum_{s=1}^{S}\sum_{t=1}^{T}\sum_{r=1}^{n_{st}}
w_{str}
\left\|
\mathbf{z}_{str}
-
\bar{\mathbf{z}}_{st\cdot}
\right\|_2^2.
\end{aligned}
\end{equation}
The four components satisfy
\begin{equation}
SS_{\mathrm{total}}
=
SS_{\mathrm{subj}}
+
SS_{\mathrm{task}}
+
SS_{\mathrm{inter}}
+
SS_{\mathrm{res}}.
\end{equation}

Here, \(SS_{\mathrm{inter}}\) measures whether the effect of task labels on representations varies across subjects, whereas \(SS_{\mathrm{res}}\) captures within-cell trial-level variation not accounted for by subject identity, task labels, or their interaction. For each component \(c\), its relative contribution to total representation variation is calculated as
\begin{equation}
P_c = \frac{SS_c}{SS_{\mathrm{total}}}, \qquad c\in
\left\{\mathrm{subj},\mathrm{task},\mathrm{inter},\mathrm{res}\right\}.
\end{equation}

\subsection{\textit{t}-SNE visualization}
\label{appendix:tsne}

\textit{t}-SNE is used to visualize frozen representations. To control visualization scale, we retain at most 16 task classes and 16 subjects, with at most 400 trials per subject--task cell. For Tsinghua-RSVP, target trials and matched non-target trials are selected in equal numbers for each subject.

Each point represents one trial. For each model--dataset pair, one \textit{t}-SNE embedding is rendered twice, colored by task label and anonymized subject identity, respectively; the paired plots share the same coordinates. Within each panel, the unique task labels or subject identifiers present in the selected data are sorted in ascending order and assigned colors in the order shown below.

\subsubsection{BCI-IV-2a}

Task colors:

\noindent
\begin{tabular}{@{}llll@{}}
\textcolor[HTML]{1F77B4}{\(\bullet\)} left hand; &
\textcolor[HTML]{FF7F0E}{\(\bullet\)} right hand; &
\textcolor[HTML]{2CA02C}{\(\bullet\)} feet; &
\textcolor[HTML]{D62728}{\(\bullet\)} tongue.
\end{tabular}

Subject colors:

\noindent
\begin{tabular}{@{}lllllllll@{}}
\textcolor[HTML]{1F77B4}{\(\bullet\)} \(S_1\); &
\textcolor[HTML]{FF7F0E}{\(\bullet\)} \(S_2\); &
\textcolor[HTML]{2CA02C}{\(\bullet\)} \(S_3\); &
\textcolor[HTML]{D62728}{\(\bullet\)} \(S_4\); &
\textcolor[HTML]{9467BD}{\(\bullet\)} \(S_5\); &
\textcolor[HTML]{8C564B}{\(\bullet\)} \(S_6\); &
\textcolor[HTML]{E377C2}{\(\bullet\)} \(S_7\); &
\textcolor[HTML]{7F7F7F}{\(\bullet\)} \(S_8\); &
\textcolor[HTML]{BCBD22}{\(\bullet\)} \(S_9\).
\end{tabular}

\subsubsection{BigP3BCI-F}

Task colors:

\noindent
\begin{tabular}{@{}ll@{}}
\textcolor[HTML]{1F77B4}{\(\bullet\)} non-target; &
\textcolor[HTML]{FF7F0E}{\(\bullet\)} target.
\end{tabular}

Subject colors:

\noindent
\begin{tabular}{@{}lllll@{}}
\textcolor[HTML]{1F77B4}{\(\bullet\)} \(S_1\); &
\textcolor[HTML]{FF7F0E}{\(\bullet\)} \(S_2\); &
\textcolor[HTML]{2CA02C}{\(\bullet\)} \(S_3\); &
\textcolor[HTML]{D62728}{\(\bullet\)} \(S_4\); &
\textcolor[HTML]{9467BD}{\(\bullet\)} \(S_5\); \\
\textcolor[HTML]{8C564B}{\(\bullet\)} \(S_6\); &
\textcolor[HTML]{E377C2}{\(\bullet\)} \(S_7\); &
\textcolor[HTML]{7F7F7F}{\(\bullet\)} \(S_8\); &
\textcolor[HTML]{BCBD22}{\(\bullet\)} \(S_9\); &
\textcolor[HTML]{17BECF}{\(\bullet\)} \(S_{10}\).
\end{tabular}

\subsubsection{Giga-SSVEP}

Task colors:

{\small
\noindent
\begin{tabular}{@{}llll@{}}
\textcolor[HTML]{1F77B4}{\(\bullet\)} LOW, upper left; &
\textcolor[HTML]{FF7F0E}{\(\bullet\)} LOW, upper right; &
\textcolor[HTML]{2CA02C}{\(\bullet\)} LOW, lower left; &
\textcolor[HTML]{D62728}{\(\bullet\)} LOW, lower right; \\

\textcolor[HTML]{9467BD}{\(\bullet\)} MID, upper left; &
\textcolor[HTML]{8C564B}{\(\bullet\)} MID, upper right; &
\textcolor[HTML]{E377C2}{\(\bullet\)} MID, lower left; &
\textcolor[HTML]{7F7F7F}{\(\bullet\)} MID, lower right; \\

\textcolor[HTML]{BCBD22}{\(\bullet\)} HIGH, upper left; &
\textcolor[HTML]{17BECF}{\(\bullet\)} HIGH, upper right; &
\textcolor[HTML]{8DD3C7}{\(\bullet\)} HIGH, lower left; &
\textcolor[HTML]{FFED6F}{\(\bullet\)} HIGH, lower right.
\end{tabular}
}

Subject colors:

{\small
\noindent
\begin{tabular}{@{}llllllll@{}}
\textcolor[HTML]{1F77B4}{\(\bullet\)} \(S_1\); &
\textcolor[HTML]{FF7F0E}{\(\bullet\)} \(S_2\); &
\textcolor[HTML]{2CA02C}{\(\bullet\)} \(S_3\); &
\textcolor[HTML]{D62728}{\(\bullet\)} \(S_4\); &
\textcolor[HTML]{9467BD}{\(\bullet\)} \(S_5\); &
\textcolor[HTML]{8C564B}{\(\bullet\)} \(S_6\); &
\textcolor[HTML]{E377C2}{\(\bullet\)} \(S_7\); &
\textcolor[HTML]{7F7F7F}{\(\bullet\)} \(S_8\); \\
\textcolor[HTML]{BCBD22}{\(\bullet\)} \(S_9\); &
\textcolor[HTML]{17BECF}{\(\bullet\)} \(S_{10}\); &
\textcolor[HTML]{8DD3C7}{\(\bullet\)} \(S_{11}\); &
\textcolor[HTML]{FFED6F}{\(\bullet\)} \(S_{12}\); &
\textcolor[HTML]{BEBADA}{\(\bullet\)} \(S_{13}\); &
\textcolor[HTML]{FB8072}{\(\bullet\)} \(S_{14}\); &
\textcolor[HTML]{56B4E9}{\(\bullet\)} \(S_{15}\); &
\textcolor[HTML]{FDB462}{\(\bullet\)} \(S_{16}\).
\end{tabular}
}

\subsubsection{SEED-V}

Task colors:

\noindent
\begin{tabular}{@{}lllll@{}}
\textcolor[HTML]{1F77B4}{\(\bullet\)} disgust; &
\textcolor[HTML]{FF7F0E}{\(\bullet\)} fear; &
\textcolor[HTML]{2CA02C}{\(\bullet\)} sad; &
\textcolor[HTML]{D62728}{\(\bullet\)} neutral; &
\textcolor[HTML]{9467BD}{\(\bullet\)} happy.
\end{tabular}

Subject colors:

{\small
\noindent
\begin{tabular}{@{}llllllll@{}}
\textcolor[HTML]{1F77B4}{\(\bullet\)} \(S_1\); &
\textcolor[HTML]{FF7F0E}{\(\bullet\)} \(S_2\); &
\textcolor[HTML]{2CA02C}{\(\bullet\)} \(S_3\); &
\textcolor[HTML]{D62728}{\(\bullet\)} \(S_4\); &
\textcolor[HTML]{9467BD}{\(\bullet\)} \(S_5\); &
\textcolor[HTML]{8C564B}{\(\bullet\)} \(S_6\); &
\textcolor[HTML]{E377C2}{\(\bullet\)} \(S_7\); &
\textcolor[HTML]{7F7F7F}{\(\bullet\)} \(S_8\); \\
\textcolor[HTML]{BCBD22}{\(\bullet\)} \(S_9\); &
\textcolor[HTML]{17BECF}{\(\bullet\)} \(S_{10}\); &
\textcolor[HTML]{8DD3C7}{\(\bullet\)} \(S_{11}\); &
\textcolor[HTML]{FFED6F}{\(\bullet\)} \(S_{12}\); &
\textcolor[HTML]{BEBADA}{\(\bullet\)} \(S_{13}\); &
\textcolor[HTML]{FB8072}{\(\bullet\)} \(S_{14}\); &
\textcolor[HTML]{56B4E9}{\(\bullet\)} \(S_{15}\); &
\textcolor[HTML]{FDB462}{\(\bullet\)} \(S_{16}\).
\end{tabular}
}

\subsubsection{Tsinghua-RSVP}

Task colors:

\noindent
\begin{tabular}{@{}ll@{}}
\textcolor[HTML]{1F77B4}{\(\bullet\)} non-target; &
\textcolor[HTML]{FF7F0E}{\(\bullet\)} target.
\end{tabular}

Subject colors:

{\small
\noindent
\begin{tabular}{@{}lllllll@{}}
\textcolor[HTML]{1F77B4}{\(\bullet\)} \(S_1\); &
\textcolor[HTML]{FF7F0E}{\(\bullet\)} \(S_2\); &
\textcolor[HTML]{2CA02C}{\(\bullet\)} \(S_3\); &
\textcolor[HTML]{D62728}{\(\bullet\)} \(S_4\); &
\textcolor[HTML]{9467BD}{\(\bullet\)} \(S_5\); &
\textcolor[HTML]{8C564B}{\(\bullet\)} \(S_6\); &
\textcolor[HTML]{E377C2}{\(\bullet\)} \(S_7\); \\
\textcolor[HTML]{7F7F7F}{\(\bullet\)} \(S_8\); &
\textcolor[HTML]{BCBD22}{\(\bullet\)} \(S_9\); &
\textcolor[HTML]{17BECF}{\(\bullet\)} \(S_{10}\); &
\textcolor[HTML]{8DD3C7}{\(\bullet\)} \(S_{11}\); &
\textcolor[HTML]{FFED6F}{\(\bullet\)} \(S_{12}\); &
\textcolor[HTML]{BEBADA}{\(\bullet\)} \(S_{13}\); &
\textcolor[HTML]{FB8072}{\(\bullet\)} \(S_{14}\).
\end{tabular}
}

\subsection{Representational similarity analysis}
\label{appendix:rsa}

Representational similarity analysis is performed on trial-level representations extracted from frozen pretrained encoders. For each model--dataset pair, all trials from the training, validation, and test splits are concatenated. All trial representations are L2-normalized before similarity computation.

Let \(\mathbf{z}_i \in \mathbb{R}^{D}\) denote the normalized representation of trial \(i\), and let \(t_i\) and \(s_i\) denote its task label and subject identity, respectively. The task similarity matrix is defined as
\begin{equation}
M^{\mathrm{task}}_{ab} = \frac{1}{N^{\mathrm{task}}_{ab}}
\sum_{\substack{i \neq j \\ t_i=a,\ t_j=b}} \mathbf{z}_i^{\mathsf{T}}\mathbf{z}_j,
\label{eq:rsa_task_similarity}
\end{equation}
where \(N^{\mathrm{task}}_{ab}\) is the number of ordered trial pairs satisfying \(t_i=a\) and \(t_j=b\). Similarly, the subject similarity matrix is
\begin{equation}
M^{\mathrm{subj}}_{ab} = \frac{1}{N^{\mathrm{subj}}_{ab}}
\sum_{\substack{i \neq j \\ s_i=a,\ s_j=b}} \mathbf{z}_i^{\mathsf{T}}\mathbf{z}_j,
\label{eq:rsa_subject_similarity}
\end{equation}
where \(N^{\mathrm{subj}}_{ab}\) is the number of ordered trial pairs satisfying \(s_i=a\) and \(s_j=b\).

Thus, each matrix entry is the mean raw cosine similarity between trials from the corresponding task or subject groups. The condition \(i \neq j\) excludes self-pairs from diagonal entries. Task and subject matrices are displayed as paired heatmaps using the same cosine-similarity scale from \(-1\) to \(1\).

\section{Pretraining Datasets}
\label{appendix:pretraining-datasets}

The pretraining corpus comprises seven EEG datasets, summarized in Table~\ref{tab2}. Unless otherwise noted, recordings are band-pass filtered between 0.3 and 75~Hz, notch-filtered according to the acquisition environment, and resampled to 200~Hz. Electrodes are aligned to a common 60-channel montage, with missing channels completed by spatial interpolation when necessary \cite{li2025comet}. Signals are divided into four-second segments and independently $z$-score normalized along the temporal dimension within each channel, yielding an input of size $60\times800$. Approximately 5\% of samples from each subject are randomly assigned to validation, resulting in 1,495,149 pretraining and 88,704 validation samples.

\begin{table*}[htbp]
    \caption{Summary of pretraining datasets.}
    \label{tab2}
    \begin{center}
    \small
    \begin{tabular}{cccccc}
    \hline
    \textbf{Dataset} & \textbf{Type} & \textbf{Subjects} & \textbf{Samples} & \textbf{Electrodes} & \textbf{Length (s)} \\
    \hline
    HBN               & Multi-task          & 1,895 & 1,062,438 & 128 & 4 \\
    M3CV              & Multi-task          & 95    & 96,228    & 64  & 4 \\
    Stieger21         & Motor imagery       & 62    & 269,099   & 62  & 4 \\
    SEED-VII          & Emotion recognition & 20    & 68,758    & 62  & 4 \\
    SEED              & Emotion recognition & 15    & 37,890    & 62  & 4 \\
    TSU-Benchmark     & SSVEP               & 35    & 16,800    & 64  & 4 \\
    XDU-RSVP          & RSVP                & 34    & 32,640    & 63  & 4 \\
    \hline
    \end{tabular}
    \end{center}
\end{table*}

The detailed descriptions of each dataset are as follows:

\textbf{HBN.\footnote{\url{https://nemar.org/dataset/on005505}}}
HBN-EEG is a large-scale high-density EEG dataset for studying brain development in children and adolescents \cite{shirazi2024hbn}. It includes resting-state, surround-suppression, movie-watching, sequence-learning, contrast-change-detection, and symbol-search recordings. We use available recordings from 1,895 subjects in Releases 1--11, all acquired with a 128-channel HydroCel system. Four-second segments are extracted from continuous recordings with a five-second stride, yielding 1,062,438 samples.

\textbf{M3CV.\footnote{\url{https://www.kaggle.com/competitions/eeg-biometric-competition/data}}}
M3CV is a multi-subject, multi-session, and multi-task dataset designed to study individual variability in EEG \cite{huang2022m3cv}. It covers resting-state, transient sensory evoked, steady-state sensory evoked, cognitive oddball, motor-execution, and selective-attention SSVEP paradigms, comprising 14 tasks. Of the 106 recruited participants, 95 completed two sessions on separate days; their recordings are used in this study. The publicly available pre-segmented 64-channel trials are filtered, aligned to the common montage, and retained as four-second segments, yielding 96,228 samples.

\textbf{Stieger21.\footnote{\url{https://doi.org/10.6084/m9.figshare.13123148}}}
Stieger21 contains EEG recordings from 62 subjects across 598 online sensorimotor-rhythm BCI training sessions \cite{stieger2021continuous}. Subjects completed 7--11 sessions and controlled a two-dimensional cursor using left-hand, right-hand, bimanual, or rest motor-imagery strategies. Each session typically contains 450 trials recorded from 62 channels at 1,000~Hz. The final four seconds of every trial are retained, resulting in 269,099 samples.

\textbf{SEED.\footnote{\url{https://bcmi.sjtu.edu.cn/home/seed/seed.html}}}
SEED is an emotion-recognition dataset in which film clips induce positive, negative, and neutral emotional states \cite{zheng2015investigating, duan2013differential}. Fifteen subjects completed three sessions approximately one week apart, each containing 15 film clips of about four minutes. EEG was recorded using a 62-channel ESI NeuroScan system at 1,000~Hz. Mastoid-reference, electrooculography, and electrocardiography channels are removed. Valid intervals associated with each film stimulus are segmented into non-overlapping four-second windows, yielding 37,890 samples.

\textbf{SEED-VII.\footnote{\url{https://bcmi.sjtu.edu.cn/home/seed/seed-vii.html}}}
SEED-VII is a fine-grained emotion-recognition dataset with seven emotional states: happiness, sadness, fear, disgust, neutrality, anger, and surprise \cite{jiang2024seed}. Twenty subjects completed four sessions, each containing 20 video clips. After removing mastoid-reference, electrooculography, and electrocardiography channels, valid intervals determined by video-event boundaries are segmented into non-overlapping four-second windows, yielding 68,758 samples.

\textbf{TSU-Benchmark.\footnote{\url{https://bci.med.tsinghua.edu.cn/download.html}}}
TSU-Benchmark contains 40-class SSVEP spelling recordings from 35 subjects, including eight experienced and 27 inexperienced SSVEP-BCI users \cite{wang2016benchmark}. Each subject completed six blocks with 40 stimulation targets per block. Recordings were acquired from 64 channels at 1,000~Hz; each six-second trial contains a five-second visual-stimulation period. Two four-second segments, spanning 0--4~s and 1--5~s after stimulus onset, are extracted from each trial, yielding 16,800 samples.

\textbf{XDU-RSVP.\footnote{\url{https://doi.org/10.6084/m9.figshare.33404251}}}
XDU-RSVP dataset contains recordings from 34 subjects performing an RSVP task, acquired using 63 EEG electrodes \cite{zhang2025boosting}. Two four-second segments, spanning 1--5~s and 2--6~s after sequence onset, are extracted from every recording, yielding 32,640 samples.

\section{Construction of Self-Supervised Pretraining Models}
\subsection{MAE-Style Model}
\label{appendix:mae-style-model}

To examine the representational properties of reconstruction-based self-supervised learning, we train a series of MAE-style EEG-FMs that vary in masking strategy and ratio. Each model contains 4.76M parameters. The architecture, masking schemes, training objective, and optimization settings are described below; hyperparameters are listed in Table~\ref{tab:mae-hyperparameters}.

\begin{table*}[htbp]
\caption{Hyperparameters for MAE-style reconstruction pretraining.}
\label{tab:mae-hyperparameters}
\begin{center}
\renewcommand{\arraystretch}{1.15}
\small
\setlength{\tabcolsep}{10pt}
\begin{tabular}{ccc}
\hline
\textbf{Category} & \textbf{Hyperparameter} & \textbf{Value} \\
\hline
\multirow{7}{*}{Encoder}
& Token embedding dimension & 256 \\
& Channel positional encoding & Learned \\
& Temporal positional encoding & Sinusoidal \\
& Transformer blocks & 6 \\
& Attention heads & 4 \\
& MLP ratio & 4 \\
& Dropout & 0.05 \\
\hline
\multirow{4}{*}{Decoder}
& Transformer blocks & 2 \\
& Attention heads & 4 \\
& MLP ratio & 4 \\
& Dropout & 0.05 \\
\hline
\multirow{9}{*}{Training}
& Epochs & 100 \\
& Batch size per GPU & 256 \\
& Optimizer & AdamW \\
& Learning-rate range & \([2\times10^{-5}, 5\times10^{-4}]\) \\
& Learning-rate schedule & Warmup--plateau--cosine decay \\
& Warmup / decay fractions & 0.02 / 0.80 \\
& Weight decay & 0.01 \\
& Gradient clipping threshold & 3.0 \\
& Training precision & bfloat16 \\
\hline
\end{tabular}
\end{center}
\end{table*}

Each EEG sample is a \(60 \times 800\) channel--time matrix, corresponding to 4~s sampled at 200~Hz. Within each channel, the signal is partitioned into 20 non-overlapping temporal segments of 40 samples, each treated as an EEG token, yielding 1,200 channel--time tokens per sample. Tokens are linearly projected into the embedding space, after which learned channel positional encodings and sinusoidal temporal positional encodings are added before masking.

For random masking, all channel--time tokens in a sample are flattened, and a specified proportion is randomly selected for masking. We train one model at each of 15 masking ratios:
\[
\{0.1, 0.2, 0.3, 0.4, 0.5, 0.6, 0.7, 0.8, 0.9, 0.95, 0.96, 0.97, 0.98, 0.99, 0.995\}.
\]
We further consider structured spatial and temporal masking to probe the model's reliance on spatial and temporal information. Under spatial masking, randomly selected channels have all their temporal tokens masked; under temporal masking, randomly selected temporal segments are masked across all channels. Each structured masking scheme is evaluated at six masking ratios:
\[
\{0.5, 0.6, 0.7, 0.8, 0.9, 0.95\}.
\]
Spatial masking preserves complete temporal dynamics in visible channels, whereas temporal masking preserves complete spatial topographies in visible time segments.

Only visible tokens are passed to the Transformer encoder. During decoding, encoded visible tokens are returned to their original positions in the full sequence, while learned mask tokens fill the masked positions. Channel and temporal positional encodings are added again before a Transformer decoder and linear prediction layer reconstruct the original signal segment of each token. The reconstruction objective is
\begin{equation}
\mathcal{L}_{\mathrm{MAE}}
=
\frac{1}{|\mathcal{B}|}
\sum_{\mathbf{x}_{i}\in\mathcal{B}}
\frac{
\sum_{i=1}^{N}
m_{i}
\left\|
\hat{\mathbf{x}}_{i}-\mathbf{x}_{i}
\right\|_2^2
}{
\sum_{i=1}^{N}m_{i}
}.
\label{eq:mae_loss}
\end{equation}
where \(\mathcal{B}\) is the batch size, \(N\) is the number of tokens per trial, and \(\mathbf{x}_{i}\) and \(\hat{\mathbf{x}}_{i}\) denote the original and reconstructed EEG segments for token \(i\), respectively. The mask indicator \(m_{i}\in\{0,1\}\) equals one when the token is masked and zero otherwise. Thus, the reconstruction loss is computed only over masked tokens. Except for the masking strategy and ratio, all training configurations are shared across MAE variants. After pretraining, the decoder is discarded, and only the 4.75M-parameter encoder (slightly smaller than representative EEG-FMs such as CBraMod) is retained for frozen-representation evaluation.

\subsection{MoCo-style Model}
\label{appendix:moco-style-model}

To examine whether MAE-style representational properties persist under contrastive learning, we train a MoCo-style EEG-FM \cite{he2020momentum}. The model comprises a query encoder, a momentum key encoder, two projection heads, and a first-in, first-out queue of negative keys. The query and key encoders share the same architecture. The query encoder and its projection head are updated by backpropagation, whereas the corresponding key-branch parameters are updated by exponential moving average:

\begin{equation}
\boldsymbol{\theta}_{k}
\leftarrow
\mu\boldsymbol{\theta}_{k}
+
(1-\mu)\boldsymbol{\theta}_{q},
\end{equation}
where \(\boldsymbol{\theta}_{q}\) and \(\boldsymbol{\theta}_{k}\) denote the query- and key-branch parameters, respectively, and \(\mu\) is the momentum coefficient. Each EEG trial is a \(60 \times 800\) channel--time matrix, corresponding to 4~s sampled at 200~Hz. For each trial, the key branch receives the complete signal, whereas the query branch receives a partially observed view formed by randomly dropping 40\% of channels and 15\% of temporal segments. This requires the query encoder to produce a representation consistent with that of the momentum key encoder despite missing spatial and temporal information.

\begin{table*}[htbp]
\caption{Hyperparameters for MoCo-style contrastive pretraining.}
\label{tab:moco-hyperparameters}
\begin{center}
\renewcommand{\arraystretch}{1.15}
\small
\setlength{\tabcolsep}{10pt}
\begin{tabular}{ccc}
\hline
\textbf{Category} & \textbf{Hyperparameter} & \textbf{Value} \\
\hline
\multirow{7}{*}{Encoder}
& Token embedding dimension & 256 \\
& Channel positional encoding & Learned \\
& Temporal positional encoding & Sinusoidal \\
& Transformer blocks & 6 \\
& Attention heads & 4 \\
& MLP ratio & 4 \\
& Dropout & 0.05 \\
\hline
\multirow{4}{*}{Contrastive learning}
& Projection head & \(256 \rightarrow 128\) (GELU) \\
& Momentum coefficient & 0.999 \\
& Queue size & 65,536 \\
& Temperature & 0.07 \\
\hline
\multirow{9}{*}{Training}
& Epochs & 100 \\
& Batch size per GPU & 256 \\
& Optimizer & AdamW \\
& Learning-rate range & \([2\times10^{-5}, 5\times10^{-4}]\) \\
& Learning-rate schedule & Warmup--plateau--cosine decay \\
& Warmup / decay fractions & 0.02 / 0.80 \\
& Weight decay & 0.01 \\
& Gradient clipping threshold & 3.0 \\
& Training precision & bfloat16 \\
\hline
\end{tabular}
\end{center}
\end{table*}

Following the MAE-style tokenization scheme, each encoder partitions an EEG trial into 1,200 channel--time tokens, with 20 non-overlapping temporal segments per channel. Tokens are linearly projected to 256 dimensions and combined with learned channel positional encodings and sinusoidal temporal positional encodings. The resulting token sequence is processed by a six-layer, four-head Transformer encoder, and mean pooling over its output tokens yields a trial-level representation.

Query and key representations are independently passed through two-layer projection heads with GELU activation and are L2-normalized. Let \(\mathbf{q}_{i}\), \(\mathbf{k}_{i}^{+}\), and \(\mathbf{k}_{j}^{-}\) denote the normalized query representation for trial \(i\), its corresponding positive key representation, and the \(j\)-th negative key in the queue, respectively. The contrastive objective is
\begin{equation}
\mathcal{L}_{\mathrm{MoCo}}
=
-\frac{1}{|\mathcal{B}|}
\sum_{\mathbf{q}_i\in\mathcal{B}}
\log
\frac{
\exp\left(\mathbf{q}_i^{\mathsf{T}}\mathbf{k}_i^{+}/\tau\right)
}{
\exp\left(\mathbf{q}_i^{\mathsf{T}}\mathbf{k}_i^{+}/\tau\right)
+
\sum_{j=1}^{K}
\exp\left(\mathbf{q}_i^{\mathsf{T}}\mathbf{k}_j^{-}/\tau\right)
},
\label{eq:moco_loss}
\end{equation}
where \(\mathcal{B}\) is the batch size, \(K\) is the queue size, and \(\tau\) is the temperature. At each iteration, the current batch of key representations is appended to the queue, while the oldest entries are removed to maintain a fixed queue size.

The model shares the remaining optimization settings with MAE-style pretraining. After pretraining, the projection head and momentum key encoder are discarded, and only the query encoder is retained for frozen-representation evaluation. Table~\ref{tab:moco-hyperparameters} summarizes the hyperparameters.

\section{Cross-Session Biometric Identification}
\label{appendix:biometric-identification}

We evaluate frozen pretrained EEG-FMs using linear probes and compare them with four supervised EEG decoding baselines trained from scratch on each downstream dataset. All models predict subject identity under the cross-session population protocol, with training and evaluation conducted on separate recording sessions, as commonly used in biometric identification.

The baseline models and their classification heads are randomly initialized and trained end-to-end to predict subject identity. We use the Braindecode \cite{aristimunha2025braindecode} implementations with their default architecture settings, specifying the input dimensions and number of subjects for each dataset. The models are trained for 300 epochs using a class-weighted cross-entropy loss and the AdamW optimizer, with a learning rate of \(5 \times 10^{-4}\) and weight decay of 0.01. Class weights are computed from the inverse class frequencies in the training set. The batch size is 256 per GPU. We select the checkpoint with the highest validation balanced accuracy and evaluate it on the test set.

\textbf{EEGNet.}
EEGNet~\cite{lawhern2018eegnet} is a compact convolutional neural network for EEG classification. It uses temporal convolutions, depthwise spatial convolutions, and separable convolutions to extract features while maintaining a small number of parameters.

\textbf{Deep4Net.}
Deep4Net~\cite{schirrmeister2017deep} is a deep convolutional neural network for EEG decoding. It uses temporal and spatial convolutions followed by additional convolutional blocks to learn hierarchical representations.

\textbf{SPaRCNet.}
SPaRCNet~\cite{jing2023development} is a convolutional network originally developed for classifying seizures and related EEG patterns. It uses densely connected convolutional blocks to learn hierarchical EEG representations.

\textbf{EEG Conformer.}
EEG Conformer~\cite{song2022eeg} combines convolutional layers with Transformer-based self-attention. The convolutional module extracts local spatiotemporal features, while the Transformer models relationships among the resulting feature representations.

\section{Subject Identity Shortcut Interventions}

\subsection{MAE Pretraining with Euclidean-Aligned Targets}
\label{appendix:ea-mae}

Reconstruction-based self-supervised learning may exploit subject-specific spatial covariance to predict masked EEG segments. We therefore apply Euclidean alignment (EA) \cite{he2019transfer} only to construct reconstruction targets, while the encoder receives the original EEG signal.

For subject \(s\), let \(\mathbf{X}_{s,n}\in\mathbb{R}^{C\times T}\) denote trial \(n\), where \(C\) and \(T\) are the numbers of channels and time samples, respectively. The reference covariance matrix is computed from all \(N\) trials of subject \(s\):
\begin{equation}
\bar{\boldsymbol{\Sigma}}_{s}
=
\frac{1}{N}
\sum_{n=1}^{N}
\frac{1}{T-1}
\mathbf{X}_{s,n}\mathbf{X}_{s,n}^{\mathsf{T}}.
\end{equation}
The Euclidean-aligned reconstruction target for each trial is
\begin{equation}
\widetilde{\mathbf{X}}_{s,n}
=
\bar{\boldsymbol{\Sigma}}_{s}^{-\frac{1}{2}}
\mathbf{X}_{s,n}.
\end{equation}
This transformation makes the average channel covariance of each subject approach the identity matrix, reducing subject-related information carried by channel correlations and spatial covariance in the target signal.

During pretraining, the encoder receives visible tokens from the original signal \(\mathbf{X}_{s,n}\), whereas the decoder reconstructs the corresponding Euclidean-aligned target \(\widetilde{\mathbf{X}}_{s,n}\) at masked positions. Thus, the model predicts an EA target from partially observed original EEG rather than reconstructing its input directly. The architecture and optimization settings follow the standard MAE configuration, with global random masking at a ratio of \(0.9\).

\subsection{MoCo Pretraining restricted to Same-Subject Negatives}
\label{appendix:same-subject-moco}

In standard MoCo, representations of other trials in the dynamic queue serve as negative keys. Since EEG differences across subjects can be substantial, this construction allows subject identity to reduce the contrastive objective. To suppress this shortcut, a separate key queue is maintained for each subject, and only keys from the query subject are used as negatives.

Let \(\mathbf{q}_{i}\) and \(\mathbf{k}_{i}^{+}\) denote the normalized query and positive-key representations of trial \(i\), whose subject identity is \(s_i\). Let \(\mathcal{Q}_{s_i}\) denote the key queue associated with subject \(s_i\). The same-subject-negative contrastive loss is
\begin{equation}
\mathcal{L}_{\mathrm{SSN\text{-}MoCo}}
=
-\frac{1}{|\mathcal{B}|}
\sum_{i\in\mathcal{B}}
\log
\frac{
\exp\left(
\mathbf{q}_{i}^{\mathsf{T}}\mathbf{k}_{i}^{+}/\tau
\right)
}{
\exp\left(
\mathbf{q}_{i}^{\mathsf{T}}\mathbf{k}_{i}^{+}/\tau
\right)
+
\sum_{\mathbf{k}_{j}^{-}\in\mathcal{Q}_{s_i}}
\exp\left(
\mathbf{q}_{i}^{\mathsf{T}}\mathbf{k}_{j}^{-}/\tau
\right)
}.
\label{eq:same_subject_moco_loss}
\end{equation}
If the queue contains the same trial as the current query, that key is excluded from the negative set. Each subject queue has a capacity of 64. After each iteration, current key representations are added to their corresponding subject queues and the oldest keys are removed.

Because both the positive key and all negative keys belong to the same subject, subject identity cannot directly distinguish positive from negative pairs. Apart from subject-specific negative queues and their capacity, all model and optimization settings are identical to those of standard MoCo-style pretraining.

\clearpage
\section{Evaluation of Off-the-Shelf EEG Foundation Models}
\label{appendix:off-the-shelf-evaluation}

\subsection{BigP3BCI-F}
\label{appendix:off-the-shelf-bigp3bci-f}

On BigP3BCI-F (Table~\ref{tab:eegfm-bigp3bci-f}), pretraining increases subject BA and \(P_{\mathrm{subj}}\) for all five EEG-FMs. The largest gain in subject BA is observed for REVE,
which increases from 0.322 to 0.808. In contrast, task BA decreases for BIOT, CBraMod, and LaBraM, while increasing slightly for EEGPT and REVE. Across all pretrained models, \(P_{\mathrm{task}}\) remains small relative to \(P_{\mathrm{subj}}\). Residual variation decreases for all five models. Together, these results indicate that pretraining enhances the decodability and relative representation of subject identity, while its effect on task decoding varies across models.

\begin{figure}[htbp]
\begin{center}
\includegraphics[width=\linewidth]{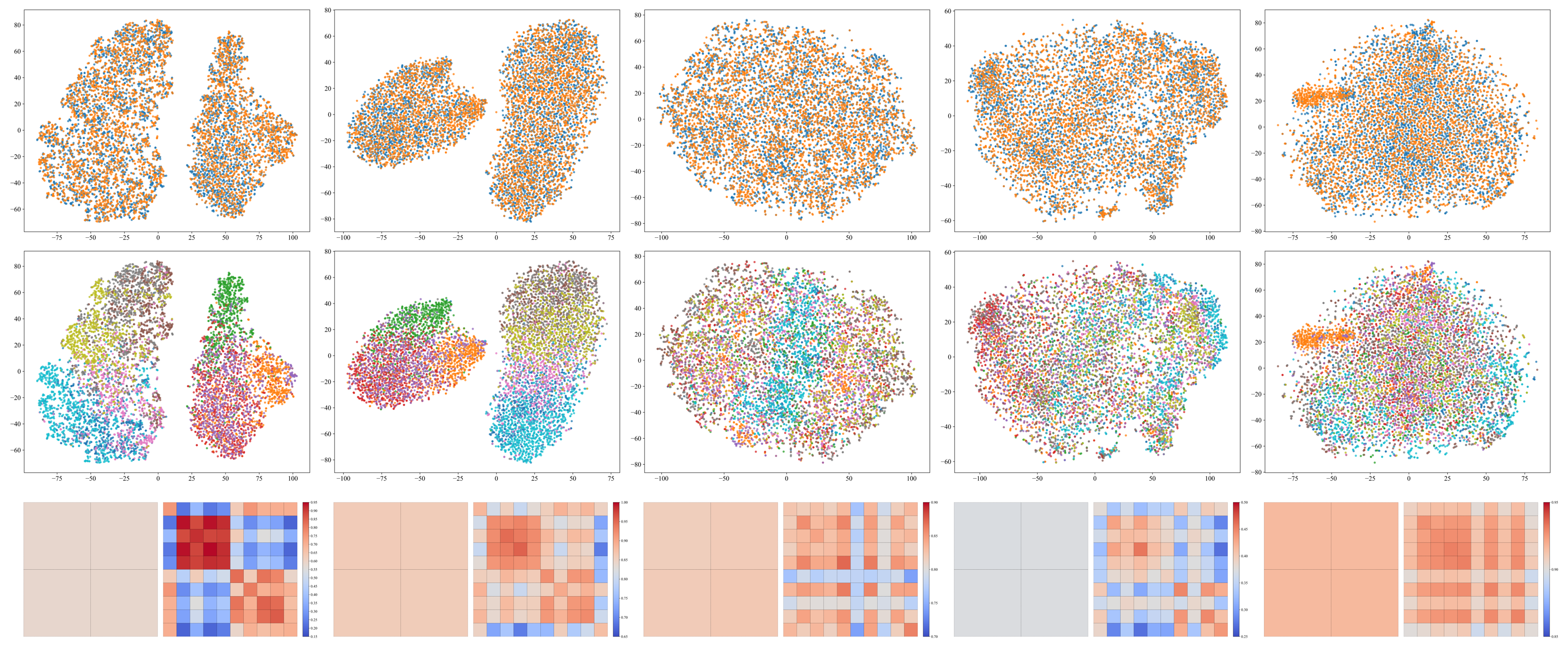}
\end{center}
\caption[\textit{t}-SNE and RSA of frozen representations on BigP3BCI-F.]{%
\textit{t}-SNE and RSA of frozen representations on BigP3BCI-F. Columns show BIOT, CBraMod, EEGPT, LaBraM, and REVE from left to right. The top two rows show shared \textit{t}-SNE coordinates colored by task labels and subject identity, respectively; the bottom row shows the corresponding task (left) and subject (right) RSA matrices. Best viewed via zoom-in.}
\label{fig:2-2}
\end{figure}

Figure~\ref{fig:2-2} provides complementary qualitative evidence. Task-colored \textit{t}-SNE embeddings remain largely mixed, whereas subject-colored embeddings show clearer local clustering. RSA likewise shows limited task-wise diagonal structure but pronounced heterogeneity across subject pairs, consistent with the linear probing and variance-decomposition results.

\begin{table*}[htbp]
\caption{linear probe and variance decomposition of frozen representations on BigP3BCI-F.}
\label{tab:eegfm-bigp3bci-f}
\centering
\small
\setlength{\tabcolsep}{8pt}
\renewcommand{\arraystretch}{1.0}
\begin{tabular}{llcccccc}
\toprule
\textbf{Model} & \textbf{Parameter} & \textbf{Task BA}
& \textbf{Subject BA}
& \(\mathbf{P_{\mathrm{task}}}\)
& \(\mathbf{P_{\mathrm{subj}}}\)
& \(\mathbf{P_{\mathrm{inter}}}\)
& \(\mathbf{P_{\mathrm{res}}}\) \\
\midrule
\multicolumn{2}{l}{Chance level}
& 0.500 & 0.100 & -- & -- & -- & -- \\
\addlinespace
\multirow{2}{*}{BIOT}
& RandomInit
& \textbf{0.528} & 0.593 & \textbf{0.0008} & 0.3608
& \textbf{0.0028} & \textbf{0.6356} \\
& Pretrained
& 0.521 & \textbf{0.629} & 0.0001 & \textbf{0.6399}
& 0.0008 & 0.3592 \\
\addlinespace
\multirow{2}{*}{CBraMod}
& RandomInit
& \textbf{0.555} & 0.243 & 0.0004 & 0.0120
& \textbf{0.0049} & \textbf{0.9826} \\
& Pretrained
& 0.543 & \textbf{0.526} & \textbf{0.0006} & \textbf{0.4051}
& 0.0028 & 0.5916 \\
\addlinespace
\multirow{2}{*}{EEGPT}
& RandomInit
& 0.523 & 0.561 & 0.0002 & 0.0167
& 0.0010 & \textbf{0.9821} \\
& Pretrained
& \textbf{0.531} & \textbf{0.616} & \textbf{0.0003} & \textbf{0.1000}
& \textbf{0.0014} & 0.8983 \\
\addlinespace
\multirow{2}{*}{LaBraM}
& RandomInit
& \textbf{0.557} & 0.218 & \textbf{0.0011} & 0.0060
& \textbf{0.0058} & \textbf{0.9872} \\
& Pretrained
& 0.529 & \textbf{0.513} & 0.0001 & \textbf{0.0765}
& 0.0006 & 0.9229 \\
\addlinespace
\multirow{2}{*}{REVE}
& RandomInit
& 0.585 & 0.322 & \textbf{0.0011} & 0.0067
& \textbf{0.0082} & \textbf{0.9840} \\
& Pretrained
& \textbf{0.586} & \textbf{0.808} & 0.0006 & \textbf{0.0459}
& 0.0036 & 0.9500 \\
\bottomrule
\end{tabular}
\vspace{3pt}
\parbox{0.95\textwidth}{\footnotesize
\textit{Note:} BA denotes balanced accuracy. \(P_{\mathrm{task}}\), \(P_{\mathrm{subj}}\), \(P_{\mathrm{inter}}\), and \(P_{\mathrm{res}}\) denote task, subject, interaction, and residual variance proportions, respectively. Bold indicates the larger value in each model pair.}
\end{table*}

\clearpage
\subsection{Giga-SSVEP}
\label{appendix:off-the-shelf-giga-ssvep}

On Giga-SSVEP (Table~\ref{tab:eegfm-giga-ssvep}), pretraining increases subject BA and \(P_{\mathrm{subj}}\) for all five EEG-FMs. The largest gain in subject BA is observed for REVE, which increases from 0.084 to 0.700. Task BA improves for CBraMod, EEGPT, and LaBraM,
but decreases for BIOT and REVE. Similarly, \(P_{\mathrm{task}}\) increases for all models except BIOT. For every pretrained model, \(P_{\mathrm{task}}\) remains smaller than \(P_{\mathrm{subj}}\), while residual variation decreases after pretraining. These results indicate that pretraining consistently strengthens subject-related representation, whereas its effect on task decoding varies across models.

\begin{figure}[htbp]
\begin{center}
\includegraphics[width=\linewidth]{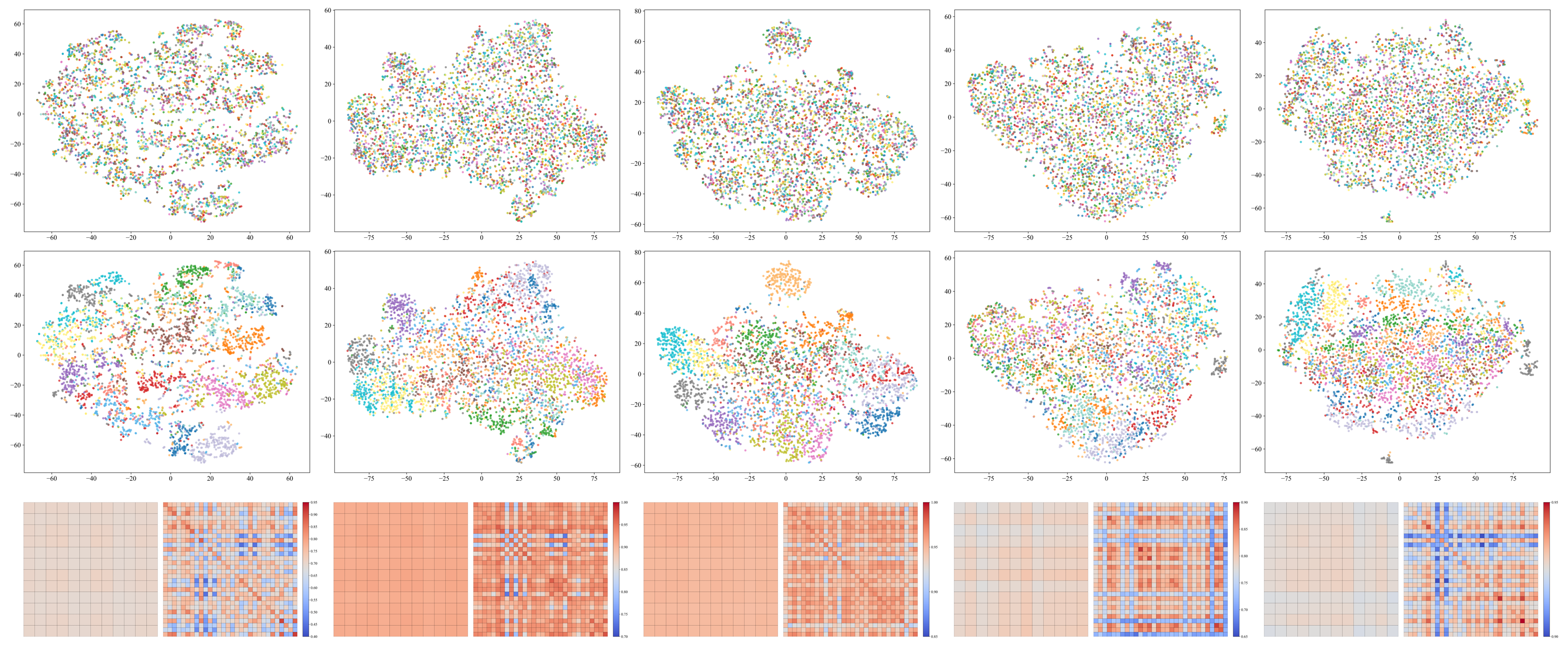}
\end{center}
\caption[\textit{t}-SNE and RSA of frozen representations on Giga-SSVEP.]{%
\textit{t}-SNE and RSA of frozen representations on Giga-SSVEP. Columns show BIOT, CBraMod, EEGPT, LaBraM, and REVE from left to right. The top two rows show shared \textit{t}-SNE coordinates colored by task labels and subject identity, respectively; the bottom row shows the corresponding task (left) and subject (right) RSA matrices. Best viewed via zoom-in.}
\label{fig:2-3}
\end{figure}

Figure~\ref{fig:2-3} provides complementary qualitative evidence. Task-colored \textit{t}-SNE embeddings remain largely mixed, whereas subject-colored embeddings show clearer local clustering. RSA likewise shows limited task-wise diagonal structure but pronounced heterogeneity across subject pairs, consistent with the linear probing and variance-decomposition results.

\begin{table*}[htbp]
\caption{linear probe and variance decomposition of frozen representations on Giga-SSVEP.}
\label{tab:eegfm-giga-ssvep}
\centering
\small
\setlength{\tabcolsep}{8pt}
\renewcommand{\arraystretch}{1.0}
\begin{tabular}{llcccccc}
\toprule
\textbf{Model} & \textbf{Parameter} & \textbf{Task BA}
& \textbf{Subject BA}
& \(\mathbf{P_{\mathrm{task}}}\)
& \(\mathbf{P_{\mathrm{subj}}}\)
& \(\mathbf{P_{\mathrm{inter}}}\)
& \(\mathbf{P_{\mathrm{res}}}\) \\
\midrule
\multicolumn{2}{l}{Chance level}
& 0.083 & 0.033 & -- & -- & -- & -- \\
\addlinespace
\multirow{2}{*}{BIOT}
& RandomInit
& \textbf{0.209} & 0.570 & \textbf{0.0061} & 0.3729
& \textbf{0.0386} & \textbf{0.5825} \\
& Pretrained
& 0.139 & \textbf{0.573} & 0.0052 & \textbf{0.3876}
& 0.0383 & 0.5689 \\
\addlinespace
\multirow{2}{*}{CBraMod}
& RandomInit
& 0.083 & 0.121 & 0.0011 & 0.0173
& 0.0236 & \textbf{0.9580} \\
& Pretrained
& \textbf{0.104} & \textbf{0.243} & \textbf{0.0075} & \textbf{0.3615}
& \textbf{0.0378} & 0.5932 \\
\addlinespace
\multirow{2}{*}{EEGPT}
& RandomInit
& 0.094 & 0.384 & 0.0028 & 0.0970
& 0.0274 & \textbf{0.8729} \\
& Pretrained
& \textbf{0.108} & \textbf{0.500} & \textbf{0.0048} & \textbf{0.3266}
& \textbf{0.0300} & 0.6386 \\
\addlinespace
\multirow{2}{*}{LaBraM}
& RandomInit
& 0.094 & 0.093 & 0.0012 & 0.0143
& 0.0229 & \textbf{0.9616} \\
& Pretrained
& \textbf{0.108} & \textbf{0.432} & \textbf{0.0023} & \textbf{0.1239}
& \textbf{0.0300} & 0.8438 \\
\addlinespace
\multirow{2}{*}{REVE}
& RandomInit
& \textbf{0.142} & 0.084 & 0.0030 & 0.0115
& 0.0244 & \textbf{0.9612} \\
& Pretrained
& 0.140 & \textbf{0.700} & \textbf{0.0041} & \textbf{0.1118}
& \textbf{0.0289} & 0.8552 \\
\bottomrule
\end{tabular}
\vspace{3pt}
\parbox{0.95\textwidth}{\footnotesize
\textit{Note:} BA denotes balanced accuracy. \(P_{\mathrm{task}}\), \(P_{\mathrm{subj}}\), \(P_{\mathrm{inter}}\), and \(P_{\mathrm{res}}\) denote task, subject, interaction, and residual variance proportions, respectively. Bold indicates the larger value in each model pair.}
\end{table*}

\clearpage
\subsection{SEED-V}
\label{appendix:off-the-shelf-seed-v}

On SEED-V (Table~\ref{tab:eegfm-seed-v}), pretraining improves both task and subject BA for all five EEG-FMs, with the largest task-BA gain observed for REVE. Although \(P_{\mathrm{task}}\) increases for all five models, it remains lower than \(P_{\mathrm{subj}}\), \(P_{\mathrm{inter}}\), and \(P_{\mathrm{res}}\) in every pretrained model. Meanwhile, \(P_{\mathrm{subj}}\) increases for four models; BIOT is the exception, although its subject component remains high after pretraining. Thus, improved task decoding occurs alongside substantial subject-related variation in the frozen representations.

\begin{figure}[htbp]
\begin{center}
\includegraphics[width=\linewidth]{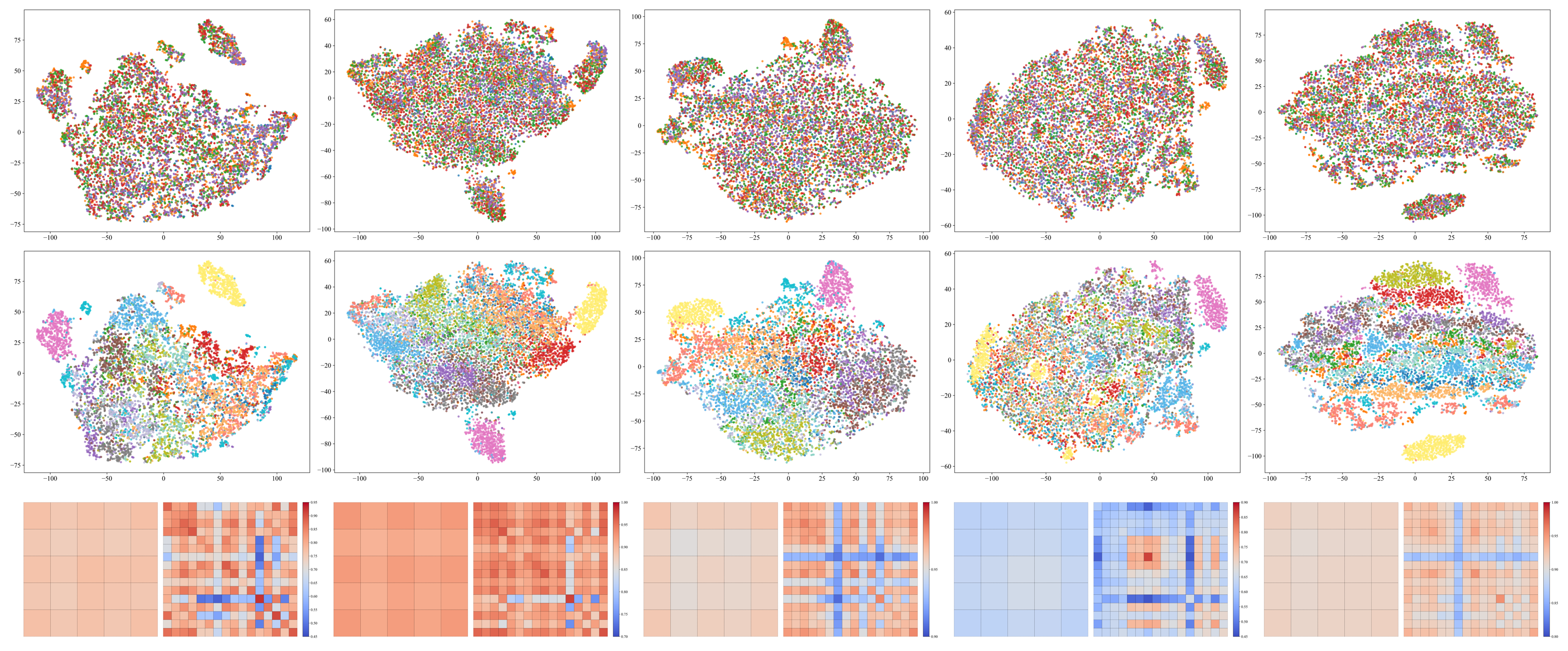}
\end{center}
\caption[\textit{t}-SNE and RSA of frozen representations on SEED-V.]{%
\textit{t}-SNE and RSA of frozen representations on SEED-V. Columns show BIOT, CBraMod, EEGPT, LaBraM, and REVE from left to right. The top two rows show shared \textit{t}-SNE coordinates colored by task labels and subject identity, respectively; the bottom row shows the corresponding task (left) and subject (right) RSA matrices. Best viewed via zoom-in.}
\label{fig:2-4}
\end{figure}

Figure~\ref{fig:2-4} further illustrates this pattern. Task labels remain mixed within local \textit{t}-SNE clusters and show little diagonal structure in the task-wise RSA matrices. In contrast, subject coloring separates these clusters more clearly, and subject-wise RSA reveals pronounced between-subject heterogeneity.

\begin{table*}[htbp]
\caption{linear probe and variance decomposition of frozen representations on SEED-V.}
\label{tab:eegfm-seed-v}
\centering
\small
\setlength{\tabcolsep}{8pt}
\renewcommand{\arraystretch}{1.0}
\begin{tabular}{llcccccc}
\toprule
\textbf{Model} & \textbf{Parameter} & \textbf{Task BA}
& \textbf{Subject BA}
& \(\mathbf{P_{\mathrm{task}}}\)
& \(\mathbf{P_{\mathrm{subj}}}\)
& \(\mathbf{P_{\mathrm{inter}}}\)
& \(\mathbf{P_{\mathrm{res}}}\) \\
\midrule
\multicolumn{2}{l}{Chance level}
& 0.200 & 0.063 & -- & -- & -- & -- \\
\addlinespace
\multirow{2}{*}{BIOT}
& RandomInit
& 0.267 & 0.682 & 0.0080 & \textbf{0.4363}
& 0.0247 & 0.5310 \\
& Pretrained
& \textbf{0.275} & \textbf{0.707} & \textbf{0.0141} & 0.4038
& \textbf{0.0279} & \textbf{0.5542} \\
\addlinespace
\multirow{2}{*}{CBraMod}
& RandomInit
& 0.221 & 0.263 & 0.0008 & 0.0320
& 0.0040 & \textbf{0.9633} \\
& Pretrained
& \textbf{0.257} & \textbf{0.453} & \textbf{0.0091} & \textbf{0.3594}
& \textbf{0.0208} & 0.6107 \\
\addlinespace
\multirow{2}{*}{EEGPT}
& RandomInit
& 0.254 & 0.555 & 0.0016 & 0.0526
& 0.0061 & \textbf{0.9398} \\
& Pretrained
& \textbf{0.281} & \textbf{0.694} & \textbf{0.0054} & \textbf{0.2557}
& \textbf{0.0195} & 0.7195 \\
\addlinespace
\multirow{2}{*}{LaBraM}
& RandomInit
& 0.223 & 0.278 & 0.0009 & 0.0386
& 0.0045 & \textbf{0.9560} \\
& Pretrained
& \textbf{0.261} & \textbf{0.572} & \textbf{0.0053} & \textbf{0.1639}
& \textbf{0.0120} & 0.8188 \\
\addlinespace
\multirow{2}{*}{REVE}
& RandomInit
& 0.211 & 0.183 & 0.0003 & 0.0053
& 0.0027 & \textbf{0.9916} \\
& Pretrained
& \textbf{0.309} & \textbf{0.768} & \textbf{0.0030} & \textbf{0.1502}
& \textbf{0.0095} & 0.8373 \\
\bottomrule
\end{tabular}
\vspace{3pt}
\parbox{0.95\textwidth}{\footnotesize
\textit{Note:} BA denotes balanced accuracy. \(P_{\mathrm{task}}\), \(P_{\mathrm{subj}}\), \(P_{\mathrm{inter}}\), and \(P_{\mathrm{res}}\) denote task, subject, interaction, and residual variance proportions, respectively. Bold indicates the larger value in each model pair.}
\end{table*}

\clearpage
\subsection{Tsinghua-RSVP}
\label{appendix:off-the-shelf-tsinghua-rsvp}

On Tsinghua-RSVP (Table~\ref{tab:eegfm-tsinghua-rsvp}), task BA is above chance under random initialization for all five EEG-FMs. Pretraining slightly improves task BA for EEGPT and REVE, but reduces it for BIOT, CBraMod, and LaBraM. In contrast, subject BA and \(P_{\mathrm{subj}}\) increase for all five models, accompanied by lower residual variation. \(P_{\mathrm{task}}\) increases only for EEGPT and decreases for the other models. Thus, pretraining consistently strengthens subject-related representation without consistently improving task decoding or task-related variation.

\begin{figure}[htbp]
\begin{center}
\includegraphics[width=\linewidth]{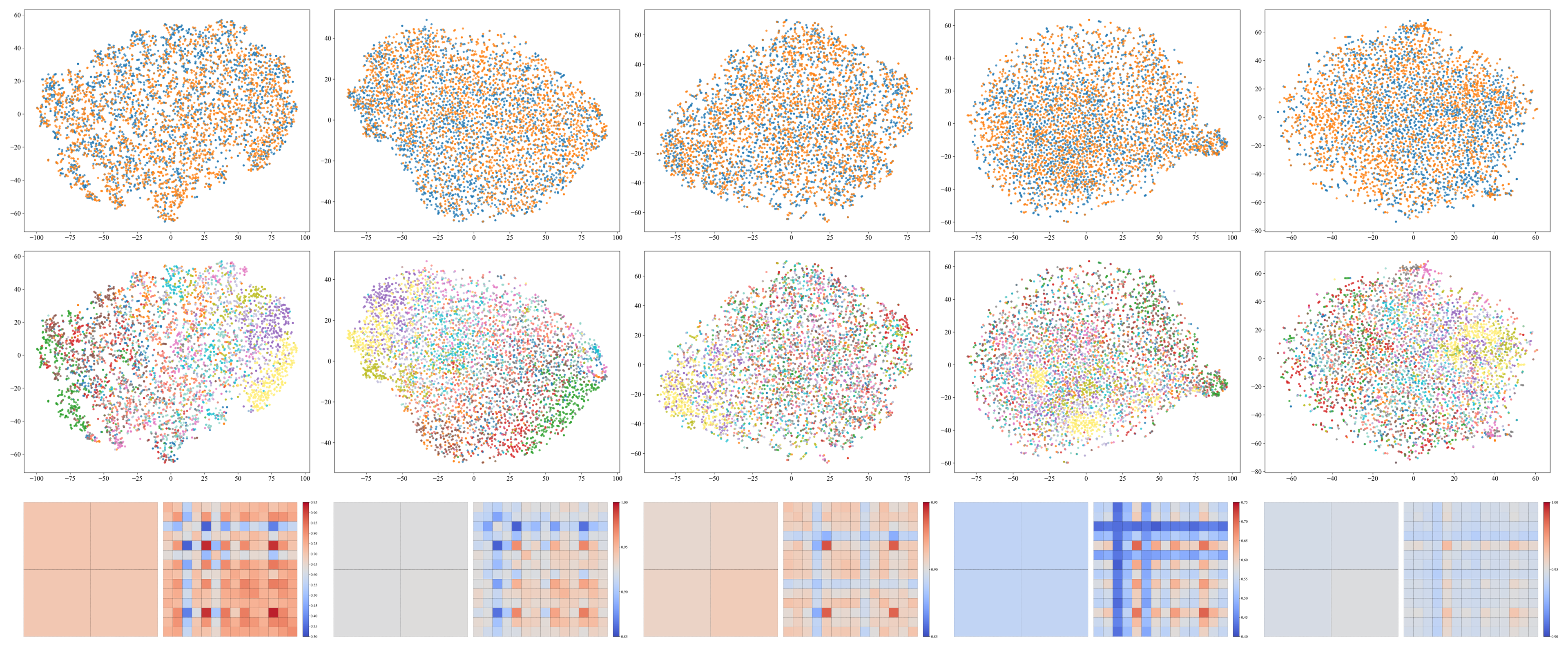}
\end{center}
\caption[\textit{t}-SNE and RSA of frozen representations on Tsinghua-RSVP.]{%
\textit{t}-SNE and RSA of frozen representations on Tsinghua-RSVP. Columns show BIOT, CBraMod, EEGPT, LaBraM, and REVE from left to right. The top two rows show shared \textit{t}-SNE coordinates colored by task labels and subject identity, respectively; the bottom row shows the corresponding task (left) and subject (right) RSA matrices. Best viewed via zoom-in.}
\label{fig:2-5}
\end{figure}

Figure~\ref{fig:2-5} provides corresponding qualitative evidence. Task-colored \textit{t}-SNE embeddings show limited class separation, and the task-wise RSA matrices lack a consistent diagonal pattern. Subject-colored embeddings instead reveal clearer local clustering, with marked heterogeneity in subject-wise RSA matrices.

\begin{table*}[htbp]
\caption{linear probe and variance decomposition of frozen representations on Tsinghua-RSVP.}
\label{tab:eegfm-tsinghua-rsvp}
\centering
\small
\setlength{\tabcolsep}{8pt}
\renewcommand{\arraystretch}{1.0}
\begin{tabular}{llcccccc}
\toprule
\textbf{Model} & \textbf{Parameter} & \textbf{Task BA}
& \textbf{Subject BA}
& \(\mathbf{P_{\mathrm{task}}}\)
& \(\mathbf{P_{\mathrm{subj}}}\)
& \(\mathbf{P_{\mathrm{inter}}}\)
& \(\mathbf{P_{\mathrm{res}}}\) \\
\midrule
\multicolumn{2}{l}{Chance level}
& 0.500 & 0.071 & -- & -- & -- & -- \\
\addlinespace
\multirow{2}{*}{BIOT}
& RandomInit
& \textbf{0.571} & 0.420 & \textbf{0.0028} & 0.1962
& 0.0015 & \textbf{0.7995} \\
& Pretrained
& 0.569 & \textbf{0.452} & 0.0017 & \textbf{0.2864}
& \textbf{0.0018} & 0.7101 \\
\addlinespace
\multirow{2}{*}{CBraMod}
& RandomInit
& \textbf{0.682} & 0.174 & \textbf{0.0106} & 0.0133
& \textbf{0.0064} & \textbf{0.9696} \\
& Pretrained
& 0.622 & \textbf{0.339} & 0.0032 & \textbf{0.2093}
& 0.0029 & 0.7845 \\
\addlinespace
\multirow{2}{*}{EEGPT}
& RandomInit
& 0.577 & 0.380 & 0.0008 & 0.0108
& \textbf{0.0022} & \textbf{0.9863} \\
& Pretrained
& \textbf{0.587} & \textbf{0.421} & \textbf{0.0019} & \textbf{0.0872}
& 0.0017 & 0.9092 \\
\addlinespace
\multirow{2}{*}{LaBraM}
& RandomInit
& \textbf{0.712} & 0.131 & \textbf{0.0136} & 0.0135
& \textbf{0.0091} & \textbf{0.9637} \\
& Pretrained
& 0.638 & \textbf{0.401} & 0.0013 & \textbf{0.0581}
& 0.0020 & 0.9385 \\
\addlinespace
\multirow{2}{*}{REVE}
& RandomInit
& 0.736 & 0.204 & \textbf{0.0090} & 0.0150
& \textbf{0.0125} & \textbf{0.9636} \\
& Pretrained
& \textbf{0.737} & \textbf{0.518} & 0.0056 & \textbf{0.0566}
& 0.0055 & 0.9323 \\
\bottomrule
\end{tabular}

\vspace{3pt}
\parbox{0.95\textwidth}{\footnotesize
\textit{Note:} BA denotes balanced accuracy. \(P_{\mathrm{task}}\), \(P_{\mathrm{subj}}\), \(P_{\mathrm{inter}}\), and \(P_{\mathrm{res}}\) denote task, subject, interaction, and residual variance proportions, respectively. Bold indicates the larger value in each model pair.}
\end{table*}

\clearpage
\section{Evaluation of MAE-style Models}
\label{appendix:mae-evaluation}

All 27 MAE-style models use the same pretraining corpus and settings, differing only in masking configuration; linear probes use a common seed. Across datasets, pretraining consistently improves subject identity decoding and subject-related variation over random initialization. Task gains vary by dataset and configuration and, even when large, are not accompanied by comparably large task-attributable variation. 
%Figure~\ref{fig:4} shows \textit{t}-SNE and RSA for the task-BA-optimal configuration on each dataset; other configurations exhibit similar task--subject patterns and are omitted. 
Detailed linear probe and variance-decomposition results for all masking configurations are reported in the following tables. 

\subsection{BCI-IV-2a}
\label{appendix:mae-style-bci-iv-2a}

On BCI-IV-2a (Table~\ref{tab:mae-style-bci-iv-2a}), all 27 masking configurations improve subject BA over random initialization, while 26 improve task BA, with median increases of 57.10 and 5.02 percentage points, respectively. The highest task BA (\(0.392\)) is achieved by temporal masking at \(\rho=0.8\), with task and subject BA gains of 10.07 and 65.43 percentage points, respectively.

Variance decomposition remains dominated by non-task components: \(P_{\mathrm{task}}\) is lower than \(P_{\mathrm{subj}}\), \(P_{\mathrm{inter}}\), and \(P_{\mathrm{res}}\) under every configuration. Relative to random initialization, \(P_{\mathrm{subj}}\) increases and \(P_{\mathrm{res}}\) decreases throughout, with median changes of +33.93 and -34.31 percentage points, respectively. By contrast, \(P_{\mathrm{task}}\) has a median increase of 0.37 percentage points and remains small even at its maximum (\(0.0111\)). Thus, improvements in task decoding coincide with substantial subject-related and subject-dependent variation, rather than a comparably large increase in shared task-related variation.

\begin{table*}[htbp]
\caption{linear probe and variance decomposition of frozen representations on BCI-IV-2a.}
\label{tab:mae-style-bci-iv-2a}
\centering
\small
\setlength{\tabcolsep}{8pt}
\renewcommand{\arraystretch}{1.0}
\begin{tabular}{lcccccc}
\toprule
\textbf{Parameter} & \textbf{Task BA} & \textbf{Subject BA}
& \textbf{\(P_{\mathrm{task}}\)} & \textbf{\(P_{\mathrm{subj}}\)}
& \textbf{\(P_{\mathrm{inter}}\)} & \textbf{\(P_{\mathrm{res}}\)} \\
\midrule
Chance level & 0.250 & 0.111 & -- & -- & -- & -- \\
\addlinespace
RandomInit & 0.291 & 0.285 & 0.0012 & 0.0148 & 0.0058 & \textbf{0.9782} \\
\addlinespace
Random mask (\(\rho=0.1\))   & 0.308 & 0.666 & 0.0030 & 0.1777 & 0.0053 & 0.8141 \\
Random mask (\(\rho=0.2\))   & 0.314 & 0.733 & 0.0030 & 0.2063 & 0.0049 & 0.7858 \\
Random mask (\(\rho=0.3\))   & 0.328 & 0.721 & 0.0025 & 0.3064 & 0.0040 & 0.6870 \\
Random mask (\(\rho=0.4\))   & 0.311 & 0.743 & 0.0029 & 0.2448 & 0.0046 & 0.7477 \\
Random mask (\(\rho=0.5\))   & 0.288 & 0.728 & 0.0022 & 0.2916 & 0.0046 & 0.7016 \\
Random mask (\(\rho=0.6\))   & 0.311 & 0.753 & 0.0028 & 0.2487 & 0.0047 & 0.7438 \\
Random mask (\(\rho=0.7\))   & 0.331 & 0.745 & 0.0027 & 0.3009 & 0.0048 & 0.6917 \\
Random mask (\(\rho=0.8\))   & 0.321 & 0.801 & 0.0026 & 0.3157 & 0.0052 & 0.6765 \\
Random mask (\(\rho=0.9\))   & 0.361 & 0.924 & 0.0053 & 0.3513 & 0.0084 & 0.6351 \\
Random mask (\(\rho=0.95\))  & 0.347 & 0.915 & 0.0077 & 0.3738 & 0.0093 & 0.6093 \\
Random mask (\(\rho=0.96\))  & 0.345 & 0.882 & 0.0057 & 0.3407 & 0.0086 & 0.6450 \\
Random mask (\(\rho=0.97\))  & 0.348 & 0.838 & 0.0062 & 0.3809 & 0.0088 & 0.6041 \\
Random mask (\(\rho=0.98\))  & 0.341 & 0.856 & 0.0066 & 0.3646 & 0.0088 & 0.6199 \\
Random mask (\(\rho=0.99\))  & 0.332 & 0.787 & 0.0051 & 0.3481 & 0.0067 & 0.6401 \\
Random mask (\(\rho=0.995\)) & 0.323 & 0.727 & 0.0049 & 0.3576 & 0.0058 & 0.6317 \\
\addlinespace
Spatial mask (\(\rho=0.5\))  & 0.372 & 0.919 & 0.0038 & 0.3541 & 0.0065 & 0.6357 \\
Spatial mask (\(\rho=0.6\))  & 0.378 & 0.901 & 0.0036 & 0.3382 & 0.0064 & 0.6518 \\
Spatial mask (\(\rho=0.7\))  & 0.385 & 0.912 & 0.0034 & 0.3701 & 0.0060 & 0.6206 \\
Spatial mask (\(\rho=0.8\))  & 0.373 & 0.931 & 0.0035 & 0.3457 & 0.0061 & 0.6447 \\
Spatial mask (\(\rho=0.9\))  & 0.341 & 0.887 & 0.0041 & 0.3991 & 0.0072 & 0.5895 \\
Spatial mask (\(\rho=0.95\)) & 0.318 & 0.836 & 0.0049 & 0.4371 & 0.0063 & 0.5517 \\
\addlinespace
Temporal mask (\(\rho=0.5\))  & 0.385 & 0.889 & 0.0086 & \textbf{0.4540} & 0.0164 & 0.5210 \\
Temporal mask (\(\rho=0.6\))  & 0.373 & 0.868 & 0.0092 & 0.4102 & 0.0172 & 0.5634 \\
Temporal mask (\(\rho=0.7\))  & 0.378 & \textbf{0.940} & 0.0087 & 0.4006 & 0.0153 & 0.5754 \\
Temporal mask (\(\rho=0.8\))  & \textbf{0.392} & 0.939 & 0.0103 & 0.4447 & \textbf{0.0185} & 0.5265 \\
Temporal mask (\(\rho=0.9\))  & 0.390 & 0.892 & \textbf{0.0111} & 0.4342 & 0.0155 & 0.5392 \\
Temporal mask (\(\rho=0.95\)) & 0.314 & 0.770 & 0.0049 & 0.4516 & 0.0059 & 0.5376 \\
\bottomrule
\end{tabular}
\vspace{3pt}

\parbox{0.95\textwidth}{\footnotesize
\textit{Note:} BA denotes balanced accuracy. \(P_{\mathrm{task}}\), \(P_{\mathrm{subj}}\), \(P_{\mathrm{inter}}\), and \(P_{\mathrm{res}}\) denote task, subject, interaction, and residual variance proportions, respectively. Boldface denotes the maximum value within each column.}
\end{table*}

\clearpage
\subsection{BigP3BCI-F}
\label{appendix:mae-style-bigp3bci-f}

On BigP3BCI-F (Table~\ref{tab:mae-style-bigp3bci-f}), all 27 masking configurations improve both task and subject BA over random initialization, with median increases of 2.64 and 40.78 percentage points, respectively. The highest task BA (\(0.588\)) is achieved by temporal masking at \(\rho=0.6\), with task and subject BA gains of 4.39 and 44.48 percentage points, respectively.

Variance decomposition remains dominated by non-task components: \(P_{\mathrm{task}}\) is lower than \(P_{\mathrm{subj}}\), \(P_{\mathrm{inter}}\), and \(P_{\mathrm{res}}\) under every configuration. Relative to random initialization, \(P_{\mathrm{subj}}\) increases and \(P_{\mathrm{res}}\) decreases throughout, with median changes of +39.41 and -39.77 percentage points, respectively. By contrast, \(P_{\mathrm{task}}\) has a median increase of 0.01 percentage points and remains small even at its maximum (\(0.0011\)). Thus, improvements in task decoding coincide with substantial subject-related and subject-dependent variation, rather than a comparably large increase in shared task-related variation.

\begin{table*}[htbp]
\caption{linear probe and variance decomposition of frozen
representations on BigP3BCI-F.}
\label{tab:mae-style-bigp3bci-f}
\centering
\small
\setlength{\tabcolsep}{8pt}
\renewcommand{\arraystretch}{1.0}
\begin{tabular}{lcccccc}
\toprule
\textbf{Parameter} & \textbf{Task BA} & \textbf{Subject BA}
& \textbf{\(P_{\mathrm{task}}\)} & \textbf{\(P_{\mathrm{subj}}\)}
& \textbf{\(P_{\mathrm{inter}}\)} & \textbf{\(P_{\mathrm{res}}\)} \\
\midrule
Chance level & 0.500 & 0.100 & -- & -- & -- & -- \\
\addlinespace
RandomInit & 0.544 & 0.450 & 0.0004 & 0.0054 & 0.0012 & \textbf{0.9930} \\
\addlinespace
Random mask (\(\rho=0.1\))   & 0.551 & 0.692 & 0.0006 & 0.0780 & 0.0022 & 0.9192 \\
Random mask (\(\rho=0.2\))   & 0.574 & 0.831 & \textbf{0.0011} & 0.1798 & \textbf{0.0049} & 0.8141 \\
Random mask (\(\rho=0.3\))   & 0.574 & 0.816 & 0.0007 & 0.2227 & 0.0030 & 0.7736 \\
Random mask (\(\rho=0.4\))   & 0.578 & 0.857 & 0.0007 & 0.2059 & 0.0032 & 0.7902 \\
Random mask (\(\rho=0.5\))   & 0.568 & 0.847 & 0.0008 & 0.2317 & 0.0040 & 0.7635 \\
Random mask (\(\rho=0.6\))   & 0.572 & 0.870 & 0.0006 & 0.2077 & 0.0022 & 0.7895 \\
Random mask (\(\rho=0.7\))   & 0.580 & 0.886 & 0.0009 & 0.1636 & 0.0044 & 0.8311 \\
Random mask (\(\rho=0.8\))   & 0.581 & \textbf{0.901} & 0.0006 & 0.1635 & 0.0032 & 0.8328 \\
Random mask (\(\rho=0.9\))   & 0.567 & 0.891 & 0.0006 & 0.2515 & 0.0027 & 0.7452 \\
Random mask (\(\rho=0.95\))  & 0.581 & 0.862 & 0.0005 & 0.3559 & 0.0022 & 0.6413 \\
Random mask (\(\rho=0.96\))  & 0.570 & 0.857 & 0.0005 & 0.3494 & 0.0024 & 0.6476 \\
Random mask (\(\rho=0.97\))  & 0.571 & 0.833 & 0.0005 & 0.3888 & 0.0024 & 0.6083 \\
Random mask (\(\rho=0.98\))  & 0.572 & 0.792 & 0.0004 & 0.4423 & 0.0019 & 0.5554 \\
Random mask (\(\rho=0.99\))  & 0.569 & 0.734 & 0.0006 & 0.4901 & 0.0023 & 0.5070 \\
Random mask (\(\rho=0.995\)) & 0.559 & 0.669 & 0.0005 & 0.5162 & 0.0019 & 0.4814 \\
\addlinespace
Spatial mask (\(\rho=0.5\))  & 0.546 & 0.894 & 0.0003 & 0.4154 & 0.0012 & 0.5831 \\
Spatial mask (\(\rho=0.6\))  & 0.553 & 0.884 & 0.0003 & 0.4483 & 0.0014 & 0.5500 \\
Spatial mask (\(\rho=0.7\))  & 0.554 & 0.896 & 0.0003 & 0.4212 & 0.0014 & 0.5771 \\
Spatial mask (\(\rho=0.8\))  & 0.548 & 0.891 & 0.0004 & 0.4546 & 0.0013 & 0.5437 \\
Spatial mask (\(\rho=0.9\))  & 0.560 & 0.854 & 0.0004 & 0.4586 & 0.0018 & 0.5393 \\
Spatial mask (\(\rho=0.95\)) & 0.566 & 0.749 & 0.0004 & 0.4598 & 0.0021 & 0.5376 \\
\addlinespace
Temporal mask (\(\rho=0.5\))  & 0.574 & 0.854 & 0.0008 & 0.3868 & 0.0038 & 0.6085 \\
Temporal mask (\(\rho=0.6\))  & \textbf{0.588} & 0.894 & 0.0008 & 0.4054 & 0.0041 & 0.5897 \\
Temporal mask (\(\rho=0.7\))  & 0.576 & 0.881 & 0.0010 & 0.3994 & 0.0043 & 0.5953 \\
Temporal mask (\(\rho=0.8\))  & 0.588 & 0.896 & 0.0009 & 0.4596 & 0.0036 & 0.5360 \\
Temporal mask (\(\rho=0.9\))  & 0.577 & 0.869 & 0.0009 & 0.5433 & 0.0043 & 0.4515 \\
Temporal mask (\(\rho=0.95\)) & 0.548 & 0.774 & 0.0006 & \textbf{0.6016} & 0.0021 & 0.3958 \\
\bottomrule
\end{tabular}
\vspace{3pt}

\parbox{0.95\textwidth}{\footnotesize
\textit{Note:} BA denotes balanced accuracy. \(P_{\mathrm{task}}\), \(P_{\mathrm{subj}}\), \(P_{\mathrm{inter}}\), and \(P_{\mathrm{res}}\) denote task, subject, interaction, and residual variance proportions, respectively. Boldface denotes the maximum value within each column, determined using unrounded values.}
\end{table*}

\clearpage
\subsection{Giga-SSVEP}
\label{appendix:mae-style-giga-ssvep}

On Giga-SSVEP (Table~\ref{tab:mae-style-giga-ssvep}), all 27 masking
configurations improve both task and subject BA over random
initialization, with median increases of 4.67 and 57.96 percentage
points, respectively. The highest task BA (\(0.161\)) is achieved
by spatial masking at \(\rho=0.7\), with task and subject BA gains
of 6.78 and 69.85 percentage points, respectively.

Variance decomposition remains dominated by non-task components:
\(P_{\mathrm{task}}\) is lower than \(P_{\mathrm{subj}}\),
\(P_{\mathrm{inter}}\), and \(P_{\mathrm{res}}\) under every
configuration. Relative to random initialization,
\(P_{\mathrm{subj}}\) increases and \(P_{\mathrm{res}}\) decreases
throughout, with median changes of +35.53 and -38.31 percentage
points, respectively. By contrast, \(P_{\mathrm{task}}\) has a
median increase of 0.70 percentage points and remains small even at
its maximum (\(0.0126\)). Thus, improvements in task decoding
coincide with substantial subject-related and subject-dependent
variation, rather than a comparably large increase in shared
task-related variation.

\begin{table*}[htbp]
\caption{linear probe and variance decomposition of frozen
representations on Giga-SSVEP.}
\label{tab:mae-style-giga-ssvep}
\centering
\small
\setlength{\tabcolsep}{8pt}
\renewcommand{\arraystretch}{1.0}
\begin{tabular}{lcccccc}
\toprule
\textbf{Parameter} & \textbf{Task BA} & \textbf{Subject BA}
& \textbf{\(P_{\mathrm{task}}\)} & \textbf{\(P_{\mathrm{subj}}\)}
& \textbf{\(P_{\mathrm{inter}}\)} & \textbf{\(P_{\mathrm{res}}\)} \\
\midrule
Chance level & 0.083 & 0.033 & -- & -- & -- & -- \\
\addlinespace
RandomInit & 0.093 & 0.148 & 0.0015 & 0.0284 & 0.0238 & \textbf{0.9463} \\
\addlinespace
Random mask (\(\rho=0.1\))   & 0.117 & 0.568 & 0.0062 & 0.2814 & 0.0391 & 0.6732 \\
Random mask (\(\rho=0.2\))   & 0.123 & 0.603 & 0.0065 & 0.2917 & 0.0417 & 0.6601 \\
Random mask (\(\rho=0.3\))   & 0.121 & 0.614 & 0.0073 & 0.3280 & 0.0422 & 0.6226 \\
Random mask (\(\rho=0.4\))   & 0.124 & 0.614 & 0.0075 & 0.3275 & 0.0420 & 0.6230 \\
Random mask (\(\rho=0.5\))   & 0.129 & 0.643 & 0.0073 & 0.3520 & 0.0405 & 0.6003 \\
Random mask (\(\rho=0.6\))   & 0.124 & 0.660 & 0.0072 & 0.3360 & 0.0385 & 0.6183 \\
Random mask (\(\rho=0.7\))   & 0.124 & 0.702 & 0.0071 & 0.3246 & 0.0404 & 0.6279 \\
Random mask (\(\rho=0.8\))   & 0.140 & 0.728 & 0.0074 & 0.3069 & 0.0402 & 0.6456 \\
Random mask (\(\rho=0.9\))   & 0.146 & 0.730 & 0.0077 & 0.3513 & 0.0418 & 0.5992 \\
Random mask (\(\rho=0.95\))  & 0.146 & 0.760 & 0.0097 & 0.3935 & 0.0394 & 0.5573 \\
Random mask (\(\rho=0.96\))  & 0.143 & 0.732 & 0.0124 & 0.3778 & 0.0410 & 0.5687 \\
Random mask (\(\rho=0.97\))  & 0.136 & 0.730 & 0.0126 & 0.3808 & 0.0413 & 0.5653 \\
Random mask (\(\rho=0.98\))  & 0.140 & 0.713 & 0.0109 & 0.3926 & 0.0418 & 0.5547 \\
Random mask (\(\rho=0.99\))  & 0.134 & 0.663 & 0.0110 & 0.3809 & 0.0400 & 0.5682 \\
Random mask (\(\rho=0.995\)) & 0.123 & 0.646 & 0.0093 & 0.3879 & 0.0397 & 0.5632 \\
\addlinespace
Spatial mask (\(\rho=0.5\))  & 0.153 & 0.835 & 0.0067 & 0.4490 & 0.0390 & 0.5053 \\
Spatial mask (\(\rho=0.6\))  & 0.158 & 0.835 & 0.0080 & 0.4377 & 0.0400 & 0.5143 \\
Spatial mask (\(\rho=0.7\))  & \textbf{0.161} & \textbf{0.847} & 0.0071 & 0.4454 & 0.0376 & 0.5099 \\
Spatial mask (\(\rho=0.8\))  & 0.150 & 0.818 & 0.0085 & \textbf{0.4648} & 0.0381 & 0.4886 \\
Spatial mask (\(\rho=0.9\))  & 0.150 & 0.783 & 0.0105 & 0.4299 & 0.0375 & 0.5220 \\
Spatial mask (\(\rho=0.95\)) & 0.132 & 0.742 & 0.0093 & 0.4096 & 0.0375 & 0.5436 \\
\addlinespace
Temporal mask (\(\rho=0.5\))  & 0.152 & 0.736 & 0.0105 & 0.3736 & 0.0457 & 0.5702 \\
Temporal mask (\(\rho=0.6\))  & 0.146 & 0.745 & 0.0105 & 0.3967 & 0.0434 & 0.5493 \\
Temporal mask (\(\rho=0.7\))  & 0.152 & 0.737 & \textbf{0.0126} & 0.3838 & 0.0452 & 0.5585 \\
Temporal mask (\(\rho=0.8\))  & 0.148 & 0.714 & 0.0112 & 0.3909 & 0.0460 & 0.5519 \\
Temporal mask (\(\rho=0.9\))  & 0.139 & 0.697 & 0.0105 & 0.3869 & \textbf{0.0464} & 0.5562 \\
Temporal mask (\(\rho=0.95\)) & 0.119 & 0.630 & 0.0068 & 0.4077 & 0.0426 & 0.5428 \\
\bottomrule
\end{tabular}
\vspace{3pt}

\parbox{0.95\textwidth}{\footnotesize
\textit{Note:} BA denotes balanced accuracy. \(P_{\mathrm{task}}\), \(P_{\mathrm{subj}}\), \(P_{\mathrm{inter}}\), and \(P_{\mathrm{res}}\) denote task, subject, interaction, and residual variance proportions, respectively. Boldface denotes the maximum value within each column, determined using unrounded values.}
\end{table*}

\clearpage
\subsection{SEED-V}
\label{appendix:mae-style-seed-v}

On SEED-V (Table~\ref{tab:mae-style-seed-v}), all 27 masking configurations improve both task and subject BA over random initialization, with median increases of 10.89 and 50.24 percentage points, respectively. The highest task BA (\(0.345\)) is achieved by spatial masking at \(\rho=0.5\), with task and subject BA gains of 12.83 and 46.43 percentage points, respectively.

Variance decomposition remains dominated by non-task components: \(P_{\mathrm{task}}\) is lower than \(P_{\mathrm{subj}}\), \(P_{\mathrm{inter}}\), and \(P_{\mathrm{res}}\) under every configuration. Relative to random initialization, \(P_{\mathrm{subj}}\) increases and \(P_{\mathrm{res}}\) decreases throughout, with median changes of +40.37 and -42.96 percentage points, respectively. By contrast, \(P_{\mathrm{task}}\) has a median increase of 0.81 percentage points and remains small even at its maximum (\(0.0108\)). Thus, improvements in task decoding coincide with substantial subject-related and subject-dependent variation, rather than a comparably large increase in shared task-related variation.

\begin{table*}[htbp]
\caption{linear probe and variance decomposition of frozen
representations on SEED-V.}
\label{tab:mae-style-seed-v}
\centering
\small
\setlength{\tabcolsep}{8pt}
\renewcommand{\arraystretch}{1.0}
\begin{tabular}{lcccccc}
\toprule
\textbf{Parameter} & \textbf{Task BA} & \textbf{Subject BA}
& \textbf{\(P_{\mathrm{task}}\)} & \textbf{\(P_{\mathrm{subj}}\)}
& \textbf{\(P_{\mathrm{inter}}\)} & \textbf{\(P_{\mathrm{res}}\)} \\
\midrule
Chance level & 0.200 & 0.063 & -- & -- & -- & -- \\
\addlinespace
RandomInit & 0.216 & 0.285 & 0.0005 & 0.0259 & 0.0040 & \textbf{0.9695} \\
\addlinespace
Random mask (\(\rho=0.1\))   & 0.306 & 0.705 & 0.0090 & 0.4116 & 0.0203 & 0.5592 \\
Random mask (\(\rho=0.2\))   & 0.312 & 0.755 & 0.0087 & 0.4226 & 0.0207 & 0.5480 \\
Random mask (\(\rho=0.3\))   & 0.306 & 0.766 & 0.0097 & 0.4455 & 0.0216 & 0.5232 \\
Random mask (\(\rho=0.4\))   & 0.288 & 0.764 & 0.0087 & 0.4296 & 0.0214 & 0.5403 \\
Random mask (\(\rho=0.5\))   & 0.292 & 0.785 & 0.0104 & 0.4381 & 0.0236 & 0.5279 \\
Random mask (\(\rho=0.6\))   & 0.314 & 0.777 & 0.0087 & 0.4350 & 0.0230 & 0.5332 \\
Random mask (\(\rho=0.7\))   & 0.317 & 0.788 & 0.0080 & 0.4305 & 0.0216 & 0.5399 \\
Random mask (\(\rho=0.8\))   & 0.323 & 0.793 & 0.0091 & 0.4308 & 0.0226 & 0.5375 \\
Random mask (\(\rho=0.9\))   & 0.324 & 0.797 & 0.0076 & 0.4676 & 0.0233 & 0.5016 \\
Random mask (\(\rho=0.95\))  & 0.343 & 0.788 & 0.0086 & 0.4305 & 0.0251 & 0.5359 \\
Random mask (\(\rho=0.96\))  & 0.341 & 0.787 & 0.0084 & 0.3997 & 0.0260 & 0.5659 \\
Random mask (\(\rho=0.97\))  & 0.331 & 0.811 & 0.0089 & 0.3949 & 0.0272 & 0.5690 \\
Random mask (\(\rho=0.98\))  & 0.336 & 0.789 & 0.0093 & 0.3783 & 0.0261 & 0.5863 \\
Random mask (\(\rho=0.99\))  & 0.321 & 0.765 & 0.0070 & 0.3764 & 0.0221 & 0.5945 \\
Random mask (\(\rho=0.995\)) & 0.316 & 0.746 & 0.0064 & 0.4046 & 0.0240 & 0.5650 \\
\addlinespace
Spatial mask (\(\rho=0.5\))  & \textbf{0.345} & 0.749 & 0.0082 & 0.4571 & \textbf{0.0283} & 0.5065 \\
Spatial mask (\(\rho=0.6\))  & 0.325 & 0.758 & 0.0089 & 0.4422 & 0.0282 & 0.5207 \\
Spatial mask (\(\rho=0.7\))  & 0.328 & 0.789 & 0.0084 & 0.4720 & 0.0279 & 0.4917 \\
Spatial mask (\(\rho=0.8\))  & 0.344 & 0.801 & 0.0085 & 0.4628 & 0.0267 & 0.5020 \\
Spatial mask (\(\rho=0.9\))  & 0.335 & 0.830 & 0.0089 & 0.4786 & 0.0267 & 0.4858 \\
Spatial mask (\(\rho=0.95\)) & 0.341 & 0.853 & 0.0087 & \textbf{0.4822} & 0.0264 & 0.4827 \\
\addlinespace
Temporal mask (\(\rho=0.5\))  & 0.344 & \textbf{0.868} & 0.0072 & 0.4253 & 0.0228 & 0.5448 \\
Temporal mask (\(\rho=0.6\))  & 0.323 & 0.804 & 0.0069 & 0.4188 & 0.0232 & 0.5511 \\
Temporal mask (\(\rho=0.7\))  & 0.331 & 0.802 & 0.0065 & 0.4181 & 0.0217 & 0.5537 \\
Temporal mask (\(\rho=0.8\))  & 0.336 & 0.783 & 0.0063 & 0.4098 & 0.0229 & 0.5610 \\
Temporal mask (\(\rho=0.9\))  & 0.329 & 0.746 & 0.0070 & 0.3932 & 0.0239 & 0.5759 \\
Temporal mask (\(\rho=0.95\)) & 0.316 & 0.736 & \textbf{0.0108} & 0.4280 & 0.0278 & 0.5334 \\
\bottomrule
\end{tabular}
\vspace{3pt}

\parbox{0.95\textwidth}{\footnotesize
\textit{Note:} BA denotes balanced accuracy. \(P_{\mathrm{task}}\), \(P_{\mathrm{subj}}\), \(P_{\mathrm{inter}}\), and \(P_{\mathrm{res}}\) denote task, subject, interaction, and residual variance proportions, respectively. Boldface denotes the maximum value within each column, determined using unrounded values.}
\end{table*}

\clearpage
\subsection{Tsinghua-RSVP}
\label{appendix:mae-style-tsinghua-rsvp}

On Tsinghua-RSVP (Table~\ref{tab:mae-style-tsinghua-rsvp}), all 27 masking configurations improve subject BA over random initialization, while 26 improve task BA, with median increases of 37.71 and 4.73 percentage points, respectively. The highest task BA (\(0.712\)) is achieved by temporal masking at \(\rho=0.5\), with task and subject BA gains of 7.11 and 36.44 percentage points, respectively.

Variance decomposition shows a different pattern from that observed on the other datasets: \(P_{\mathrm{task}}\) is lower than \(P_{\mathrm{subj}}\) and \(P_{\mathrm{res}}\), but higher than \(P_{\mathrm{inter}}\), under every masking configuration. Relative to random initialization, \(P_{\mathrm{subj}}\) increases and \(P_{\mathrm{res}}\) decreases throughout, with median changes of +22.34 and -21.11 percentage points, respectively. In contrast, \(P_{\mathrm{task}}\) decreases under all configurations, with a median decrease of 0.82 percentage points. Thus, improved task decoding does not coincide with an increase in the proportion of variation associated with the shared task effect.

\begin{table*}[htbp]
\caption{linear probe and variance decomposition of frozen
representations on Tsinghua-RSVP.}
\label{tab:mae-style-tsinghua-rsvp}
\centering
\small
\setlength{\tabcolsep}{8pt}
\renewcommand{\arraystretch}{1.0}
\begin{tabular}{lcccccc}
\toprule
\textbf{Parameter} & \textbf{Task BA} & \textbf{Subject BA}
& \textbf{\(P_{\mathrm{task}}\)} & \textbf{\(P_{\mathrm{subj}}\)}
& \textbf{\(P_{\mathrm{inter}}\)} & \textbf{\(P_{\mathrm{res}}\)} \\
\midrule
Chance level & 0.500 & 0.071 & -- & -- & -- & -- \\
\addlinespace
RandomInit & 0.641 & 0.246 & \textbf{0.0123} & 0.0253 & \textbf{0.0062} & \textbf{0.9562} \\
\addlinespace
Random mask (\(\rho=0.1\))   & 0.642 & 0.485 & 0.0074 & 0.1077 & 0.0043 & 0.8806 \\
Random mask (\(\rho=0.2\))   & 0.672 & 0.530 & 0.0056 & 0.2073 & 0.0043 & 0.7828 \\
Random mask (\(\rho=0.3\))   & 0.687 & 0.530 & 0.0063 & 0.2164 & 0.0037 & 0.7736 \\
Random mask (\(\rho=0.4\))   & 0.678 & 0.542 & 0.0053 & 0.2287 & 0.0034 & 0.7627 \\
Random mask (\(\rho=0.5\))   & 0.688 & 0.585 & 0.0052 & 0.2512 & 0.0036 & 0.7400 \\
Random mask (\(\rho=0.6\))   & 0.686 & 0.569 & 0.0049 & 0.2439 & 0.0031 & 0.7481 \\
Random mask (\(\rho=0.7\))   & 0.686 & 0.663 & 0.0045 & 0.2136 & 0.0038 & 0.7781 \\
Random mask (\(\rho=0.8\))   & 0.689 & 0.623 & 0.0047 & 0.2320 & 0.0046 & 0.7587 \\
Random mask (\(\rho=0.9\))   & 0.695 & 0.674 & 0.0044 & 0.2703 & 0.0030 & 0.7222 \\
Random mask (\(\rho=0.95\))  & 0.698 & \textbf{0.691} & 0.0042 & 0.2520 & 0.0029 & 0.7409 \\
Random mask (\(\rho=0.96\))  & 0.690 & 0.664 & 0.0042 & 0.2441 & 0.0029 & 0.7487 \\
Random mask (\(\rho=0.97\))  & 0.704 & 0.691 & 0.0040 & 0.2186 & 0.0030 & 0.7744 \\
Random mask (\(\rho=0.98\))  & 0.692 & 0.673 & 0.0041 & 0.2182 & 0.0029 & 0.7748 \\
Random mask (\(\rho=0.99\))  & 0.682 & 0.615 & 0.0050 & 0.2245 & 0.0037 & 0.7668 \\
Random mask (\(\rho=0.995\)) & 0.666 & 0.587 & 0.0043 & 0.2155 & 0.0042 & 0.7760 \\
\addlinespace
Spatial mask (\(\rho=0.5\))  & 0.654 & 0.661 & 0.0025 & \textbf{0.3642} & 0.0018 & 0.6315 \\
Spatial mask (\(\rho=0.6\))  & 0.637 & 0.687 & 0.0031 & 0.2866 & 0.0024 & 0.7078 \\
Spatial mask (\(\rho=0.7\))  & 0.672 & 0.671 & 0.0030 & 0.3398 & 0.0019 & 0.6552 \\
Spatial mask (\(\rho=0.8\))  & 0.678 & 0.691 & 0.0030 & 0.3152 & 0.0020 & 0.6797 \\
Spatial mask (\(\rho=0.9\))  & 0.688 & 0.678 & 0.0031 & 0.3050 & 0.0021 & 0.6897 \\
Spatial mask (\(\rho=0.95\)) & 0.689 & 0.663 & 0.0028 & 0.2083 & 0.0027 & 0.7862 \\
\addlinespace
Temporal mask (\(\rho=0.5\))  & \textbf{0.712} & 0.610 & 0.0031 & 0.2511 & 0.0026 & 0.7432 \\
Temporal mask (\(\rho=0.6\))  & 0.709 & 0.632 & 0.0035 & 0.2487 & 0.0027 & 0.7451 \\
Temporal mask (\(\rho=0.7\))  & 0.708 & 0.612 & 0.0032 & 0.2664 & 0.0027 & 0.7277 \\
Temporal mask (\(\rho=0.8\))  & 0.694 & 0.582 & 0.0034 & 0.2641 & 0.0026 & 0.7299 \\
Temporal mask (\(\rho=0.9\))  & 0.690 & 0.563 & 0.0029 & 0.2837 & 0.0026 & 0.7109 \\
Temporal mask (\(\rho=0.95\)) & 0.643 & 0.581 & 0.0032 & 0.2943 & 0.0027 & 0.6999 \\
\bottomrule
\end{tabular}
\vspace{3pt}

\parbox{0.95\textwidth}{\footnotesize
\textit{Note:} BA denotes balanced accuracy. \(P_{\mathrm{task}}\), \(P_{\mathrm{subj}}\), \(P_{\mathrm{inter}}\), and \(P_{\mathrm{res}}\) denote task, subject, interaction, and residual variance proportions, respectively. Boldface denotes the maximum value within each column, determined using unrounded values.}
\end{table*}

\clearpage
\section{Evaluation of MoCo-style Models}
\label{appendix:moco-evaluation}

Table~\ref{tab:moco-tau-0-07} shows that MoCo-style pretraining increases both task BA and subject BA across all five downstream datasets. The subject-BA gains are substantially larger than the task-BA gains. Pretraining also increases \(P_{\mathrm{subj}}\) and reduces \(P_{\mathrm{res}}\) on all five datasets, while \(P_{\mathrm{task}}\) increases on four datasets and decreases on Tsinghua-RSVP. Across all five datasets, \(P_{\mathrm{task}}\) remains lower than \(P_{\mathrm{subj}}\), \(P_{\mathrm{inter}}\), and \(P_{\mathrm{res}}\) after pretraining.

\begin{figure}[htbp]
\begin{center}
\includegraphics[width=\linewidth]{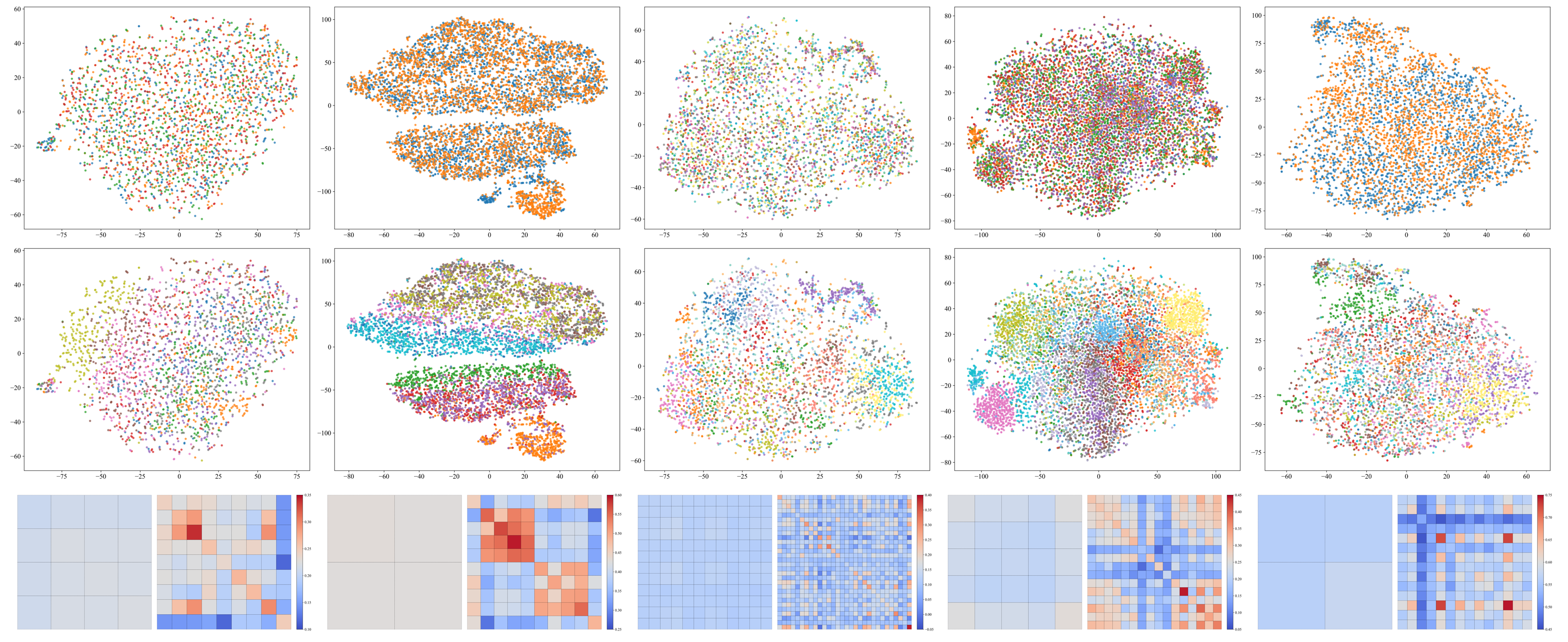}
\end{center}
\caption[\textit{t}-SNE and RSA of frozen MoCo-style representations]{%
\textit{t}-SNE and RSA of frozen MoCo-style representations. Columns correspond, from left to right, to BCI-IV-2a, BigP3BCI-F, Giga-SSVEP, SEED-V, and Tsinghua-RSVP datasets.}
\label{fig:6}
\end{figure}

The \textit{t}-SNE and RSA visualizations in Figure~\ref{fig:6} provide a qualitative complement, showing weaker task-wise organization than subject-wise structure. Thus, queue-based contrastive pretraining preferentially strengthens subject identity decoding, despite improvements in task decoding across all five datasets.

\begin{table*}[htbp]
\caption{linear probe and variance decomposition of frozen representations from MoCo-style pretraining across downstream datasets.}
\label{tab:moco-tau-0-07}
\centering
\small
\setlength{\tabcolsep}{6pt}
\renewcommand{\arraystretch}{1.0}
\begin{tabular}{cccccccc}
\toprule
\textbf{Dataset} & \textbf{Parameter} & \textbf{Task BA} & \textbf{Subject BA}
& \textbf{\(P_{\mathrm{task}}\)} & \textbf{\(P_{\mathrm{subj}}\)}
& \textbf{\(P_{\mathrm{inter}}\)} & \textbf{\(P_{\mathrm{res}}\)} \\
\midrule
\multirow{2}{*}{BCI-IV-2a}
& RandomInit & 0.291 & 0.285 & 0.0012 & 0.0148 & 0.0058 & \textbf{0.9782} \\
& Pretrained & \textbf{0.328} & \textbf{0.698} & \textbf{0.0022} & \textbf{0.0684} & \textbf{0.0075} & 0.9219 \\
\addlinespace
\multirow{2}{*}{BigP3BCI-F}
& RandomInit & 0.544 & 0.450 & 0.0004 & 0.0054 & 0.0012 & \textbf{0.9930} \\
& Pretrained & \textbf{0.581} & \textbf{0.641} & \textbf{0.0013} & \textbf{0.1831} & \textbf{0.0071} & 0.8085 \\
\addlinespace
\multirow{2}{*}{Giga-SSVEP}
& RandomInit & 0.093 & 0.148 & 0.0015 & 0.0284 & 0.0238 & \textbf{0.9463} \\
& Pretrained & \textbf{0.114} & \textbf{0.515} & \textbf{0.0042} & \textbf{0.1107} & \textbf{0.0306} & 0.8546 \\
\addlinespace
\multirow{2}{*}{SEED-V}
& RandomInit & 0.216 & 0.285 & 0.0005 & 0.0259 & 0.0040 & \textbf{0.9695} \\
& Pretrained & \textbf{0.274} & \textbf{0.704} & \textbf{0.0029} & \textbf{0.1074} & \textbf{0.0089} & 0.8809 \\
\addlinespace
\multirow{2}{*}{Tsinghua-RSVP}
& RandomInit & 0.641 & 0.246 & \textbf{0.0123} & 0.0253 & 0.0062 & \textbf{0.9562} \\
& Pretrained & \textbf{0.701} & \textbf{0.537} & 0.0053 & \textbf{0.0954} & \textbf{0.0064} & 0.8929 \\
\bottomrule
\end{tabular}
\vspace{3pt}
\parbox{0.95\textwidth}{\footnotesize
\textit{Note:} BA denotes balanced accuracy. \(P_{\mathrm{task}}\), \(P_{\mathrm{subj}}\), \(P_{\mathrm{inter}}\), and \(P_{\mathrm{res}}\) denote task, subject, interaction, and residual variance proportions, respectively. Bold indicates the larger value in each model pair.}
\end{table*}

\clearpage
\section{Interventions on Subject Identity Shortcuts}
\label{appendix:intervention}

\subsection{MAE Pretraining with Euclidean-Aligned Targets}
\label{appendix:ea-mae-result}

Table~\ref{tab:ea-mae} shows that Euclidean alignment of MAE reconstruction targets does not consistently suppress subject identity information. Relative to MAE, EA-MAE increases subject BA on BCI-IV-2a and Giga-SSVEP but decreases it on the other three datasets. Meanwhile, \(P_{\mathrm{subj}}\) increases on four datasets and decreases on SEED-V. Task BA increases across all five datasets, although the gains on Giga-SSVEP and SEED-V are small. In contrast, \(P_{\mathrm{task}}\) increases on three datasets and decreases on BigP3BCI-F and Tsinghua-RSVP.

\begin{figure}[htbp]
    \begin{center}
    \includegraphics[width=\linewidth]{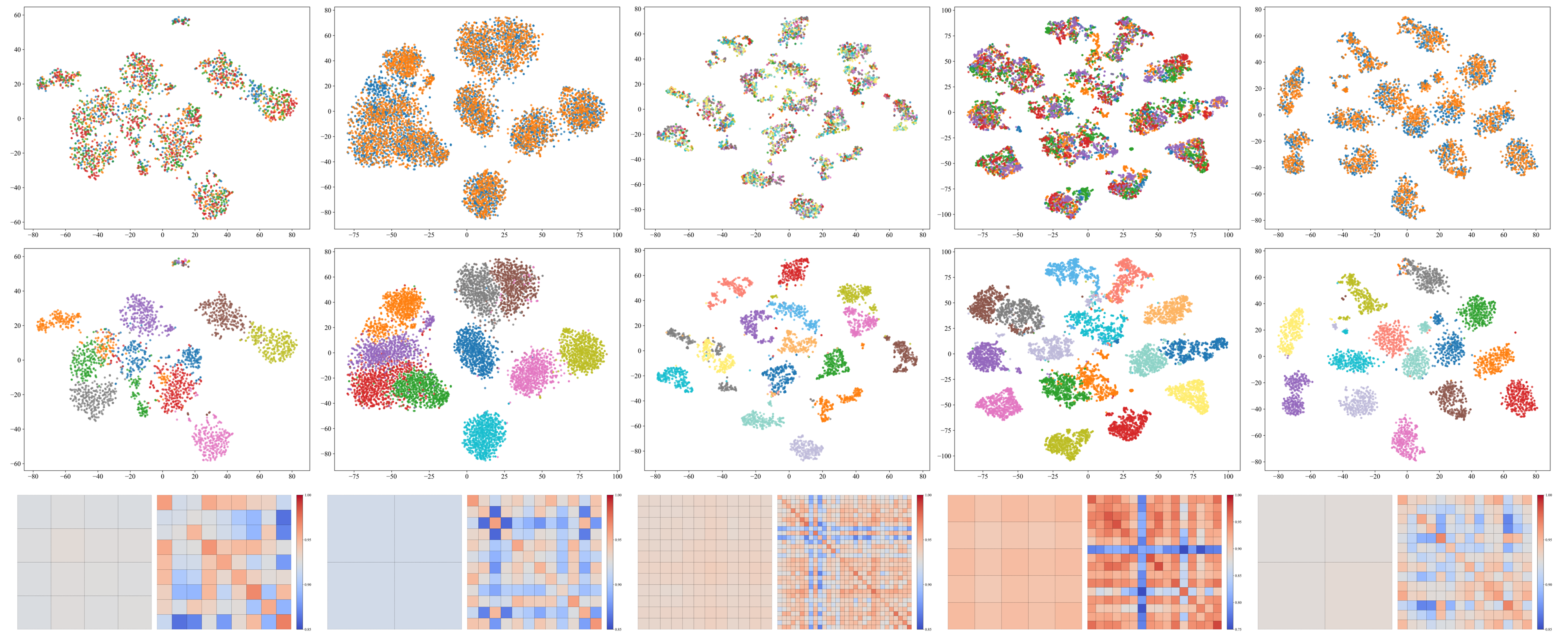}
    \end{center}
    \caption[\textit{t}-SNE and RSA of frozen representations from EA-MAE]{%
    \textit{t}-SNE and RSA of frozen representations from EA-MAE. Columns correspond, from left to right, to BCI-IV-2a, BigP3BCI-F, Giga-SSVEP, SEED-V, and Tsinghua-RSVP.}
    \label{fig:7}
\end{figure}

Figure~\ref{fig:7} provides a qualitative complement, with \textit{t}-SNE and RSA continuing to show stronger subject-wise than task-wise structure. Thus, aligning subject-level covariance in reconstruction targets does not consistently reduce subject identity encoding, despite improvements in task decoding across the five datasets.

\begin{table*}[htbp]
\caption{linear probe and variance decomposition of frozen representations from MAE and MAE with Euclidean-aligned targets across downstream datasets.}
\label{tab:ea-mae}
\centering
\small
\setlength{\tabcolsep}{6pt}
\renewcommand{\arraystretch}{1.0}
\begin{tabular}{cccccccc}
\toprule
\textbf{Dataset} & \textbf{Configuration} & \textbf{Task BA} & \textbf{Subject BA}
& \textbf{\(P_{\mathrm{task}}\)} & \textbf{\(P_{\mathrm{subj}}\)}
& \textbf{\(P_{\mathrm{inter}}\)} & \textbf{\(P_{\mathrm{res}}\)} \\
\midrule
\multirow{3}{*}{BCI-IV-2a}
& MAE    & 0.361 & 0.924 & 0.0053 & 0.3513 & \textbf{0.0084} & \textbf{0.6351} \\
& EA-MAE & \textbf{0.394} & \textbf{0.929} & \textbf{0.0054} & \textbf{0.4107} & 0.0082 & 0.5756 \\
\addlinespace
\multirow{3}{*}{BigP3BCI-F}
& MAE    & 0.567 & \textbf{0.891} & \textbf{0.0006} & 0.2515 & \textbf{0.0027} & \textbf{0.7452} \\
& EA-MAE & \textbf{0.575} & 0.878 & 0.0005 & \textbf{0.4532} & 0.0024 & 0.5439 \\
\addlinespace
\multirow{3}{*}{Giga-SSVEP}
& MAE    & 0.146 & 0.730 & 0.0077 & 0.3513 & 0.0418 & \textbf{0.5992} \\
& EA-MAE & \textbf{0.147} & \textbf{0.745} & \textbf{0.0091} & \textbf{0.4039} & \textbf{0.0438} & 0.5432 \\
\addlinespace
\multirow{3}{*}{SEED-V}
& MAE    & 0.324 & \textbf{0.797} & 0.0076 & \textbf{0.4676} & 0.0233 & 0.5016 \\
& EA-MAE & \textbf{0.325} & 0.766 & \textbf{0.0089} & 0.4543 & \textbf{0.0246} & \textbf{0.5121} \\
\addlinespace
\multirow{3}{*}{Tsinghua-RSVP}
& MAE    & 0.695 & \textbf{0.674} & \textbf{0.0044} & 0.2703 & \textbf{0.0030} & \textbf{0.7222} \\
& EA-MAE & \textbf{0.708} & 0.617 & 0.0027 & \textbf{0.3607} & 0.0023 & 0.6343 \\
\bottomrule
\end{tabular}
\vspace{3pt}

\parbox{0.95\textwidth}{\footnotesize
\textit{Note:} Both models use a masking ratio of 0.90. BA denotes balanced accuracy. \(P_{\mathrm{task}}\), \(P_{\mathrm{subj}}\), \(P_{\mathrm{inter}}\), and \(P_{\mathrm{res}}\) denote task, subject, interaction, and residual variance proportions, respectively. Bold indicates the larger value between MAE and EA-MAE within each dataset and metric.}
\end{table*}

\clearpage
\subsection{MoCo Pretraining Restricted to Same-Subject Negatives}
\label{appendix:same-subject-moco-result}

Table~\ref{tab:ssn-moco} shows that restricting MoCo negatives to the query subject reduces subject identity encoding. Relative to standard MoCo, SSN-MoCo decreases both subject BA and \(P_{\mathrm{subj}}\) across all five datasets, accompanied by higher \(P_{\mathrm{res}}\). Task BA and \(P_{\mathrm{task}}\) decrease on four datasets and increase on Tsinghua-RSVP. Thus, reduced subject identity encoding does not yield a consistent improvement in task decoding or shared task-related variation.

\begin{figure}[htbp]
    \begin{center}
    \includegraphics[width=\linewidth]{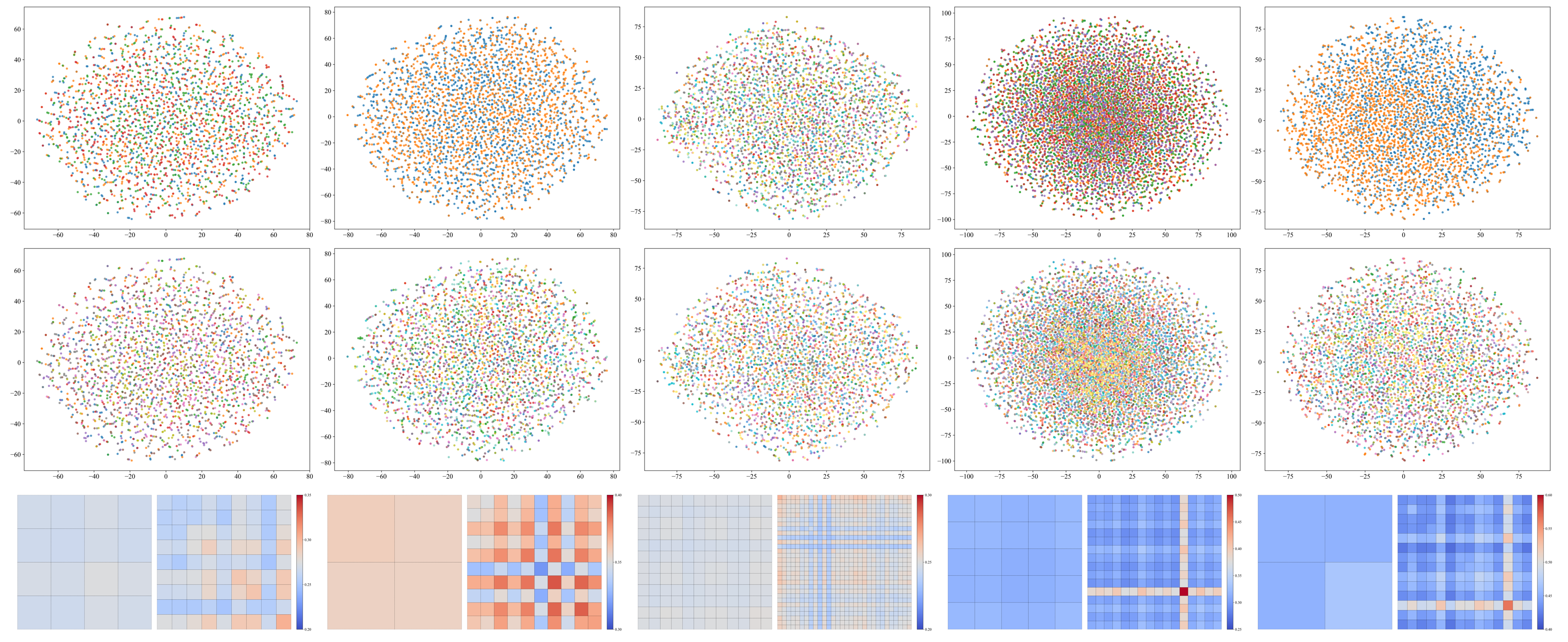}
    \end{center}
    \caption[\textit{t}-SNE and RSA of frozen representations from MoCo restricted to same-subject negatives]{%
    \textit{t}-SNE and RSA of frozen representations from SSN-MoCo. Columns correspond, from left to right, to BCI-IV-2a, BigP3BCI-F, Giga-SSVEP, SEED-V, and Tsinghua-RSVP.}
    \label{fig:8}
\end{figure}

Figure~\ref{fig:8} visualizes the corresponding frozen representations using \textit{t}-SNE and RSA. Task-colored \textit{t}-SNE embeddings remain mixed, and task RSA matrices show no clearer diagonal structure. In contrast, subject-colored local clusters and the heterogeneity of subject RSA matrices are markedly attenuated, consistent with reduced subject identity encoding.

\begin{table*}[htbp]
\caption{linear probe and variance decomposition of frozen representations from standard MoCo and MoCo restricted to same-subject negatives across downstream datasets.}
\label{tab:ssn-moco}
\centering
\small
\setlength{\tabcolsep}{6pt}
\renewcommand{\arraystretch}{1.0}
\begin{tabular}{cccccccc}
\toprule
\textbf{Dataset} & \textbf{Configuration} & \textbf{Task BA} & \textbf{Subject BA}
& \textbf{\(P_{\mathrm{task}}\)} & \textbf{\(P_{\mathrm{subj}}\)}
& \textbf{\(P_{\mathrm{inter}}\)} & \textbf{\(P_{\mathrm{res}}\)} \\
\midrule
\multirow{3}{*}{BCI-IV-2a}
& MoCo     & \textbf{0.328} & \textbf{0.698} & \textbf{0.0022} & \textbf{0.0684} & \textbf{0.0075} & 0.9219 \\
& SSN-MoCo & 0.325 & 0.433 & 0.0014 & 0.0119 & 0.0069 & \textbf{0.9798} \\
\addlinespace
\multirow{3}{*}{BigP3BCI-F}
& MoCo     & \textbf{0.581} & \textbf{0.641} & \textbf{0.0013} & \textbf{0.1831} & \textbf{0.0071} & 0.8085 \\
& SSN-MoCo & 0.569 & 0.462 & 0.0004 & 0.0070 & 0.0021 & \textbf{0.9905} \\
\addlinespace
\multirow{3}{*}{Giga-SSVEP}
& MoCo     & \textbf{0.114} & \textbf{0.515} & \textbf{0.0042} & \textbf{0.1107} & \textbf{0.0306} & 0.8546 \\
& SSN-MoCo & 0.096 & 0.122 & 0.0011 & 0.0053 & 0.0223 & \textbf{0.9714} \\
\addlinespace
\multirow{3}{*}{SEED-V}
& MoCo     & \textbf{0.274} & \textbf{0.704} & \textbf{0.0029} & \textbf{0.1074} & \textbf{0.0089} & 0.8809 \\
& SSN-MoCo & 0.223 & 0.322 & 0.0002 & 0.0049 & 0.0024 & \textbf{0.9925} \\
\addlinespace
\multirow{3}{*}{Tsinghua-RSVP}
& MoCo     & 0.701 & \textbf{0.537} & 0.0053 & \textbf{0.0954} & \textbf{0.0064} & 0.8929 \\
& SSN-MoCo & \textbf{0.725} & 0.280 & \textbf{0.0074} & 0.0140 & 0.0060 & \textbf{0.9726} \\
\bottomrule
\end{tabular}
\vspace{3pt}

\parbox{0.95\textwidth}{\footnotesize
\textit{Note:} BA denotes balanced accuracy. \(P_{\mathrm{task}}\), \(P_{\mathrm{subj}}\), \(P_{\mathrm{inter}}\), and \(P_{\mathrm{res}}\) denote task, subject, interaction, and residual variance proportions, respectively. Bold indicates the larger value between MoCo and SSN-MoCo within each dataset and metric.}
\end{table*}

\end{document}